\documentclass[11pt]{amsart}
\usepackage[margin=1in]{geometry}
\usepackage{amsmath,amsthm,mathtools,bm}
\usepackage{enumitem}
\usepackage{xurl}
\usepackage{hyperref}
\usepackage{xcolor}

\definecolor{previousrevisionblue}{RGB}{100,160,220}
\colorlet{currentrevisionblue}{blue}
\usepackage{comment}

\makeatletter
\renewcommand{\paragraph}{\@startsection{paragraph}{4}%
  \z@\z@{-\fontdimen2\font}%
  {\normalfont\bfseries}}
\makeatother

\newcommand{\widebar}[1]{\overline{#1}}
\newcommand{\R}{\mathbb{R}}
\newcommand{\E}{\mathbb{E}}
\newcommand{\Pcal}{\mathcal{P}}
\newcommand{\Lcal}{\mathcal{L}}

\DeclareMathOperator{\Law}{Law}
\DeclareMathOperator{\supp}{supp}

\newtheorem{theorem}{Theorem}[section]
\newtheorem{proposition}[theorem]{Proposition}
\newtheorem{lemma}[theorem]{Lemma}
\newtheorem{corollary}[theorem]{Corollary}
\newtheorem{definition}[theorem]{Definition}
\theoremstyle{definition}
\newtheorem{assumption}[theorem]{Assumption}
\newtheorem{remark}[theorem]{Remark}

\usepackage{todonotes}

\title[LLN and CLT for Trained Compositional Networks]{Law of Large Numbers and Central Limit Theorem for Trained Compositional Networks}
\author{Ye Feng}
\address{Mathematics Department, Duke University}
\email{ye.feng@duke.edu}

\author{Jianfeng Lu}
\address{Department of Mathematics, Department of Physics, Department of Chemistry, Duke University}
\email{jianfeng@math.duke.edu}

\thanks{This research is supported in part by the National Science Foundation under awards DMS-2309378, IIS-2403276, and DMS-2601674.}
\date{December 8, 2026}

\begin{document}

\begin{abstract}
    We study the large-depth behavior of randomly initialized residual networks trained by gradient flow, with the state and parameter dimensions of each residual block kept fixed. Under inverse-depth residual scaling and a corresponding rescaling of the gradient flow, we formulate a self-consistent continuum training dynamics that accommodates depth-dependent initialization laws and establish its well-posedness. Under suitable regularity assumptions, we prove a quantitative law of large numbers for the trained forward and adjoint states, with mean-square errors of order $O(L^{-1})$ over any fixed finite training-time interval, where $L$ is the network depth. We further establish a functional central limit theorem for the corresponding fluctuations at the scale $L^{-1/2}$, jointly in training time and depth. The limiting fluctuations are characterized by a coupled linear forward--adjoint--parameter system driven by a centered Gaussian field whose covariance is determined by the initialization laws and the continuum training dynamics. As a consequence, we obtain functional central limit theorems for the network output and the training loss. These results quantify the accuracy of the deterministic continuum approximation and characterize the leading-order variability of trained networks induced by random initialization.
\end{abstract}

\maketitle

\section{Introduction}
\label{sec:intro}

\subsection{Background and motivation}

Residual networks are a widely used class of deep neural networks in which each layer is constructed as a perturbation of the identity map. Initially introduced to facilitate the optimization of very deep networks \cite{he2016deep}, residual connections have since become a common architectural component in deep learning, including in transformers \cite{vaswani2017attention}.
From a mathematical perspective, residual architectures provide a natural connection between deep neural networks and continuous dynamical systems \cite{e2017}. In particular, residual networks with inverse-depth scaling can be viewed as compositions of near-identity maps, with each layer contributing a perturbation of order $L^{-1}$, where $L$ is the network depth. As $L$ increases, these compositions suggest a continuum description in the depth variable. This perspective has motivated the development of neural ordinary differential equations and the analysis of neural network training through optimal control and mean-field methods \cite{chen2018neural,ding2022overparameterization,lu2020meanfield}.

A particularly interesting regime arises when the network
depth increases while the state and parameter dimensions
of each residual block remain fixed. Unlike the conventional
infinite-width mean-field regime, in which averaging occurs
among neurons within a layer, averaging in this setting
arises from the sequential composition of many randomly
parameterized residual blocks. Recent work has demonstrated
that such depth-induced averaging can lead to deterministic
continuum training dynamics even at fixed width
\cite{chizat2026hiddenwidth}.

A deterministic continuum limit, however, describes only the leading-order behavior of a large but finite network. Networks trained from different random initializations may produce different predictions and follow different training trajectories, even when their architectures, data, and training procedures are identical. Such variability in individual predictions has been documented empirically in studies of neural network reproducibility~\cite{bhojanapalli2021reproducibility}. Even in regimes where initialization-induced variability vanishes as the network size increases, a deterministic limit alone does not characterize the magnitude, distribution, or temporal dependence of the remaining fluctuations. Characterizing the second-order correction is therefore important both for assessing the accuracy of the continuum approximation and for understanding how initialization randomness affects the evolution of network outputs and training losses.

In this work, we consider residual networks with inverse-depth scaling whose parameters are independently initialized across layers, with distributions that may vary along the normalized depth variable. Since each residual block contributes at order $L^{-1}$, the gradient with respect to an individual block parameter is also of order $L^{-1}$. We therefore rescale the gradient flow by a factor of $L$, so that the parameters undergo order-one displacements over order-one training times. This pairing of scalings places networks of different depths on a common training time scale, on which a single continuum training dynamics serves as their large-depth limit. This depth consistency closely connects the present regime with recent work on depth-dependent parameterizations, feature learning, and hyperparameter transfer~\cite{bordelon2024depthwise,dey2025completep,yang2024tensor}.

Our objective is to characterize the finite-depth corrections to this deterministic limit over a finite training-time interval. Specifically, we establish a quantitative law of large numbers, which quantifies the discrepancy between the finite network and its continuum counterpart, and a functional central limit theorem, which identifies the $L^{-1/2}$ fluctuation scale and characterizes the leading-order Gaussian fluctuations jointly in training time and depth. Although independent at initialization, the layer parameters become coupled during training through the forward states and backward adjoints. The central mathematical difficulty is therefore to understand how fluctuations originating from independent layerwise initialization propagate through the coupled forward, adjoint, and parameter dynamics.

To this end, we formulate a self-consistent continuum training dynamics in which a depth-dependent family of parameter distributions, represented by the marginals of a path law, determines the continuum forward and adjoint states, which in turn govern the parameter evolution. Our analysis relies on coupling the trained layer parameters with independent auxiliary characteristics driven by the continuum dynamics, thereby separating the initialization-induced sampling fluctuations from their propagation through the interacting system. A key step in the fluctuation analysis is the control of weighted sampling errors whose weights themselves depend on the initialization samples; we handle these errors by exploiting the linear structure of the limiting response.

\subsection{Main contributions}
\label{subsec:contributions}

The main contributions of this work are as follows.

\begin{enumerate}[
    label=\textbf{(\roman*)},
    leftmargin=2.5em,
    labelsep=0.6em,
    topsep=0.45\baselineskip,
    itemsep=0.65\baselineskip
]
\item \textbf{Continuum training dynamics.}\par\nobreak
\noindent
We characterize the large-depth training dynamics of randomly initialized residual
networks with fixed width through a self-consistent continuum model that accommodates
depth-dependent initialization laws. We establish the well-posedness of the continuum
system and the regularity of its parameter distributions, forward states, and adjoint
states in both training time and depth (Proposition~\ref{prop:continuum-wellposedness}).

\item \textbf{Quantitative law of large numbers for trained compositional  networks.}\par\nobreak
\noindent
We show that the forward and adjoint states of the trained finite-depth network converge
to their deterministic continuum counterparts, with mean-square errors of order
$O(L^{-1})$, uniformly over layers, inputs in the data support, and training times in
any fixed interval $[0,T]$ (Theorem~\ref{thm:trained-compositional-lln} and Proposition~\ref{prop:parameter-coupling}). Averaged over layers, the mean-square discrepancy between the trained layer parameters
and the continuum characteristics starting from the same initial values is $O(L^{-1})$ (Proposition~\ref{prop:parameter-coupling}). These results
quantify the persistence of depth-induced averaging despite the interlayer dependencies
introduced by training.

\item \textbf{Functional central limit theorem for trained compositional networks.}\par\nobreak
\noindent
We establish joint functional convergence of the forward and adjoint fluctuations,
rescaled by $\sqrt{L}$, over both training time and network depth (Theorem~\ref{thm:trained-functional-clt}). The limiting
fluctuations are centered Gaussian, with their joint law characterized by a coupled
linear forward--adjoint--parameter system driven by a Gaussian field whose covariance
is determined by the initialization laws and the continuum training dynamics (Propositions~\ref{prop:sampling-field} and~\ref{prop:linear-fluctuation-system}). In
particular, the network output satisfies
\[
\sqrt{L}\bigl(z_{L,L}(\cdot;\cdot)-Z_{\cdot}(1;\cdot)\bigr)
\Rightarrow G(\cdot,1;\cdot)
\]
in $C([0,T];L^2(\rho_X;\mathbb R^{d_z}))$.
As consequences, we obtain a functional central limit theorem for the training loss (Corollary~\ref{cor:training-loss-functional-clt}) and characterize the prediction discrepancy between independently initialized networks trained under identical conditions (Corollary~\ref{cor:initialization-prediction-variability}).

\end{enumerate}

Together, these results provide a first- and second-order description of the large-depth
training dynamics, quantifying the accuracy of the deterministic continuum approximation
and characterizing the leading-order variability induced by random initialization.

\subsection{Related work}

\paragraph{Continuous-depth models and large-depth training dynamics.}
The interpretation of residual networks as discretizations of ordinary
differential equations has motivated extensive studies of continuous-depth
architectures \cite{e2017,chen2018neural}.
The relationship between residual scaling, initialization, and
continuous-depth limits has been investigated in
\cite{cohen2021scaling,marion2025scaling}.
Related studies of depth-dependent parameterizations have examined
residual scaling and learning-rate scaling in connection with feature
learning and hyperparameter transfer
\cite{yang2024tensor,bordelon2024depthwise}.
In particular, inverse-depth residual scaling has been identified
as a regime that permits nonlinear learning within individual
residual blocks under appropriate learning-rate scaling
\cite{dey2025completep}.

Mean-field formulations of deep residual networks have been developed
by Lu et al.~\cite{lu2020meanfield} and
Ding et al.~\cite{ding2022overparameterization}
in connection with the analysis of optimization landscapes and convergence
of training. Barboni et al.~\cite{barboni2025conditional} further developed
a conditional optimal transport framework for these models, establishing
well-posedness, stability, and convergence properties of the continuum
gradient flow.

The work most closely related to our large-depth approximation is
Chizat~\cite{chizat2026hiddenwidth}, which establishes quantitative
convergence of randomly initialized ResNets to Neural Mean ODE training
dynamics as the depth increases, including the case of fixed hidden width.
Chaintron, Chizat, and Maass~\cite{chaintron2026resnets} further establish
quantitative convergence of ResNet training dynamics in a joint large-depth,
large-width, and large-embedding-dimension regime.
More recently, Gibson and Reisinger~\cite{gibson2026outputs} obtain improved
convergence rates for network outputs in a loss-induced pseudometric.
Whereas these works focus on quantitative approximation and its dependence
on architectural scalings, our primary interest is the limiting distribution
of finite-depth errors. We consider continuous-time gradient flow with
depth-dependent initialization laws and develop a functional fluctuation
theory around the continuum training trajectory.

\paragraph{Fluctuations and finite-width approximation errors.}
Central limit theorems for trained neural networks have been studied
extensively in the infinite-width setting.
Sirignano and Spiliopoulos~\cite{sirignano2020clt} establish a central
limit theorem for the mean-field training dynamics of shallow neural
networks.
Chen et al.~\cite{chen2020dynamical} analyze the dynamical evolution
of initialization fluctuations under mean-field gradient flow, while
Pham and Nguyen~\cite{pham2021fluctuation} extend second-order mean-field
analysis to multilayer networks.
Related work by Glasgow and Bruna~\cite{glasgow2026uniform} addresses
the long-time behavior of finite-width approximation errors, establishing
non-asymptotic, uniform-in-time weak propagation-of-chaos estimates
by exploiting the decay of the mean-field training loss.
In the NTK regime, Agazzi et al.~\cite{agazzi2025quantitative}
establish quantitative Gaussian approximations for trained shallow
neural networks in the infinite-width limit.

Our work differs from these results in that the asymptotic parameter
is the network depth rather than its width.
The compositional structure leads to sampling fluctuations that
accumulate along the depth variable, while the training dynamics
couple the layer parameters through the forward and adjoint equations.
The resulting fluctuation limit is described by a coupled linear
system driven by a Gaussian field indexed by both training time
and depth.

\paragraph{Connections with transformer models.}
Related mean-field perspectives have recently been developed for
transformer architectures, including the analysis of their continuum
training dynamics and scaling limits
\cite{barboni2026transformers,bordelon2024infinite,gao2024global}.
These developments illustrate the broader relevance of continuum
descriptions for modern residual architectures.

\subsection{Organization of the paper}
Section~\ref{sec:well-posed-continuum} introduces the finite-depth network and its
continuum training dynamics and establishes the well-posedness of the continuum
system. Section~\ref{sec:trained-lln} proves the quantitative 
law of large numbers through independent characteristic approximations and
parameter coupling estimates. Section~\ref{sec:trained-clt} develops the Gaussian
sampling field, constructs the limiting linear fluctuation system, and establishes
the functional central limit theorem.
Section~\ref{sec:discussion} discusses the implications and limitations of the
results and possible directions for further research. The technical proofs are
collected in Appendices~\ref{app:well-posed-continuum-proofs}--\ref{app:trained-clt-proofs}.

\subsection{AI usage disclosure}
\label{subsec:ai-disclosure}
During the preparation of this manuscript, the authors used the AI
assistants ChatGPT 6 Astra (OpenAI) and Claude Opus 5.5 (Anthropic).
These tools helped improve the exposition
and organization of the text, including the presentation of some proofs.
They also helped harmonize notation across sections, locate and verify
bibliographic references, check arguments for gaps and internal
consistency, and format the \LaTeX{} source. The authors checked all
mathematical statements, proofs, and references, and take full
responsibility for the content of this paper.

A Lean 4 formalization of the main results of this paper, developed using ChatGPT 6 Astra (OpenAI), is publicly available on GitHub at \url{https://github.com/jianfenglu/compositional-network}.

\subsection{Notation}
\label{subsec:notation}

We use $|\cdot|$ for the Euclidean norm and $\|\cdot\|$ or
$\|\cdot\|_{\mathrm{op}}$ for the induced operator norm of linear and
multilinear maps, unless otherwise specified. Matrix-valued $L^p$ spaces
use the Frobenius norm, and all $L^2$ spaces carry their usual inner
products. Spaces $C(K;H)$ on compact domains carry the supremum norm
$\|f\|_{C(K;H)}=\sup_{u\in K}\|f(u)\|_H$.

We write $\mathcal P(S)$ for Borel probability measures on $S$,
$\mathcal P_2(\mathbb R^d)$ for those with finite second moments,
$W_2$ for the quadratic Wasserstein distance on Euclidean space, and
$f_\#\mu$ for the pushforward of $\mu$ under a measurable map $f$.
For the data distribution $\rho$, let $\rho_X$ denote its first marginal
and $\E_\rho:=\E_{(x,y)\sim\rho}$, with other random quantities held
fixed during data integration. Unsubscripted expectations refer to the
randomness under consideration, including initial labels, initial
parameter paths, and limiting Gaussian fields. The symbol $\Rightarrow$ denotes convergence in distribution, and
$\xrightarrow{\mathbb P}$ denotes convergence in probability.

Derivatives are understood in the Fr\'echet sense. In particular,
$D_uD_v\phi[h]$ differentiates $D_v\phi$ in the direction $h$ of the
variable $u$; transposes are taken after contraction. For $\phi\in C^2$,
symmetry of second derivatives gives
$\|D_zD_\theta\phi\|=\|D_\theta D_z\phi\|$, so a bound on either mixed
derivative is a bound on the other. Generic constants
may change from line to line and are independent of network depth,
layer indices, and initialization samples. Their dependencies are
specified locally, while the assumption constants $C_\phi$ and $C_0$
remain fixed.

\section{Model and Continuum Training Dynamics}
\label{sec:well-posed-continuum}

\subsection{Finite-depth model and training dynamics}
\label{subsec:finite-model}

We distinguish between the training time $t\geq 0$
and the normalized depth variable $s\in[0,1]$.
For a network of depth $L$, let
\[
s_\ell:=\frac{\ell}{L},
\qquad \ell=0,\ldots,L.
\]

Let $\{\mu_s^0\}_{s\in[0,1]}$ be a prescribed
family of probability measures on $\mathbb R^{d_\theta}$,
specifying the initialization law at each depth.
The finite network parameters are initialized independently:
\[
\theta_{\ell,L}(0)\sim\mu^0_{s_\ell},
\qquad \ell=0,\ldots,L-1.
\]
The family of initial distributions will be represented
by the marginals of a path law in Section~\ref{subsec:continuum-model}.

Let
\[
\phi:\R^{d_z}\times\R^{d_\theta}\to\R^{d_z}
\]
be a sufficiently regular residual block, and let
$V:\R^{d_x}\to\R^{d_z}$ be a fixed linear input map. At training time
$t$, the depth-$L$ network is defined recursively by
\begin{equation}
z_{0,L}(t;x)=Vx,
\qquad
z_{\ell+1,L}(t;x)
=
z_{\ell,L}(t;x)
+
\frac1L
\phi\bigl(
z_{\ell,L}(t;x),\theta_{\ell,L}(t)
\bigr),
\quad
\ell=0,\ldots,L-1.
\label{eq:finite-forward}
\end{equation}
Its output is $z_{L,L}(t;x)$.

Consider the least-squares loss
\begin{equation}
\Lcal_L(\Theta^L(t))
:=
\frac12
\E_{(x,y)\sim\rho}
\left[
\left| z_{L,L}(t;x)-y
\right|^2
\right],
\qquad
\Theta^L(t)=(\theta_{0,L}(t),\ldots,\theta_{L-1,L}(t)).
\label{eq:finite-loss}
\end{equation}
The expectation is taken with respect to the data distribution \(\rho\). The loss is random through the parameter vector \(\Theta^L(t)\) due to random initialization.

For each data point $(x,y)$, introduce the discrete adjoint
$p_{\ell,L}(t;x,y)$ through the backward recursion
\begin{equation}
\begin{aligned}
p_{L,L}(t;x,y) &=
z_{L,L}(t;x)-y,\\
p_{\ell,L}(t;x,y)
&=
\left[
I+\frac1L
D_z\phi\bigl(z_{\ell,L}(t;x),\theta_{\ell,L}(t)\bigr)
\right]^\top
p_{\ell+1,L}(t;x,y),
\qquad
\ell=L-1,\ldots,0.
\end{aligned}
\label{eq:finite-adjoint}
\end{equation}
A direct application of the chain rule gives
\begin{equation}
\nabla_{\theta_{\ell,L}}\Lcal_L(\Theta^L(t)) = \frac1L
\E_{(x,y)\sim\rho}
\left[ D_\theta\phi \bigl( z_{\ell,L}(t;x),\theta_{\ell,L}(t) \bigr)^\top p_{\ell+1,L}(t;x,y) \right].
\label{eq:finite-gradient}
\end{equation}
Under suitable uniform bounds on the forward and adjoint variables, the layerwise gradient is of order $L^{-1}$.
The usual Euclidean gradient flow would therefore produce only an $O(L^{-1})$ parameter displacement over an $O(1)$ training-time interval. To obtain a nontrivial large-depth training dynamics, we instead consider the rescaled gradient flow
\begin{equation}
\frac{d}{dt}\theta_{\ell,L}(t)
=
-L\nabla_{\theta_{\ell,L}}\Lcal_L(\Theta^L(t))
=
-
\E_{(x,y)\sim\rho}
\left[
D_\theta\phi
\bigl(
z_{\ell,L}(t;x),\theta_{\ell,L}(t)
\bigr)^\top
p_{\ell+1,L}(t;x,y)
\right].
\label{eq:finite-training}
\end{equation}

Although the right-hand side of \eqref{eq:finite-training} is indexed
by a single layer $\ell$, it depends on the full parameter vector
$\Theta^L(t)$ through the forward and adjoint variables. Consequently,
the parameters $\{\theta_{\ell,L}(t)\}_{\ell=0}^{L-1}$ are coupled across
layers for $t>0$, even though they are independent at initialization.

\subsection{Continuum-depth model and training dynamics}
\label{subsec:continuum-model}

We now formulate the continuum counterpart of the
finite training dynamics. To represent the
depth-dependent parameter distributions, let
\[
\mathcal X=C([0,1];\mathbb R^{d_\theta}),
\qquad
e_s:\mathcal X\to\mathbb R^{d_\theta},
\quad e_s(\gamma)=\gamma_s,
\]
where $\mathcal X$ is equipped with the uniform norm
and its Borel $\sigma$-algebra.
We write
$\|\gamma\|_{\mathcal X}=\|\gamma\|_\infty
=\sup_{s\in[0,1]}|\gamma_s|$.

We prescribe an initial probability law
$\mu^0\in\mathcal P(\mathcal X)$ whose depth
marginals are
\[
\mu_s^0=(e_s)_\#\mu^0.
\]
The path law specifies a coupling among these
marginals, but this coupling is not used to
initialize the finite network: the finite layer
parameters are sampled independently from the
corresponding marginals. In particular, their joint
law is not obtained by evaluating a single random
path drawn from $\mu^0$.

The path-space formulation will allow us to
describe the continuum parameter evolution through
characteristics and to study its regularity in depth.

Given a path law $\mu\in\Pcal(\mathcal X)$, the continuum forward state $Z^{\mu}$ solves
\begin{equation}
\begin{aligned}
\partial_s Z^{\mu}(s;x) =\int_{\mathcal X}
\phi(Z^{\mu}(s;x),\gamma_s)\,
\mu(d\gamma),
\qquad Z^{\mu}(0;x)=Vx.
\end{aligned}
\label{eq:continuum-forward}
\end{equation}
The associated adjoint $P^{\mu}$ satisfies
\begin{equation}
-\partial_s P^{\mu}(s;x,y)
=\bigl(A_s^{\mu}(x)\bigr)^\top
P^{\mu}(s;x,y),
\qquad
P^{\mu}(1;x,y)=Z^{\mu}(1;x)-y,
\label{eq:continuum-adjoint}
\end{equation}
where 
\[
\begin{aligned}
A_s^{\mu}(x) := \int_{\mathcal X} D_z\phi(Z^{\mu}(s;x),\gamma_s)\, \mu(d\gamma).
\end{aligned}
\] 
denotes the averaged Jacobian. 

The continuum loss is a functional of the path law
\begin{equation}
\Lcal(\mu)
=\frac12\E_{(x,y)\sim\rho}
\left[|Z^{\mu}(1;x)-y|^2\right].
\label{eq:continuum-loss}
\end{equation}
Although its argument is a law on paths, $\mathcal{L}$ depends on $\mu$ only through its one-depth marginals $\{\mu_s\}_{s\in [0,1]}$, where $\mu_s = (e_s)_{\#} \mu$.

Motivated by the rescaled finite-dimensional training dynamics \eqref{eq:finite-training}, we define the continuum coordinate velocity by replacing the discrete forward and adjoint variables with their continuum counterparts:
\[
v_s[\mu](\theta)
:=
-\mathbb E_{(x,y)\sim\rho}
\left[
D_\theta\phi(Z^\mu(s;x),\theta)^\top
P^\mu(s;x,y)
\right].
\]

For a path \(\gamma\in\mathcal X\), define the corresponding velocity path by
\[
v[\mu](\gamma) := \bigl( s \mapsto v_s[\mu](\gamma_s) \bigr).
\]

Given the initial path law \(\mu^0\in\mathcal P(\mathcal X)\), we seek a self-consistent path-law evolution \(\mu(t)\), realized by an \(\mathcal X\)-valued process \(\Theta(t)\) satisfying
\begin{equation}
\frac{d}{dt}\Theta(t)
=v[\mu(t)](\Theta(t)),
\qquad \mu(t)=\Law(\Theta(t)), \qquad
\Theta(0) \sim \mu^0.
\label{eq:continuum-characteristic}
\end{equation}
Here $\Theta(t)=(\Theta_s(t))_{s\in[0,1]}$ is a random continuous
path in depth. Componentwise,
\[
\frac{d}{dt}\Theta_s(t)
=\bigl(v[\mu(t)](\Theta(t))\bigr)_s = v_s[\mu(t)](\Theta_s(t)),
\qquad \Theta_s(0) \sim \mu_{s}^0.
\]
Its marginal laws are
\begin{equation}
\mu_s(t):=\Law(\Theta_s(t))
=(e_s)_\#\mu(t).
\label{eq:characteristic-law}
\end{equation}
Thus the path law determines its marginals, which determine the forward and adjoint fields, and those fields determine the velocity path driving \eqref{eq:continuum-characteristic}. The well-posedness of this system will be established in Proposition~\ref{prop:continuum-wellposedness}.

For $T>0$, by a \emph{self-consistent characteristic solution} on
$[0,T]$ we mean a
pair $(\Theta,\mu)$, where $\Theta$ is an $\mathcal X$-valued process
defined on some probability space such that, almost surely,
$\Theta\in C^1([0,T];\mathcal X)$ and \eqref{eq:continuum-characteristic}
holds for every $t\in[0,T]$, with $\mu(t)=\Law(\Theta(t))$.

For the remainder of the paper, for the path law
$\mu(t)$ defined by \eqref{eq:continuum-characteristic},
we write
\[
Z_t(s;x):=Z^{\mu(t)}(s;x),
\qquad
P_t(s;x,y):=P^{\mu(t)}(s;x,y).
\]

\begin{remark}[Role of the path law]
    Two path laws with the same one-depth marginals produce the same forward state, adjoint, loss, and instantaneous coordinate velocity field. The path law nevertheless records the cross-depth coupling that the marginals alone do not determine. It is the state of the continuum random parameter path and carries its depth regularity; its marginals also supply the independent sampling laws used in the subsequent LLN and CLT analysis.
\end{remark}

\subsection{Assumptions and well-posedness}

We now impose the assumptions used throughout the paper and establish the well-posedness of both the finite-depth and continuum training dynamics.

\begin{assumption}[Regularity and boundedness]
\label{ass:trained-lln}
Assume the following.

\begin{enumerate}[label=(\roman*)]

\item
The data distribution $\rho$ has compact support in
$\mathbb{R}^{d_x}\times\mathbb{R}^{d_z}$.

\item
The residual block $\phi:\mathbb{R}^{d_z}\times\mathbb{R}^{d_\theta}
\to\mathbb{R}^{d_z}$ belongs to $C^2$, satisfies
\[
\phi(0,\theta)=0,
\qquad
\theta\in\mathbb{R}^{d_\theta},
\]
and there exists a constant $C_\phi<\infty$ such that
\[
\|D_z\phi(z,\theta)\|
+
\|D_\theta\phi(z,\theta)\|
+
\|D_z^2\phi(z,\theta)\|
+
\|D_\theta D_z\phi(z,\theta)\|
+
\|D_\theta^2\phi(z,\theta)\|
\le C_\phi
\]
for all $(z,\theta)\in
\mathbb{R}^{d_z}\times\mathbb{R}^{d_\theta}$.

\item
The initial path law $\mu^0\in\Pcal(\mathcal X)$
satisfies, with $\gamma$ denoting a generic parameter path,
\[
\int_{\mathcal X}|\gamma_0|^2\,\mu^0(d\gamma)<\infty,
\]
and, for some $C_0<\infty$,
\begin{equation}
\int_{\mathcal X}|\gamma_s-\gamma_r|^2\,
\mu^0(d\gamma)
\le C_0|s-r|^2,
\qquad s,r\in[0,1].
\label{eq:initial-depth-L2-regularity}
\end{equation}
Its initial depth marginals are $\mu_s^0=(e_s)_\#\mu^0$.
\end{enumerate}
\end{assumption}

By Assumption~\ref{ass:trained-lln}~(ii) and the fundamental theorem of
calculus, the residual block satisfies the linear growth bound
\begin{equation}
|\phi(z,\theta)|
=\left|\int_0^1D_z\phi(\tau z,\theta)[z]\,d\tau\right|
\le C_\phi|z|,
\label{eq:phi-linear-growth}
\end{equation}
for all $(z,\theta)\in\mathbb R^{d_z}\times\mathbb R^{d_\theta}$,
uniformly in the parameter $\theta$.

\begin{assumption}[Independent initialization]\label{ass:trained-lln-independent-init}
For each $L$, the initial parameters are independent and satisfy
\[
\theta_{\ell,L}(0)\sim\mu_{s_\ell}^0,
\qquad
\ell=0,\ldots,L-1.
\]
\end{assumption}

\paragraph{Examples of admissible residual blocks.}
We give three examples satisfying the residual-block regularity requirements
in Assumption~\ref{ass:trained-lln}~(ii) and their strengthened version in
Assumption~\ref{ass:clt}. Throughout these examples, all dimensions and the
number of features $m$ are fixed. We use $C_b^3$ to denote the class of
bounded, three times continuously differentiable functions with bounded
derivatives up to order three.

\begin{enumerate}[
    label=(\roman*),
    leftmargin=2.5em,
    labelsep=0.6em,
    topsep=0.4\baselineskip,
    itemsep=0.5\baselineskip,
    parsep=0pt
]
\item \emph{Fixed nonlinear features with trainable coefficients.}
Consider
\[
\phi(z,\theta)=\sum_{j=1}^{m}\alpha(\theta_j)f_j(z),
\]
where $\alpha\in C_b^3(\mathbb{R};\mathbb{R})$ and
$f_j\in C_b^3(\mathbb{R}^{d_z};\mathbb{R}^{d_z})$ satisfy $f_j(0)=0$.
For example, one may take $\alpha=\tanh$ and
$f_j(z)=b_j\tanh(w_j^\top z)$ for fixed vectors
$b_j,w_j\in\mathbb{R}^{d_z}$.

\item \emph{Nonlinear features with trainable biases.}
Another example is
\[
\phi(z,\theta)=\sum_{j=1}^{m}b_j
\bigl[\sigma(w_j^\top z+\theta_j)-\sigma(\theta_j)\bigr],
\]
where $b_j,w_j\in\mathbb{R}^{d_z}$ are fixed and
$\sigma\in C_b^3(\mathbb{R};\mathbb{R})$.
The subtraction of $\sigma(\theta_j)$ ensures that $\phi(0,\theta)=0$,
while the trainable biases $\theta_j$ modify the nonlinear features.

\item \emph{Residual blocks with bounded weight parameterizations.}
Consider
\[
\phi(z,\theta)=A(u)\sigma\bigl(B(v)\tau(z)\bigr),
\qquad \theta=(u,v),
\]
where $A$, $B$, $\sigma$, and $\tau$ are $C_b^3$ maps of compatible
dimensions, with $\sigma(0)=\tau(0)=0$. A concrete choice is
\[
\phi(z,\theta)=
\tanh(U)\tanh\bigl(\tanh(W)\tanh(z)\bigr),
\qquad \theta=(U,W),
\]
where the hyperbolic tangent is applied entrywise and both weight matrices
are trainable.
\end{enumerate}

In all three examples, the required uniform derivative bounds follow directly from the product and chain rules. These examples illustrate the flexibility of the framework in accommodating different nonlinear residual blocks and parameterizations. The extension to more general residual architectures under weaker regularity conditions is left for future work.

\begin{remark}[Well-posedness of the finite-depth training dynamics]
\label{rem:finite-training-wellposedness}
Under Assumption~\ref{ass:trained-lln}~(i)--(ii), for every $L\geq 1$
and every initial parameter vector, the finite-depth gradient
flow~\eqref{eq:finite-training} admits a unique global solution.

Indeed, for each fixed $L$, write $\Theta=(\theta_0,\ldots,\theta_{L-1})$ for the full parameter vector. By the regularity of $\phi$ and the forward and adjoint recursions, the maps $(\Theta,x)\mapsto z_{\ell,L}$ and $(\Theta,x,y)\mapsto p_{\ell,L}$ are continuously differentiable. Consequently, the integrand $D_\theta\phi(z_{\ell,L},\theta_\ell)^\top p_{\ell+1,L}$ is continuously differentiable with respect to $\Theta$, with its derivative jointly continuous in $(\Theta,x,y)$. By the compactness of the data support, this derivative is uniformly bounded on every compact parameter set and the data support. It follows that the gradient-flow vector field is locally Lipschitz on $\mathbb R^{Ld_\theta}$, and hence admits a unique local solution.

Moreover, by the growth bound \eqref{eq:phi-linear-growth} and
$\|D_z\phi\|\leq C_\phi$, iterating the forward and adjoint recursions gives
\[
\max_{0\leq\ell\leq L}|z_{\ell,L}|
\leq e^{C_\phi}|Vx|, \qquad \max_{0\leq\ell\leq L}|p_{\ell,L}|
\leq e^{C_\phi}
\left(e^{C_\phi}|Vx|+|y|\right)
\]
for every parameter vector. Together with the compactness of the data
support and the uniform bound on $D_\theta\phi$, these estimates imply
that the layerwise parameter velocities are uniformly bounded,
independently of $L$ and the parameter vector. Hence the unique local
solution extends globally by the standard ODE continuation theorem.
\end{remark}

\begin{proposition}[Well-posedness of the continuum path-law dynamics]
\label{prop:continuum-wellposedness}
Let Assumption~\ref{ass:trained-lln} hold and fix $T>0$.
Let $\mu^0\in\mathcal P(\mathcal X)$ be the initial
path law, with depth marginals
$\mu_s^0=(e_s)_\#\mu^0$.

The self-consistent continuum training dynamics \eqref{eq:continuum-characteristic} admits a unique path-law evolution in the class of self-consistent characteristic solutions
\[
\mu:[0,T]\to\mathcal P(\mathcal X),
\qquad \mu(0)=\mu^0,
\]
and this evolution is narrowly continuous.

Moreover, there exists a jointly continuous
coordinate characteristic flow
\[
\Phi_t(s,a),\qquad
(t,s,a)\in[0,T]\times[0,1]\times
\mathbb R^{d_\theta},
\]
satisfying
\begin{equation}
\begin{aligned}
\frac{d}{dt}\Phi_t(s,a)
&=v_s[\mu(t)](\Phi_t(s,a)),
\qquad \Phi_0(s,a)=a,\\
\mu_s(t)&=(\Phi_t(s,\cdot))_\#\mu_s^0,
\end{aligned}
\label{eq:wp-characteristic-flow}
\end{equation}
where $\mu_s(t)=(e_s)_\#\mu(t)$.

On any probability space carrying an
$\mathcal X$-valued random variable
$\Theta^{\mathrm{in}}$ with law $\mu^0$,
the process defined by
\[
\Theta_s(t)=\Phi_t(s,\Theta_s^{\mathrm{in}})
\]
is the unique pathwise solution of
\[
\frac{d}{dt}\Theta(t)
=v[\mu(t)](\Theta(t)),
\qquad
\Theta(0)=\Theta^{\mathrm{in}},
\]
with $\operatorname{Law}(\Theta(t))=\mu(t)$.
Moreover,
\[
\Theta\in C^1([0,T];\mathcal X)
\qquad\text{almost surely}.
\]

The depth marginals remain uniformly
square-integrable:
\begin{equation}
\sup_{t\in[0,T]}\sup_{s\in[0,1]}
\int_{\mathbb R^{d_\theta}}
|\theta|^2\,\mu_s(t,d\theta)<\infty.
\label{eq:wp-uniform-second-moment}
\end{equation}

There exists $C_T<\infty$, depending only on $T$, $C_0$, $V$,
and the regularity and data bounds, such that the continuum forward
and adjoint states satisfy
\begin{align}
\sup_{t\in[0,T]}\sup_{s\in[0,1]}
\sup_{x\in\operatorname{supp}\rho_X}|Z_t(s;x)|
&\le C_T,
\label{eq:wp-forward-bound}\\
\sup_{t\in[0,T]}\sup_{s\in[0,1]}
\sup_{(x,y)\in\operatorname{supp}\rho}|P_t(s;x,y)|
&\le C_T.
\label{eq:wp-adjoint-bound}
\end{align}

For all $t\in[0,T]$, $s,r\in[0,1]$, and
$a,b\in\mathbb R^{d_\theta}$, the characteristic flow satisfies
\begin{equation}
|\Phi_t(s,a)-\Phi_t(r,b)|
\le C_T\bigl(|s-r|+|a-b|\bigr).
\label{eq:wp-flow-depth-parameter-lipschitz}
\end{equation}
The forward and adjoint states satisfy
\begin{align}
|Z_t(s;x)-Z_t(r;x)|
&\le C_T|s-r|,
\label{eq:z-depth-lipschitz}\\
|P_t(s;x,y)-P_t(r;x,y)|
&\le C_T|s-r|,
\label{eq:p-depth-lipschitz}
\end{align}
uniformly for $t\in[0,T]$, $s,r\in[0,1]$, and the corresponding
data variables in their supports. The path law also satisfies
\begin{equation}
\sup_{t\in[0,T]}
\int_{\mathcal X}|\gamma_s-\gamma_r|^2\,
\mu(t,d\gamma)
\le C_T|s-r|^2,
\qquad s,r\in[0,1].
\label{eq:propagated-depth-L2-regularity}
\end{equation}

Finally, for all $t,t'\in[0,T]$,
\begin{equation}
\sup_{s,a}
|\Phi_t(s,a)-\Phi_{t'}(s,a)|
\le C_T|t-t'|,
\label{eq:wp-flow-time-lipschitz}
\end{equation}
\begin{equation}
\sup_{s\in[0,1]}
W_2(\mu_s(t),\mu_s(t'))
\le C_T|t-t'|,
\label{eq:wp-law-time-lipschitz}
\end{equation}
and
\begin{equation}
\begin{aligned}
&\sup_{\substack{s\in[0,1]\\
x\in\operatorname{supp}\rho_X}}
|Z_t(s;x)-Z_{t'}(s;x)| +
\sup_{\substack{s\in[0,1]\\
(x,y)\in\operatorname{supp}\rho}}
|P_t(s;x,y)-P_{t'}(s;x,y)|
\le C_T|t-t'|.
\end{aligned}
\label{eq:wp-state-adjoint-time-lipschitz}
\end{equation}
\end{proposition}

The proof is given in Appendix~\ref{app:proof-continuum-wellposedness}.

The depth marginals are Lipschitz continuous in depth in $W_2$, and the
corresponding averaged fields inherit depth regularity. The precise
estimates are given in Appendix~\ref{app:proof-depth-regularity}.

\section{Quantitative Law of Large Numbers for Trained Compositional Networks}
\label{sec:trained-lln}

We now establish a quantitative law of large numbers for the trained finite-depth network. Although the layer parameters are independent at initialization, training couples them through the forward and adjoint states. To handle this dependence, we pair each trained parameter with an auxiliary parameter that follows the continuum characteristic flow from the same initial value; the auxiliary parameters remain independent across layers. We first establish forward and adjoint laws of large numbers for the auxiliary network. For the adjoint, we introduce an intermediate backward process that is independent of the current layer parameter, which recovers the conditional centering needed for the estimate.

We then combine deterministic stability estimates for the discrete forward and adjoint recursions with a Gronwall argument in training time to bound the discrepancy between the trained parameters and their auxiliary counterparts. This parameter coupling estimate, together with the auxiliary forward law of large numbers, yields Theorem~\ref{thm:trained-compositional-lln}.

Throughout this section, we fix $T>0$ and write $\E$ for expectation with respect to the initialization randomness. All constants may depend on $T$, $C_0$, $V$, and the regularity and data bounds, but are independent of $L$.


\subsection{Independent continuum characteristics}
\label{subsec:independent-characteristics}

Let $\mu(t)$ be the unique continuum path law provided by Proposition~\ref{prop:continuum-wellposedness}, and let $\Phi_t(s,a)$ denote its coordinate characteristic flow.

For each $\ell=0,\ldots,L-1$, set
\[
a_{\ell,L}:=\theta_{\ell,L}(0),
\]
and define the auxiliary parameter process by
\begin{equation}
\widebar\theta_{\ell,L}(t)
:=\Phi_t(s_\ell,a_{\ell,L}).
\end{equation}
Thus $\widebar\theta_{\ell,L}(0)=\theta_{\ell,L}(0)$,
and, by the characteristic equation \eqref{eq:wp-characteristic-flow} in Proposition~\ref{prop:continuum-wellposedness},
\[
\frac{d}{dt}\widebar\theta_{\ell,L}(t)
=v_{s_\ell}[\mu(t)](\widebar\theta_{\ell,L}(t)).
\]

Since the continuum path law $\mu(t)$ and its characteristic flow $\Phi_t$ are deterministic, each auxiliary process $\widebar\theta_{\ell,L}(\cdot)$ is a deterministic function of its initial label $a_{\ell,L}$. By Assumption~\ref{ass:trained-lln-independent-init}, the processes
$\{\widebar\theta_{\ell,L}(\cdot)\}_{\ell=0}^{L-1}$
are independent. Moreover, Proposition~\ref{prop:continuum-wellposedness} gives
\[
\operatorname{Law}(\widebar\theta_{\ell,L}(t))
=(\Phi_t(s_\ell,\cdot))_\#\mu^0_{s_\ell}
=\mu_{s_\ell}(t).
\]

The auxiliary parameters therefore follow the
continuum characteristics while retaining independence
across layers. In contrast, the finite trained parameters
$\theta_{\ell,L}(t)$ interact through the finite forward
and adjoint states. By using the same initial labels in
both systems, we obtain a natural coupling between
these two parameter families.

\subsection{Auxiliary forward LLN}

Given the independent auxiliary parameters
$\{\widebar\theta_{\ell,L}(t)\}$, define the auxiliary discrete forward
network by
\begin{equation}
\widebar z_{0,L}(t;x)=Vx, \qquad \widebar z_{\ell+1,L}(t;x)
=
\widebar z_{\ell,L}(t;x)
+
\frac1L
\phi\bigl(
\widebar z_{\ell,L}(t;x),
\widebar\theta_{\ell,L}(t)
\bigr).
\label{eq:aux-forward}
\end{equation}

\begin{lemma}[Auxiliary forward LLN]
\label{lem:aux-forward-lln}
Under Assumptions~\ref{ass:trained-lln} and~\ref{ass:trained-lln-independent-init}, there exists $C_T<\infty$,
independent of $L$, such that
\begin{equation}
\sup_{t\in[0,T]}
\max_{0\le\ell\le L}
\sup_{x\in\operatorname{supp}\rho_X}
\E
\left|
\widebar z_{\ell,L}(t;x)
-
Z_t(s_\ell;x)
\right|^2
\le
\frac{C_T}{L}.
\label{eq:aux-forward-lln}
\end{equation}
\end{lemma}

The proof is given in Appendix~\ref{app:proof-aux-forward-lln}.

\subsection{Auxiliary adjoint LLN}

Define the auxiliary discrete adjoint associated with
$\widebar z_{\ell,L}$ by
\begin{equation}
\widebar p_{L,L}(t;x,y)
=
\widebar z_{L,L}(t;x)-y,
\label{eq:aux-adjoint-terminal}
\end{equation}
and
\begin{equation}
\widebar p_{\ell,L}(t;x,y)
=
\left[
I+
\frac1L
D_z\phi
\bigl(
\widebar z_{\ell,L}(t;x),
\widebar\theta_{\ell,L}(t)
\bigr)
\right]^\top
\widebar p_{\ell+1,L}(t;x,y).
\label{eq:aux-adjoint}
\end{equation}

The proof of the adjoint LLN requires a minor additional device.
Indeed, $\widebar p_{\ell+1,L}$ is not independent of
$\widebar\theta_{\ell,L}$, since its terminal condition depends on
$\widebar z_{L,L}$, which itself depends on $\widebar\theta_{\ell,L}$.
We therefore introduce an intermediate backward process.

Define
\begin{equation}
\widetilde p_{L,L}(t;x,y)
=
Z_t(1;x)-y
\label{eq:intermediate-adjoint-terminal}
\end{equation}
and, backward for $\ell=L-1,\ldots,0$,
\begin{equation}
\widetilde p_{\ell,L}(t;x,y)
=
\left[
I+
\frac1L
D_z\phi
\bigl(
Z_t(s_\ell;x),
\widebar\theta_{\ell,L}(t)
\bigr)
\right]^\top
\widetilde p_{\ell+1,L}(t;x,y).
\label{eq:intermediate-adjoint}
\end{equation}
For every $\ell$,
$\widetilde p_{\ell+1,L}$ depends only on
$\widebar\theta_{\ell+1,L},\ldots,\widebar\theta_{L-1,L}$ and is therefore
independent of $\widebar\theta_{\ell,L}$.

The deterministic uniform bounds and stability estimates used below are
collected in Appendix~\ref{app:proof-discrete-forward-adjoint-stability}.

\begin{lemma}[Auxiliary adjoint LLN]
\label{lem:aux-adjoint-lln}
Under Assumptions~\ref{ass:trained-lln} and~\ref{ass:trained-lln-independent-init}, there exists $C_T<\infty$,
independent of $L$, such that
\begin{equation}
\sup_{t\in[0,T]}
\max_{0\le\ell\le L}
\sup_{(x,y)\in\operatorname{supp}\rho}
\E
\left|
\widebar p_{\ell,L}(t;x,y)
-
P_t(s_\ell;x,y)
\right|^2
\le
\frac{C_T}{L}.
\label{eq:aux-adjoint-lln}
\end{equation}
Moreover, the intermediate adjoint satisfies
\begin{equation}
\sup_{t\in[0,T]}
\max_{0\le\ell\le L}
\sup_{(x,y)\in\operatorname{supp}\rho}
\E
\left|
\widetilde p_{\ell,L}(t;x,y)
-
P_t(s_\ell;x,y)
\right|^2
\le
\frac{C_T}{L}.
\label{eq:aux-intermediate-adjoint-lln}
\end{equation}

\end{lemma}

The proof is given in Appendix~\ref{app:proof-aux-adjoint-lln}.

\subsection{Coupling of the trained parameters}

We now compare the finite trained parameters
$\theta_{\ell,L}(t)$ with their independent continuum characteristics
$\widebar\theta_{\ell,L}(t)$.

\begin{proposition}[Parameter coupling]\label{prop:parameter-coupling}
Under Assumptions~\ref{ass:trained-lln} and~\ref{ass:trained-lln-independent-init}, there exists $C_T<\infty$, independent of $L$,
such that
\begin{equation}
    \sup_{t\in[0,T]}
\frac1L
\sum_{\ell=0}^{L-1}
\mathbb E
\left|
\theta_{\ell,L}(t)-\widebar\theta_{\ell,L}(t)
\right|^2
\le
\frac{C_T}{L}.\label{eq:parameter-coupling-rate}
\end{equation}
Moreover, the corresponding finite and auxiliary forward states satisfy
\[
\sup_{t\in[0,T]}
\max_{0\le \ell\le L}
\sup_{x\in\operatorname{supp}\rho_X}
\mathbb E
\left|
z_{\ell,L}(t;x)-\widebar z_{\ell,L}(t;x)
\right|^2
\le
\frac{C_T}{L}.
\]
The trained adjoints also satisfy
\[
\sup_{t\in[0,T]}
\max_{0\le \ell\le L}
\sup_{(x,y)\in\operatorname{supp}\rho}
\E
\left|
p_{\ell,L}(t;x,y)-P_t(s_\ell;x,y)
\right|^2
\le
\frac{C_T}{L}.
\]
\end{proposition}

The proof is given in Appendix~\ref{app:proof-parameter-coupling}.

\subsection{Quantitative LLN for trained compositional networks}

We can now combine the independent compositional approximation with
the stability of the training dynamics.

\begin{theorem}[Quantitative  LLN for trained compositional networks]
\label{thm:trained-compositional-lln}
Under Assumptions~\ref{ass:trained-lln} and~\ref{ass:trained-lln-independent-init}, there exists $C_T<\infty$,
independent of $L$, such that
\begin{equation}
\sup_{t\in[0,T]}
\max_{0\le\ell\le L}
\sup_{x\in\operatorname{supp}\rho_X}
\E
\left|
z_{\ell,L}(t;x)
-
Z_t(s_\ell;x)
\right|^2
\le
\frac{C_T}{L}.
\label{eq:quantitative-trained-lln}
\end{equation}
In particular,
\begin{equation}
\sup_{t\in[0,T]}
\sup_{x\in\operatorname{supp}\rho_X}
\E
\left|
z_{L,L}(t;x)-Z_t(1;x)
\right|^2
\le
\frac{C_T}{L}.
\label{eq:trained-output-lln-rate}
\end{equation}
\end{theorem}

\begin{proof}
By the triangle inequality,
\[
|z_{\ell,L}-Z_t(s_\ell)|^2
\le
2|z_{\ell,L}-\widebar z_{\ell,L}|^2
+
2|\widebar z_{\ell,L}-Z_t(s_\ell)|^2.
\]
The first term is controlled by Proposition~\ref{prop:parameter-coupling}, while the second is
controlled by Lemma~\ref{lem:aux-forward-lln}. Hence
\[
\sup_{t\in[0,T]}
\max_{0\le \ell\le L}
\sup_{x\in\operatorname{supp}\rho_X}
\mathbb E
|z_{\ell,L}(t;x)-Z_t(s_\ell;x)|^2
\le
\frac{C_T}{L},
\]
which proves \eqref{eq:quantitative-trained-lln}. Taking $\ell=L$ gives \eqref{eq:trained-output-lln-rate}.
\end{proof}

\section{Central Limit Theorem for Trained Compositional Networks}
\label{sec:trained-clt}

We now study the fluctuations of the trained finite-depth network around the continuum limit established in Section~\ref{sec:trained-lln}. The main difficulty is that training couples the finite-layer parameters, even though their initialization is independent. Our strategy is to first isolate the sampling fluctuations inherited from the independent initialization, then propagate their Gaussian limit through a linearized forward--adjoint--parameter system, and finally compare this limiting system with the exact finite fluctuations.

\subsection{Sampling fluctuations and Gaussian limit}
\label{subsec:gaussian-sampling}

Fix \(T>0\). We retain the continuum notation \(Z_t(s;x)\), \(P_t(s;x,y)\), and \(\Phi_t(s,a)\) introduced in Proposition~\ref{prop:continuum-wellposedness}. For \(\ell=0,\ldots,L-1\), the independent auxiliary characteristics introduced in Section~\ref{sec:trained-lln} are given by
\[
\widebar\theta_{\ell,L}(t)=\Phi_t(s_\ell,a_{\ell,L}),
\]
where $s_\ell=\ell/L$, $a_{\ell,L}=\theta_{\ell,L}(0)$.

Let
\[
\mathcal H_Z:=L^2(\rho_X;\mathbb R^{d_z}),
\qquad
\mathcal H_P:=L^2(\rho;\mathbb R^{d_z}),
\qquad
\mathcal E:=\mathcal H_Z\oplus\mathcal H_P.
\]
Hilbert direct sums and finite Hilbert products carry the sum inner
product; in particular,
\[
\|(g,h)\|_{\mathcal E}^2
=\|g\|_{\mathcal H_Z}^2+\|h\|_{\mathcal H_P}^2.
\]

The sampling fluctuations entering the forward and adjoint equations arise from evaluating their coefficients along these independent auxiliary characteristics rather than averaging against the continuum marginal law. We therefore introduce the following centered forward and adjoint sampling profiles. For
$(t,s,a)\in[0,T]\times[0,1]\times\mathbb{R}^{d_\theta}$, the forward
profile records the deviation of the sampled coefficient from its
continuum average:
\begin{equation}
\Psi_t^Z(s,a;x)
:=
\phi
\bigl(
Z_t(s;x),
\Phi_t(s,a)
\bigr)
-
\int
\phi(Z_t(s;x),\theta)
\,\mu_s(t,d\theta),
\label{eq:Psi-Z}
\end{equation}
and the adjoint profile records the analogous
Jacobian deviation, weighted by the continuum adjoint:
\begin{equation}
\begin{aligned}
\Psi_t^P(s,a;x,y)
:={}
\Bigl[
D_z\phi
\bigl(
Z_t(s;x),
\Phi_t(s,a)
\bigr) - A_t(s;x) \Bigr]^\top P_t(s;x,y),
\end{aligned}
\label{eq:Psi-P}
\end{equation}
where $A_t(s;x)$ is the averaged state Jacobian:
\begin{equation}
A_t(s;x) := \int D_z\phi(Z_t(s;x),\theta)
\,\mu_s(t,d\theta).
\label{eq:clt-A}
\end{equation}
Viewing these profiles as functions of the data
variables, we write
\[
\Psi_t^Z(s,a)
=
\bigl[x\mapsto\Psi_t^Z(s,a;x)\bigr]
\in\mathcal H_Z, \quad
\Psi_t^P(s,a)
=
\bigl[(x,y)\mapsto\Psi_t^P(s,a;x,y)\bigr]
\in\mathcal H_P.
\]
We combine the forward and adjoint profiles into
\begin{equation}
\Psi_t(s,a)
:=
\bigl(
\Psi_t^Z(s,a),
\Psi_t^P(s,a)
\bigr)
\in\mathcal E.
\label{eq:Psi}
\end{equation}

The sampling profiles are uniformly bounded, jointly Lipschitz in their
arguments, and centered under the initial marginal laws, with
$\int\Psi_t(s,a)\,\mu_s^0(da)=0$ in $\mathcal E$.
The precise estimates are established in
Appendix~\ref{app:proof-sampling-profile-properties}.

We now accumulate these centered contributions along the depth variable. To obtain a continuous depth-indexed process, we use a piecewise affine interpolation of the corresponding partial sums:
\begin{equation}
    W_{L}(t,s) := \frac{1}{\sqrt{L}} \sum_{\ell=0 }^{L-1} \chi_{\ell,L}(s) \Psi_t(s_{\ell}, a_{\ell,L}), 
\label{eq:sampling-field-grid}
\end{equation}
where
\begin{equation}
\chi_{\ell,L}(s) = \begin{cases}
    0 , & s \leq s_{\ell}, \\
    L(s - s_{\ell}), & s_{\ell} < s < s_{\ell+1}, \\
    1, & s \geq s_{\ell+1}, 
\end{cases}
\qquad 0 \leq \ell < L.
\label{eq:sampling-interpolation-weights}
\end{equation}
In particular, at the depth grid points,
\[
W_L(t,s_k)
=
\frac{1}{\sqrt L}
\sum_{\ell=0}^{k-1}
\Psi_t(s_\ell,a_{\ell,L}),
\qquad k=0,\ldots,L.
\]
Thus \(W_L\) is the piecewise affine interpolation of the normalized partial-sum process generated by the independent centered variables
\[
\Psi_t(s_\ell,a_{\ell,L}),\qquad \ell=0,\ldots,L-1.
\]
Its forward and adjoint components are denoted by \(W_L^Z\) and
\(W_L^P\), so that \(W_L=(W_L^Z,W_L^P)\). Their pointwise values
\(W_L^Z(t,s;x)\) and \(W_L^P(t,s;x,y)\) are obtained by replacing
\(\Psi_t\) in \eqref{eq:sampling-field-grid} with
\(\Psi_t^Z(\cdot;x)\) and \(\Psi_t^P(\cdot;x,y)\), respectively.
The corresponding Gaussian limit is determined by their depthwise covariance. Let \(W=(W^Z,W^P)\) be the centered Gaussian field with covariance
\begin{equation}
\begin{aligned}
\E
\Bigl[
\langle W(t,s),h\rangle_{\mathcal E}
\langle W(t',r),k\rangle_{\mathcal E}
\Bigr] =
\int_0^{s\wedge r}
\int
\langle\Psi_t(u,a),h\rangle_{\mathcal E}
\langle\Psi_{t'}(u,a),k\rangle_{\mathcal E}
\,\mu_u^0(da)\,du, \quad h, k\in\mathcal E.
\end{aligned}
\label{eq:W-covariance}
\end{equation}
For vectors $u,v$ in a real Hilbert space $H$, we use
the rank-one operator $(u\otimes v)h:=\langle v,h\rangle_Hu$,
$h\in H$.
For any finite collection $(t_i,s_i)_{i=1}^m$, the
corresponding covariance operator on $\mathcal E^m$
can be written as
\[
\Sigma
=
\int_0^1\int_{\mathbb R^{d_\theta}}
F(u,a)\otimes F(u,a)\,\mu_u^0(da)\,du, \quad F(u,a) =
\bigl(
\mathbf 1_{\{u\le s_i\}}\Psi_{t_i}(u,a)
\bigr)_{i=1}^m.
\]
By the boundedness established in
Appendix~\ref{app:proof-sampling-profile-properties}, $\Sigma$ is positive
semidefinite and trace class. These covariance operators are
consistent under coordinate projections and
therefore determine a centered $\mathcal E$-valued
Gaussian field.

\begin{proposition}[Functional CLT for the sampling field]
\label{prop:sampling-field}

Under Assumptions~\ref{ass:trained-lln} and \ref{ass:trained-lln-independent-init},
\[
W_L \Longrightarrow W \qquad \text{ in }C\bigl([0,T]\times[0,1]; \mathcal E \bigr).
\]

\end{proposition}

The proof is given in Appendix~\ref{app:proof-sampling-field}.

\subsection{Limiting trained fluctuation system}
\label{subsec:limiting-trained-fluctuations}

The sampling field introduced in Section~\ref{subsec:gaussian-sampling} describes the fluctuations
inherited from the independent auxiliary characteristics. We now formulate
their propagation through the coupled forward, adjoint, and parameter
dynamics. We first work with a deterministic forcing
\begin{equation}\label{eq:linear-fluctuation-forcing}
 w=(w^Z,w^P)\in C([0,T]\times[0,1];\mathcal E),
 \qquad w(t,0)=0\quad (t\in[0,T]),
\end{equation}
and subsequently apply the resulting linear solution map to the Gaussian
field $W$.

The forward and adjoint responses will be denoted by $G$ and $H$, with values
in $\mathcal H_Z$ and $\mathcal H_P$, respectively. The parameter response
also depends on the initial label $a$: the reference characteristic is
$\Phi_t(s,a)$ at depth $s$. Introduce
\[
 \nu_0(ds,da):=ds\,\mu_s^0(da),\qquad
 \mathcal H_\Theta:=L^2(\nu_0;\mathbb R^{d_\theta}).
\]
We denote the parameter response by $Q_t\in\mathcal H_\Theta$; thus $Q_t$
is initially understood as an equivalence class of functions of $(s,a)$.
A distinguished pointwise representative will be specified below.

\smallskip
\paragraph{Linearized forward and adjoint operators.} Recall the averaged Jacobian \(A_t(s;x)\) defined in \eqref{eq:clt-A}, and define
\[
B_t(s;x):=\int_{\mathbb R^{d_\theta}}D_z^2\phi(Z_t(s;x),\theta)\,\mu_s(t,d\theta),
\]
where the second derivative is regarded as an element of \(\mathcal L(\mathbb R^{d_z},\mathbb R^{d_z\times d_z})\).
Here $\mathcal L(E,F)$ denotes the space of bounded
linear maps from $E$ to $F$, equipped with the operator norm.

The matrix field \(A_t(s;\cdot)\) induces bounded multiplication operators on \(\mathcal H_Z\) and \(\mathcal H_P\), given by
\[
\begin{aligned}
(A_t(s)g)(x)&:=A_t(s;x)g(x),\\
(A_t(s)^\top h)(x,y)&:=A_t(s;x)^\top h(x,y).
\end{aligned}
\]
Similarly, \(B_t(s;\cdot)\) induces a linear operator from \(\mathcal H_Z\) to \(L^2(\rho_X;\mathbb R^{d_z\times d_z})\), defined by
\[
(B_t(s)[g])(x):=B_t(s;x)[g(x)].
\]
In particular, \(\big(B_t(s)[g]\big)^\top P_t(s)\) denotes the \(\mathcal H_P\)-valued function
\begin{equation}\label{eq:linear-fluctuation-B-adjoint}
(x,y)\longmapsto
(B_t(s;x)[g(x)])^\top P_t(s;x,y).
\end{equation}
These operators describe the contributions of forward-state perturbations to the linearized forward and adjoint equations.

The motion of the parameter characteristics produces two further
coefficients. For a measurable depth--label profile $Q$, define
\begin{equation}\label{eq:linear-fluctuation-CD}
 \begin{aligned}
 (C_t(s)[Q])(x)
 &:=\int_{\mathbb R^{d_\theta}}
 D_\theta\phi\bigl(Z_t(s;x),\Phi_t(s,a)\bigr)
 [Q(s,a)]\,\mu_s^0(da),\\
 (D_t(s)[Q])(x)
 &:=\int_{\mathbb R^{d_\theta}}
 D_\theta D_z\phi\bigl(Z_t(s;x),\Phi_t(s,a)\bigr)
 [Q(s,a)]\,\mu_s^0(da).
 \end{aligned}
\end{equation}
For each $s$, these formulas act on a label profile in $L^2(\mu_s^0;\mathbb R^{d_\theta})$; their values are, respectively, $\mathbb{R}^{d_z}$-valued and $\mathbb{R}^{d_z \times d_z}$-valued functions of $x$.
For $Q\in\mathcal H_\Theta$, the sections $Q(s,\cdot)$, and hence
$C_t(s)[Q]$ and $D_t(s)[Q]$, are defined for almost every $s$.
In the adjoint equation, $\bigl(D_t(s)[Q]\bigr)^\top P_t(s)$ is interpreted
in $\mathcal H_P$, as in~\eqref{eq:linear-fluctuation-B-adjoint}.
The terms $C_t(s)[Q]$ and
$\bigl(D_t(s)[Q]\bigr)^\top P_t(s)$ are Bochner integrable in depth,
and their integrals are independent of the representative of $Q$;
the corresponding estimates are proved in
Appendix~\ref{app:proof-linear-state-bounds}.

\medskip
\paragraph{Linearized parameter operators.}
The derivative of the continuum velocity along the reference
characteristic is the matrix $M_t(s,a)$, defined by
\begin{equation}\label{eq:linear-fluctuation-M}
 M_t(s,a)u
 :=-\mathbb E_{(x,y)\sim\rho}\!\left[
   \bigl(D_\theta^2\phi(Z_t(s;x),\Phi_t(s,a))[u]\bigr)^\top
   P_t(s;x,y)\right],
 \quad u\in\mathbb R^{d_\theta}.
\end{equation}
Perturbations of the forward and adjoint states enter through
\begin{equation}\label{eq:linear-fluctuation-F}
 \begin{aligned}
 F_t(s,a;g,h):=-\mathbb E_{(x,y)\sim\rho}\!\Bigl[&
 \bigl(D_zD_\theta\phi(Z_t(s;x),\Phi_t(s,a))[g(x)]\bigr)^\top
 P_t(s;x,y)\\
 &+D_\theta\phi(Z_t(s;x),\Phi_t(s,a))^\top h(x,y)\Bigr],
 \end{aligned}
\end{equation}
where $g\in\mathcal H_Z$ and $h\in\mathcal H_P$.
Their operator-valued counterparts are
\[
 \begin{aligned}
 (\mathcal M_t[Q])(s,a)&:=M_t(s,a)Q(s,a),
 &&Q\in\mathcal H_\Theta,\\
 (\mathcal F_t(\widetilde{g},\widetilde{h}))(s,a)&:=F_t(s,a;\widetilde{g}(s),\widetilde{h}(s)),
 && \widetilde{g}\in C([0,1];\mathcal H_Z),\quad \widetilde{h} \in C([0,1];\mathcal H_P).
 \end{aligned}
\]
Here $\mathcal M_t$ acts on the parameter response itself, whereas
$\mathcal F_t$ couples it to the forward--adjoint responses.

\paragraph{The coupled system.}
We seek the forward, adjoint, and parameter responses $(G,H,Q)$
in the product spaces
\[
 \mathcal Y
 :=C([0,T]\times[0,1];\mathcal H_Z)
 \times C([0,T]\times[0,1];\mathcal H_P)
 \times C([0,T];\mathcal H_\Theta).
\]
We equip $\mathcal Y$ with the sum of the three
component supremum norms.
The limiting trained fluctuation equations are
\begin{subequations}\label{eq:linear-fluctuation-system}
\begin{align}
 G_t(s)
 &=w_t^Z(s)+\int_0^s
   \bigl(A_t(r)G_t(r)+C_t(r)[Q_t]\bigr)\,dr,
 \label{eq:linear-fluctuation-forward}\\
 H_t(s)
 &=G_t(1)+w_t^P(1)-w_t^P(s)\notag\\
 &\quad+\int_s^1\!\Bigl(A_t(r)^\top H_t(r)
  +\bigl(B_t(r)[G_t(r)]\bigr)^\top P_t(r)
  +\bigl(D_t(r)[Q_t]\bigr)^\top P_t(r)\Bigr)\,dr,
 \label{eq:linear-fluctuation-adjoint}\\
 Q_t
 &=\int_0^t\bigl(\mathcal M_r[Q_r]
          +\mathcal F_r(G_r,H_r)\bigr)\,dr
 \quad\text{in }\mathcal H_\Theta,
 \label{eq:linear-fluctuation-parameter}\\
 Q_0&=0\quad\text{in }\mathcal H_\Theta.
 \label{eq:linear-fluctuation-initial}
\end{align}
\end{subequations}
The first two identities hold in $\mathcal H_Z$ and $\mathcal H_P$
for every $(t,s)$, respectively; all integrals are Bochner integrals.
In the adjoint equation, $G_t(1)\in\mathcal H_Z$ is identified with
its canonical lift $(x,y)\mapsto G_t(1;x)$ in $\mathcal H_P$.
The boundary conditions $G_t(0)=0$ and $H_t(1)=G_t(1)$ follow from
the equations \eqref{eq:linear-fluctuation-forward}-\eqref{eq:linear-fluctuation-adjoint} and the condition $w(t,0)=0$.

For the well-posedness and training-time regularity arguments below,
and for the CLT in Section~\ref{subsec:trained-functional-clt}, we impose
the following strengthened regularity condition.

\begin{assumption}[CLT regularity]
\label{ass:clt}
Assumption~\ref{ass:trained-lln} holds,
$\phi\in C^3$,
and all third derivatives of $\phi$ in $(z,\theta)$ are uniformly bounded.
\end{assumption}
Constants in this subsection may depend on $T$, $C_0$,
$V$, and the regularity and data bounds; under
Assumption~\ref{ass:clt}, these include the third-derivative bounds.
They are independent of $L$, grid indices, and initialization samples.

The training-time coefficient estimates used in the following result are
proved in Appendix~\ref{app:proof-linear-coefficient-time}.

\begin{proposition}[Linear fluctuation system]
\label{prop:linear-fluctuation-system}
Under Assumption~\ref{ass:clt}, for every forcing $w$
satisfying~\eqref{eq:linear-fluctuation-forcing},
system~\eqref{eq:linear-fluctuation-system} admits a unique solution
$(G,H,Q)\in\mathcal Y$ in the Hilbert-valued integral sense.
Moreover, the parameter component $Q$ admits a
jointly measurable pointwise representative $q^w$ such that, for every
$(s,a)$, the map $t\mapsto q_t^w(s,a)$ is the unique continuously
differentiable solution of the initial-value problem
\[
 \partial_tq_t^w(s,a)
 =M_t(s,a)q_t^w(s,a)
 +F_t\bigl(s,a;G_t(s),H_t(s)\bigr),\qquad
 q_0^w(s,a)=0.
\]
This representative satisfies $Q_t=[q_t^w]$ in
$\mathcal H_\Theta$.
There exists $C_T<\infty$, independent of $w$, such that
\[
 \|G\|_{C([0,T]\times[0,1];\mathcal H_Z)}
 +\|H\|_{C([0,T]\times[0,1];\mathcal H_P)}
 +\sup_{t,s,a}|q_t^w(s,a)|
 \le C_T\|w\|_{C([0,T]\times[0,1];\mathcal E)}.
\]
Consequently, the solution map
$\mathcal S:w\mapsto(G,H,Q)$ is linear and continuous.
\end{proposition}

The proof is given in Appendix~\ref{app:proof-linear-fluctuation-system}.

Finally, the Gaussian field $W=(W^Z,W^P)$ from Proposition~\ref{prop:sampling-field}
satisfies $W(t,0)=0$ almost surely, by~\eqref{eq:W-covariance} and continuity.
Under Assumption~\ref{ass:clt}, we may therefore define
\[
 (G,H,Q):=\mathcal S(W).
\]
Since $\mathcal S$ is linear and continuous by Proposition~\ref{prop:linear-fluctuation-system}, this limiting fluctuation
triple is jointly centered Gaussian.

\subsection{Trained compositional CLT}
\label{subsec:trained-functional-clt}

We compare the exact trained fluctuations with the linear response of
Section~\ref{subsec:limiting-trained-fluctuations}, driven by the same
sampling field $W_L$. This comparison yields asymptotic linearization
and the trained functional CLT.

For $\ell=0,\ldots,L$, the forward fluctuation
records the $\sqrt L$-scaled deviation from the continuum state:
\begin{equation}
G_L(t,s_\ell;x) := \sqrt L \Bigl[ z_{\ell,L}(t;x) - Z_t(s_\ell;x) \Bigr].
\label{eq:GL}
\end{equation}
The adjoint fluctuation records the analogous
deviation from the continuum adjoint:
\begin{equation}
H_L(t,s_\ell;x,y) := \sqrt L \Bigl[ p_{\ell,L}(t;x,y) - P_t(s_\ell;x,y) \Bigr].
\label{eq:HL}
\end{equation}

For $\ell=0,\ldots,L-1$, the parameter fluctuation
measures the scaled deviation from the auxiliary characteristic with the
same initial label:
\begin{equation}
Q_{\ell,L}(t)
:=
\sqrt L
\Bigl[
\theta_{\ell,L}(t)
-
\Phi_t(s_\ell,a_{\ell,L})
\Bigr], \qquad Q_{\ell,L}(0)=0.
\label{eq:QL}
\end{equation}

We extend $G_L$ and $H_L$ to the entire depth
interval $[0,1]$ by piecewise affine interpolation
between the grid points. The parameter fluctuations
$Q_{\ell,L}$ remain indexed by the discrete layers.

For comparison, let
\[
(\widehat G_L,\widehat H_L,\widehat Q_L):= \mathcal{S}(W_L),
\]
where $\mathcal S$ is the solution map of
\eqref{eq:linear-fluctuation-system} and $W_L$ is defined in
\eqref{eq:sampling-field-grid}. Write
$\widehat q_L(t,s,a)=q_t^{W_L}(s,a)$ for the canonical pointwise
representative of the parameter component furnished by
Proposition~\ref{prop:linear-fluctuation-system}.

\begin{lemma}[Asymptotic linearization of the trained fluctuation system]
\label{lem:trained-linearization}
 
Under Assumptions~\ref{ass:trained-lln-independent-init} and~\ref{ass:clt}, as $L\to\infty$,
\[
\sup_{t\in[0,T]}\sup_{s\in[0,1]} \|G_L(t,s)-\widehat G_L(t,s)\|_{\mathcal H_Z} \xrightarrow{\mathbb P} 0,
\]
and
\[
\sup_{t\in[0,T]}\sup_{s\in[0,1]} \|H_L(t,s)-\widehat H_L(t,s)\|_{\mathcal H_P} \xrightarrow{\mathbb P}0.
\]
Moreover, for the parameter fluctuations,
\[
\sup_{t\in[0,T]}
\left(
\frac1L
\sum_{\ell=0}^{L-1}
\left|
Q_{\ell,L}(t)
-
\widehat q_L(t,s_\ell,a_{\ell,L})
\right|^2
\right)^{1/2}
\xrightarrow{\mathbb P}0.
\]

In particular, writing $\pi_{G,H}$ for the projection from
$\mathcal Y$ onto its forward and adjoint components, we have
\[
(G_L,H_L) - \pi_{G,H}\mathcal{S}(W_L) \xrightarrow{\mathbb P}0
\]
in
\[
C([0,T]\times[0,1];\mathcal{H}_Z) \times C([0,T]\times[0,1];\mathcal{H}_P).
\]
\end{lemma}

The proof of Lemma~\ref{lem:trained-linearization} consists of comparing the exact finite fluctuations with the linear response driven by the same sampling field. We first expand the finite forward, adjoint, and parameter equations around the continuum states and auxiliary characteristics. Uniform fourth-moment estimates for the finite fluctuations, established in Lemma~\ref{lem:finite-fluctuation-fourth-moment}, ensure that the accumulated nonlinear Taylor remainders vanish at the fluctuation scale.

A more delicate issue arises when replacing the sampled linearized coefficients by their continuum averages. The resulting weighted sampling errors involve random weights that depend on the same initialization labels as the sampled coefficients, so a direct independence argument is not available. To overcome this difficulty, we exploit the linearity of the solution map to represent these errors as double sums of kernels centered separately in their two label variables. This representation allows us to control their fourth moments and establish their uniform convergence to zero in probability (Lemma~\ref{lem:weighted-sampling}).

The remaining discretization errors are controlled through the depth regularity of the continuum coefficients and the depth moduli of continuity of the linear comparison fields (Lemma~\ref{lem:riemann-errors}). Once these error terms have been shown to vanish, forward and backward discrete Gronwall estimates control the state discrepancies in terms of the parameter discrepancy. A final Gronwall argument in training time closes the coupled estimates, and interpolation extends the convergence from the depth grid to the continuous depth interval.

The detailed proof is given in Appendix~\ref{app:proof-trained-linearization}.

Asymptotic linearization transfers the sampling-field CLT through the
continuous solution map $\mathcal S$, yielding the trained functional
CLT.

\begin{theorem}[Functional CLT for trained compositional networks]
\label{thm:trained-functional-clt}

Suppose that Assumptions~\ref{ass:trained-lln-independent-init} and~\ref{ass:clt} hold.

Let $W = (W^Z,W^P)$ be the Gaussian field defined by \eqref{eq:W-covariance} and $(G,H,Q) = \mathcal S(W)$ be the unique solution of \eqref{eq:linear-fluctuation-system}.

Then
\begin{equation}
(G_L,H_L)
\Longrightarrow
(G,H) \quad \text{ in } C \bigl( [0,T]\times[0,1]; \mathcal H_Z \bigr) \times C \bigl( [0,T]\times[0,1]; \mathcal H_P \bigr). 
\label{eq:joint-trained-CLT}
\end{equation}

In particular,
\begin{equation}
\sqrt L \Bigl[ z_{L,L}(t;\cdot) - Z_t(1;\cdot) \Bigr] \Longrightarrow G(t, 1;\cdot) \quad \text{ in } C \bigl( [0,T]; L^2(\rho_X;\R^{d_z}) \bigr). \label{eq:trained-terminal-functional-clt}
\end{equation}

Moreover, $(G,H,Q)$ is jointly centered Gaussian.
\end{theorem}

\begin{proof}
Let
\[
\mathcal B := C([0,T]\times[0,1];\mathcal{H}_Z)
\times C([0,T]\times[0,1];\mathcal{H}_P),
\]
and let $\pi_{G,H}:\mathcal Y\to\mathcal B$ denote the
projection onto the first two components.

By Proposition~\ref{prop:sampling-field},
\[
W_L\Rightarrow W
\quad\text{in }C([0,T]\times[0,1];\mathcal E).
\]
Since the solution map $\mathcal{S}$ is continuous by Proposition~\ref{prop:linear-fluctuation-system}, the continuous mapping theorem gives
\[
\pi_{G,H}\mathcal S(W_L) \Rightarrow \pi_{G,H}\mathcal S(W)=(G,H) \quad\text{in }\mathcal B.
\]

On the other hand, Lemma~\ref{lem:trained-linearization} yields
\[
\|(G_L,H_L)-\pi_{G,H}\mathcal S(W_L)\|_{\mathcal B}
\xrightarrow{\mathbb P}0.
\]
Therefore, Slutsky's theorem implies
\[
(G_L,H_L)\Rightarrow(G,H)
\quad\text{in }\mathcal B,
\]
proving \eqref{eq:joint-trained-CLT}.

Since evaluation at $s=1$ is continuous from
$C([0,T]\times[0,1];\mathcal H_Z)$ to $C([0,T];\mathcal H_Z)$,
another application of the continuous mapping
theorem gives
\[
G_L(\cdot,1)\Rightarrow G(\cdot, 1) \quad\text{in }C([0,T];\mathcal H_Z).
\]
By the definition of $G_L$, this is precisely \eqref{eq:trained-terminal-functional-clt}.

Finally, $W$ is centered Gaussian, and $\mathcal S$ is
linear and continuous. Hence $(G,H,Q)=\mathcal S(W)$
is jointly centered Gaussian.
\end{proof}

\subsection{Training loss and prediction variability}

Theorem~\ref{thm:trained-functional-clt} characterizes the leading-order
fluctuations of the trained network output. We now investigate
how these fluctuations manifest themselves in two quantities of
interest: the training loss and the discrepancy between the
predictions of independently initialized networks.

We first consider the training loss. Although the loss is
determined by the network output, its fluctuations need not
capture all the variability present in the output.

\begin{corollary}[Functional CLT for the training loss]
\label{cor:training-loss-functional-clt}
Suppose that Assumptions~\ref{ass:trained-lln-independent-init} and~\ref{ass:clt} hold. Define
\[
\Lambda_L(t):=\sqrt L\bigl[\Lcal_L(\Theta^L(t))-\Lcal(\mu(t))\bigr].
\]
Then, as $L\to\infty$,
\[
\Lambda_L\Rightarrow\Lambda
\quad\text{in }C([0,T];\mathbb R),
\]
where
\[
\Lambda(t)
=\E_{(x,y)\sim\rho}\bigl[(Z_t(1;x)-y)^\top G(t,1;x)\bigr]
=\langle P_t(1),G(t,1)\rangle_{\mathcal H_P}.
\]
Here elements of $\mathcal H_Z$ are identified with their canonical lifts
$(x,y)\mapsto g(x)$ in $\mathcal H_P$; this identification is isometric.
The limit is a centered Gaussian process, possibly degenerate.
\end{corollary}

\begin{proof}
By \eqref{eq:finite-loss}, \eqref{eq:continuum-loss}, and the terminal
condition in \eqref{eq:continuum-adjoint}, the exact expansion of the squared
loss gives
\[
\Lambda_L(t)
=\langle P_t(1),G_L(t,1)\rangle_{\mathcal H_P}
+\frac{1}{2\sqrt L}\|G_L(t,1)\|_{\mathcal H_Z}^2.
\]
Theorem~\ref{thm:trained-functional-clt} gives
$G_L(\cdot,1)\Rightarrow G(\cdot,1)$ in
$C([0,T];\mathcal H_Z)$. Its supremum norm is therefore bounded in
probability, so
\[
\sup_{t\in[0,T]}\frac{1}{2\sqrt L}\|G_L(t,1)\|_{\mathcal H_Z}^2
\xrightarrow{\mathbb P}0.
\]
Estimates~\eqref{eq:wp-adjoint-bound} and~\eqref{eq:wp-state-adjoint-time-lipschitz}
give $P_\cdot(1)\in C([0,T];\mathcal H_P)$ with bounded supremum norm.
By Cauchy--Schwarz, the map
\[
g\longmapsto\bigl[t\mapsto\langle P_t(1),g(t)\rangle_{\mathcal H_P}\bigr]
\]
is continuous linear from $C([0,T];\mathcal H_Z)$ to
$C([0,T];\mathbb R)$. The continuous mapping theorem and Slutsky's theorem
yield the claimed convergence. Since $G$ is centered Gaussian, its image
under this map is also centered Gaussian.
\end{proof}

The limiting loss fluctuation depends on the output fluctuation
only through its inner product with the continuum residual
$P_t(1)$. Thus, output fluctuations that are orthogonal to
this residual do not contribute to the leading-order loss
fluctuation. In particular, the first-order loss fluctuation
may vanish even when the output fluctuation is nontrivial, as in the following remark.

\begin{remark}[Vanishing continuum loss]
\label{rem:vanishing-continuum-loss}
If $\Lcal(\mu(t_*))=0$ at a fixed $t_*\in[0,T]$, then
$P_{t_*}(1)=0$ in $\mathcal H_P$. The same exact expansion and the
continuous mapping theorem give
\[
L\Lcal_L(\Theta^L(t_*))
=\frac12\|G_L(t_*,1)\|_{\mathcal H_Z}^2
\Rightarrow\frac12\|G(t_*,1)\|_{\mathcal H_Z}^2.
\]
\end{remark}

The preceding results show that variability in the training
loss may not fully reflect variability in the network output.
Indeed, networks trained from independent initializations
may attain similar training losses while producing different
predictions. This motivates us to quantify prediction variability
directly by considering the mean-square discrepancy between the
outputs of two independently initialized networks.

\begin{corollary}[Initialization-induced prediction variability]
\label{cor:initialization-prediction-variability}
Suppose that Assumptions~\ref{ass:trained-lln-independent-init}
and~\ref{ass:clt} hold. Let $z^{(1)}_{\ell,L}$ and $z^{(2)}_{\ell,L}$
be two copies of the finite-depth network with the same architecture,
data distribution, depth-dependent initialization laws, and deterministic
gradient-flow training dynamics, but independent initialization samples.
Then, as $L\to\infty$,
\begin{equation}
\sqrt L\bigl[
z^{(1)}_{L,L}(\cdot;\cdot)-z^{(2)}_{L,L}(\cdot;\cdot)
\bigr]
\Rightarrow \sqrt{2}\,G(\cdot,1;\cdot)
\quad\text{in }C([0,T];\mathcal H_Z),
\label{eq:independent-prediction-functional-clt}
\end{equation}
where $G$ is the limiting forward fluctuation field in
Theorem~\ref{thm:trained-functional-clt}.
Moreover, for every fixed $t\in[0,T]$,
\begin{equation}
\lim_{L\to\infty}
L\,\E\bigl\|
z^{(1)}_{L,L}(t;\cdot)-z^{(2)}_{L,L}(t;\cdot)
\bigr\|_{\mathcal H_Z}^{2}
=2\,\E\|G(t,1)\|_{\mathcal H_Z}^{2}
=2\operatorname{Tr}(K_t),
\label{eq:independent-prediction-mean-square}
\end{equation}
where $K_t$ is the covariance operator of the centered
$\mathcal H_Z$-valued Gaussian random variable $G(t,1)$.
The limiting covariance may be degenerate.
\end{corollary}

\begin{proof}
Both copies have the same deterministic continuum state $Z$.
As in~\eqref{eq:GL}, define, for $j=1,2$,
\[
G_L^{(j)}(t,1)
:=\sqrt L\bigl[z_{L,L}^{(j)}(t;\cdot)-Z_t(1;\cdot)\bigr].
\]
Since the initialization samples are independent and training
is deterministic, the two fluctuation processes are independent
for each $L$. Theorem~\ref{thm:trained-functional-clt} therefore
gives the joint convergence
\[
\bigl(G_L^{(1)}(\cdot,1),G_L^{(2)}(\cdot,1)\bigr)
\Rightarrow
\bigl(G^{(1)}(\cdot,1),G^{(2)}(\cdot,1)\bigr)
\quad\text{in }C([0,T];\mathcal H_Z)^2,
\]
where $G^{(1)}$ and $G^{(2)}$ are independent copies of $G$.
By the continuous mapping theorem,
\[
\begin{aligned}
\sqrt L\bigl[
z_{L,L}^{(1)}(\cdot;\cdot)-z_{L,L}^{(2)}(\cdot;\cdot)
\bigr] =G_L^{(1)}(\cdot,1)-G_L^{(2)}(\cdot,1)\Rightarrow G^{(1)}(\cdot,1)-G^{(2)}(\cdot,1)
\end{aligned}
\]
in $C([0,T];\mathcal H_Z)$.
Since $G^{(1)}$ and $G^{(2)}$ are independent copies of
the centered Gaussian field $G$,
\[
G^{(1)}(\cdot,1)-G^{(2)}(\cdot,1)
\overset{d}{=}\sqrt{2}\,G(\cdot,1).
\]
This proves~\eqref{eq:independent-prediction-functional-clt}.

Fix $t\in[0,T]$. Since $\rho_X$ is a probability measure,
$\|g\|_{\mathcal H_Z}^4\leq\|g\|_{L^4(\rho_X)}^4$.
Lemma~\ref{lem:finite-fluctuation-fourth-moment} and
$\|a-b\|^4\leq8(\|a\|^4+\|b\|^4)$ thus imply
\[
\sup_{L\geq1}
\E\bigl\|G_L^{(1)}(t,1)-G_L^{(2)}(t,1)
\bigr\|_{\mathcal H_Z}^{4}<\infty.
\]
Thus the nonnegative random variables $\|G_L^{(1)}(t,1)-G_L^{(2)}(t,1)\|_{\mathcal H_Z}^2$ have uniformly bounded second moments and are therefore uniformly integrable. On the other hand, evaluating
\eqref{eq:independent-prediction-functional-clt} at time $t$
and applying the continuous mapping theorem give
\[
\|G_L^{(1)}(t,1)-G_L^{(2)}(t,1)\|_{\mathcal H_Z}^2 \Rightarrow 2\|G(t,1)\|_{\mathcal H_Z}^2.
\]
Uniform integrability therefore yields
\[
\lim_{L\to\infty}\E \|G_L^{(1)}(t,1)-G_L^{(2)}(t,1)\|_{\mathcal H_Z}^2
=2\E\|G(t,1)\|_{\mathcal H_Z}^2.
\]
By the definition of $G_L^{(1)}$ and $G_L^{(2)}$, this proves the first equality in
\eqref{eq:independent-prediction-mean-square}.
The second follows from the covariance-trace identity
for the centered, square-integrable
$\mathcal H_Z$-valued random variable $G(t,1)$.
\end{proof}

The trace of the limiting output covariance operator determines the leading-order mean-square prediction discrepancy between independent training runs. Corollary~\ref{cor:initialization-prediction-variability} thus complements the loss CLT by providing a direct characterization of initialization-induced variability in network predictions.

\section{Discussion and Outlook}
\label{sec:discussion}

The quantitative law of large numbers shows that depth-induced averaging
persists throughout training in the fixed-width, large-depth regime,
despite the dependencies introduced by gradient flow.
The functional central limit theorem further identifies the leading-order
random correction to the deterministic continuum approximation, jointly
in training time and depth. Together, these results provide a statistical
description of finite-depth training dynamics beyond the deterministic
continuum limit.

An important feature of the limiting fluctuation system is
the separation between sampling fluctuations along independent
continuum characteristics and their propagation through the
coupled training dynamics. The former are described by the
Gaussian sampling field, whose covariance is determined by
the initialization laws and the continuum characteristics,
while the latter is governed by the coupled linear
forward--adjoint--parameter equations. This representation
provides a framework for investigating how initialization-induced
fluctuations are amplified or attenuated during training,
and how they are correlated across training times.

The present analysis is subject to several restrictions. We consider
inverse-depth residual scaling, independent layerwise initialization,
and continuous-time gradient flow over a fixed finite training-time
interval. The regularity assumptions on the residual block, in
particular the global bounds on its derivatives, exclude many commonly
used architectures, such as blocks of the form $U_2\sigma(U_1z)$ with
unconstrained trainable weight matrices $U_1$ and $U_2$.
These assumptions allow us to obtain depth-uniform stability estimates
and to control the nonlinear remainders arising in the fluctuation
analysis. Extending the results to residual blocks with unbounded
derivatives would require additional a priori control of the parameter
and state dynamics.

Several directions remain open. A natural one is to study the long-time
behavior of the limiting fluctuations and, in particular, whether and
under what conditions training suppresses initialization-induced
variability. Recent results on uniform-in-time propagation of chaos for
shallow networks in the infinite-width regime \cite{glasgow2026uniform}
motivate the search for analogous stability mechanisms in the
large-depth setting. Another direction is to extend the fluctuation
analysis to discrete-time and stochastic optimization algorithms; for
stochastic gradient methods, minibatch sampling introduces an additional
source of randomness that may interact with the fluctuations originating
from initialization. Finally, it would be of interest to understand how
the limiting covariance structure depends on the initialization laws and
the choice of residual block.

\appendix
\section{Proofs for Section~\ref{sec:well-posed-continuum}}
\label{app:well-posed-continuum-proofs}

\subsection{Proof of Proposition~\ref{prop:continuum-wellposedness}}
\label{app:proof-continuum-wellposedness}

\begin{proof}
We divide the proof into four steps. Throughout, $C$ depends only on the regularity
bounds, $V$, and the data support, and $C_T$ may also depend on $T$ and $C_0$;
these constants may increase between estimates. For measurable
profiles, depth equations are understood in the integral sense
(equivalently, almost everywhere in depth).

\medskip
\noindent
\textbf{Step 1: Forward--adjoint well-posedness for a prescribed marginal profile.}

\smallskip
\noindent\textbf{Forward-state bound.}
Let $m=\{m_s\}_{s\in[0,1]}$ be a measurable probability profile. Define $Z^{m}$ by
\begin{equation}
\partial_s Z^{m}(s;x)=\int\phi(Z^{m}(s;x),\theta)\,m_s(d\theta),
\qquad Z^{m}(0;x)=Vx.
\label{eq:wp-forward-equation}
\end{equation}
Since $s\mapsto m_s$ is measurable, the vector field on the right-hand side of \eqref{eq:wp-forward-equation} is measurable in $s$. Moreover, by Assumption~\ref{ass:trained-lln}~(ii), it is globally Lipschitz in the state variable with Lipschitz constant $C_\phi$, and \eqref{eq:phi-linear-growth} gives a linear growth bound. Hence, by the Carathéodory existence and uniqueness theorem (see \cite[Section~2.3]{teschl2012ordinary}), \eqref{eq:wp-forward-equation} admits a unique absolutely continuous solution on $[0,1]$. Its integral equation yields
\begin{equation}
|Z^{m}(s;x)|\le |Vx|+C_\phi\int_0^s|Z^{m}(r;x)|\,dr.
\label{eq:wp-forward-gronwall-input}
\end{equation}
Gronwall gives $|Z^{m}(s;x)|\le |Vx|e^{C_\phi s}$, so compactness of
$\supp\rho_X$ implies
\begin{equation}
\sup_m\sup_{s\in[0,1]}\sup_{x\in\supp\rho_X}|Z^{m}(s;x)|\le C.
\label{eq:wp-z-bound}
\end{equation}

\smallskip
\noindent\textbf{Adjoint bound.}
We next bound the solution of the linear terminal-value equation
\begin{equation}
\begin{aligned}
-\partial_s P^{m}(s;x,y)&=A^m(s;x)^\top P^{m}(s;x,y),
&P^{m}(1;x,y)&=Z^{m}(1;x)-y,\\
A^m(s;x)&:=\int D_z\phi(Z^{m}(s;x),\theta)\,m_s(d\theta).
\end{aligned}
\label{eq:wp-adjoint-equation}
\end{equation}
The derivative bound in Assumption~\ref{ass:trained-lln}~(ii) gives
\begin{equation}
\sup_m\sup_{s\in[0,1]}\sup_{x\in\supp\rho_X}\|A^m(s;x)\|
\le C_\phi.
\label{eq:wp-A-bound}
\end{equation}
Thus the adjoint exists uniquely, and its integral equation gives
\begin{equation}
\begin{aligned}
|P^{m}(s;x,y)|
&\le |P^{m}(1;x,y)|+\int_s^1\|A^m(r;x)\|\,|P^{m}(r;x,y)|\,dr\\
&\le C+C_\phi\int_s^1|P^{m}(r;x,y)|\,dr.
\end{aligned}
\label{eq:wp-adjoint-gronwall-input}
\end{equation}
Here the terminal value is bounded by \eqref{eq:wp-z-bound} and
compactness of $\supp\rho$, and the coefficient by
\eqref{eq:wp-A-bound}. Backward Gronwall applied to
\eqref{eq:wp-adjoint-gronwall-input} yields
\begin{equation}
\sup_m\sup_{s\in[0,1]}\sup_{(x,y)\in\supp\rho}|P^{m}(s;x,y)|\le C.
\label{eq:wp-p-bound}
\end{equation}

\smallskip
\noindent\textbf{Uniform velocity bound.}
We bound the coordinate velocity, defined by
\begin{equation}
v_s[m](\theta):=-\E_{(x,y) \sim \rho}
\left[D_\theta\phi(Z^{m}(s;x),\theta)^\top P^{m}(s;x,y)\right].
\label{eq:wp-velocity-definition}
\end{equation}
The uniform bound on $D_\theta\phi$ and \eqref{eq:wp-p-bound} give
\begin{equation}
\sup_{m,s,\theta}|v_s[m](\theta)| \le C.
\label{eq:wp-v-bound}
\end{equation}

\smallskip
\noindent\textbf{Lipschitz continuity in the parameter.}
We compare velocities at two parameter values with $m$ fixed.
Subtracting \eqref{eq:wp-velocity-definition} gives
\begin{equation}
\begin{aligned}
v_s[m](\theta)-v_s[m](\theta')
&=-\E_{(x,y) \sim \rho}\left[
\bigl(D_\theta\phi(Z^{m}(s;x),\theta)-D_\theta\phi(Z^{m}(s;x),\theta')\bigr)^\top P^{m}(s;x,y)\right].
\end{aligned}
\label{eq:wp-velocity-theta-difference}
\end{equation}
The uniform bound on $D_\theta^2\phi$ and \eqref{eq:wp-p-bound} give
\begin{equation}
    \sup_{s,m} |v_s[m](\theta)-v_s[m](\theta')| \leq C|\theta - \theta'|. \label{eq:wp-v-theta-lip}
\end{equation}

\medskip
\noindent
\textbf{Step 2: Stability with respect to marginal profiles.}

\smallskip
\noindent\textbf{Forward-state stability.}
For two measurable profiles $m,n$ with uniformly bounded second moments, set
\begin{equation}
d(m,n):=\sup_{r\in[0,1]}W_2(m_r,n_r).
\label{eq:wp-profile-distance}
\end{equation}
Subtract \eqref{eq:wp-forward-equation} for the two profiles, suppressing $x$ in notation:
\begin{equation}
\begin{aligned}
Z^{m}(s)-Z^{n}(s)
&=\int_0^s\int
\bigl[\phi(Z^{m}(r),\theta)-\phi(Z^{n}(r),\theta)\bigr]m_r(d\theta)\,dr\\
&\quad+\int_0^s\int\phi(Z^{n}(r),\theta)\,(m_r-n_r)(d\theta)\,dr.
\end{aligned}
\label{eq:wp-forward-difference}
\end{equation}
For any coupling $\pi$ of $(m_r,n_r)$, by the uniform bound on $D_{\theta} \phi$, 
\begin{equation}
\begin{aligned}
\left|\int\phi(z,\theta)\,(m_r-n_r)(d\theta)\right|
& = \left| \iint  \left( \phi(z, \theta) - \phi(z, \eta)\right) \pi (d \theta, d \eta)\right| \\
&\le C_\phi\int|\theta-\eta|\,\pi(d\theta,d\eta)\\
&\le C_\phi\left(\int|\theta-\eta|^2\,\pi(d\theta,d\eta)\right)^{1/2}.
\end{aligned}
\label{eq:wp-measure-coupling-bound}
\end{equation}
Taking the infimum over couplings in \eqref{eq:wp-measure-coupling-bound} and using \eqref{eq:wp-forward-difference} and the uniform bound on $D_{z} \phi$ gives
\begin{equation}
\begin{aligned}
|Z^{m}(s)-Z^{n}(s)|
&\le C_\phi\int_0^s|Z^{m}(r)-Z^{n}(r)|\,dr
   +C_\phi\int_0^sW_2(m_r,n_r)\,dr\\
&\le C_\phi\int_0^s|Z^{m}(r)-Z^{n}(r)|\,dr+C_\phi d(m,n).
\end{aligned}
\label{eq:wp-forward-stability-gronwall-input}
\end{equation}
Gronwall applied to \eqref{eq:wp-forward-stability-gronwall-input}
yields
\begin{equation}
\sup_{s\in[0,1]}\sup_{x\in\supp\rho_X}|Z^{m}(s;x)-Z^{n}(s;x)|
\le C d(m,n).
\label{eq:wp-z-stability}
\end{equation}

\smallskip
\noindent\textbf{Averaged-Jacobian stability.}
As for the forward state, we split the difference of the averaged Jacobians in \eqref{eq:wp-adjoint-equation} into a state part and a measure part:
\begin{equation}
\begin{aligned}
A^m(s)-A^n(s) &=\int\bigl[D_z\phi(Z^{m}(s),\theta)-D_z\phi(Z^{n}(s),\theta)\bigr]m_s(d\theta)\\
&\quad+\int D_z\phi(Z^{n}(s),\theta)\,(m_s-n_s)(d\theta),\\
\|A^m(s)-A^n(s)\| &\le C_\phi|Z^{m}(s)-Z^{n}(s)|+C_\phi W_2(m_s,n_s).
\end{aligned}
\label{eq:wp-jacobian-difference}
\end{equation}
Here we use the uniform bound on $D_z^2\phi$ and $D_\theta D_z\phi$, and we use the same coupling estimate \eqref{eq:wp-measure-coupling-bound}, with $\phi$ replaced by $D_z\phi$. Inserting \eqref{eq:wp-z-stability} gives
\begin{equation}
\sup_{s\in[0,1]}\sup_{x\in\supp\rho_X}\|A^m(s;x)-A^n(s;x)\|
\le C d(m,n).
\label{eq:wp-A-stability}
\end{equation}

\smallskip
\noindent\textbf{Adjoint stability.}
Writing $q_s:=P^{m}(s)-P^{n}(s)$, subtraction of \eqref{eq:wp-adjoint-equation} gives
\begin{equation}
-\partial_s q_s=(A^m(s))^\top q_s+(A^m(s)-A^n(s))^\top P^{n}(s),
\qquad q_1=Z^{m}(1)-Z^{n}(1).
\label{eq:wp-adjoint-difference}
\end{equation}
Its integral form implies
\begin{equation}
\begin{aligned}
|q_s|
&\le |Z^{m}(1)-Z^{n}(1)|+\int_s^1\|A^m(r)\|\,|q_r|\,dr +\int_s^1\|A^m(r)-A^n(r)\|\,|P^{n}(r)|\,dr\\
&\le C d(m,n)+C_\phi\int_s^1|q_r|\,dr.
\end{aligned}
\label{eq:wp-adjoint-stability-gronwall-input}
\end{equation}
The terminal term uses \eqref{eq:wp-z-stability}, the coefficient
uses \eqref{eq:wp-A-bound}, and the forcing uses
\eqref{eq:wp-p-bound} and \eqref{eq:wp-A-stability}.
Backward Gronwall applied to
\eqref{eq:wp-adjoint-stability-gronwall-input} proves
\begin{equation}
\sup_{s\in[0,1]}\sup_{(x,y)\in\supp\rho}|P^{m}(s;x,y)-P^{n}(s;x,y)|
\le C d(m,n).
\label{eq:wp-p-stability}
\end{equation}

\smallskip
\noindent\textbf{Velocity stability.}
By \eqref{eq:wp-velocity-definition},
\begin{equation}
\begin{aligned}
v_s[m](\theta)-v_s[n](\theta)
&=-\E_\rho\left[
\bigl(D_\theta\phi(Z^{m}(s),\theta)-D_\theta\phi(Z^{n}(s),\theta)\bigr)^\top
P^{m}(s)\right]\\
&\quad-\E_\rho\left[D_\theta\phi(Z^{n}(s),\theta)^\top(P^{m}(s)-P^{n}(s))\right].
\end{aligned}
\label{eq:wp-velocity-profile-difference}
\end{equation}
By the uniform bound on $D_{z} D_{\theta} \phi$ and $D_{\theta} \phi$, 
\begin{equation}
    |v_s[m](\theta)-v_s[n](\theta)| \le C_\phi\E_\rho\bigl[|Z^{m}(s)-Z^{n}(s)|\,|P^{m}(s)|\bigr] +C_\phi\E_\rho|P^{m}(s)-P^{n}(s)|.
\end{equation}
By \eqref{eq:wp-z-stability}, \eqref{eq:wp-p-bound}, and \eqref{eq:wp-p-stability}, 
\begin{equation}
\sup_{s,\theta}|v_s[m](\theta)-v_s[n](\theta)|\le C d(m,n).
\label{eq:wp-v-profile-stability}
\end{equation}
The triangle inequality combines \eqref{eq:wp-v-theta-lip}
and \eqref{eq:wp-v-profile-stability} into the key estimate
\begin{equation}
\begin{aligned}
|v_s[m](\theta)-v_s[n](\theta')|
&\le |v_s[m](\theta)-v_s[m](\theta')|
    +|v_s[m](\theta')-v_s[n](\theta')|\\
&\le C\bigl(|\theta-\theta'|+d(m,n)\bigr).
\end{aligned}
\label{eq:wp-v-full-stability}
\end{equation}

\medskip
\noindent
\textbf{Step 3: Construction of the self-consistent marginal evolution.}

\smallskip
\noindent\textbf{Complete state space for marginal profiles.}
We verify completeness of
\[
\mathfrak M_2:=\left\{
m:[0,1]\to\Pcal_2(\R^{d_\theta}):
m\text{ is Borel measurable},\quad
\sup_s\int|\theta|^2\,m_s(d\theta)<\infty
\right\}
\]
under $d$ from \eqref{eq:wp-profile-distance}; measurability here is for the $W_2$ topology. If $(m^k)$ is $d$-Cauchy, completeness of $(\Pcal_2(\R^{d_\theta}),W_2)$ gives a pointwise, Borel measurable limit $m = \{m_s\}_{s \in [0,1]}$. Choose $k_0$ such that $d(m^k,m^{k_0})\le1$ for $k\ge k_0$.
Let $\delta_0$ denote the Dirac probability measure at the origin.
By the triangle inequality and the fact that $m^{k_0} \in \mathfrak{M}_2$,
\begin{equation}
\sup_s\left(\int|\theta|^2\,m_s(d\theta)\right)^{1/2}
=\sup_s W_2(m_s,\delta_0)
\le 1+\sup_s W_2(m_s^{k_0},\delta_0)<\infty.
\label{eq:wp-limit-second-moment}
\end{equation}
Thus $m\in\mathfrak M_2$.

Finally, we show that \(m^k\to m\) in \(d\). Given \(\varepsilon>0\), choose \(N\) such that \(d(m^k,m^j)<\varepsilon\) for all \(k,j\ge N\). For any fixed \(k\ge N\) and \(s\in[0,1]\), using \(W_2(m_s^j,m_s)\to0\) and $W_2(m^k_s, m^j_s) < \varepsilon$, we obtain
\[
W_2(m_s^k,m_s)
=\lim_{j\to\infty}W_2(m_s^k,m_s^j)
\le\varepsilon.
\]
Since this bound is independent of \(s\), taking the supremum over \(s\in[0,1]\) yields
\[
d(m^k,m)\le\varepsilon,\qquad k\ge N.
\]
Thus \(d(m^k,m)\to0\), proving completeness.

\smallskip
\noindent\textbf{Initial profile.}
We check that $m^0:=\{\mu_s^0\}_{s\in[0,1]}$ belongs to
$\mathfrak M_2$. Assumption~\ref{ass:trained-lln}~(iii) gives
\begin{equation}
\begin{aligned}
\sup_s\int|\theta|^2\,\mu_s^0(d\theta)
&\le 2\int_{\mathcal X}|\gamma_0|^2\,\mu^0(d\gamma)
 +2\sup_s\int_{\mathcal X}|\gamma_s-\gamma_0|^2\,
                  \mu^0(d\gamma)\\
&\le 2\int_{\mathcal X}|\gamma_0|^2\,\mu^0(d\gamma)+2C_0
<\infty.
\end{aligned}
\label{eq:wp-initial-second-moment}
\end{equation}
Moreover, 
\begin{equation}
W_2^2(\mu_s^0,\mu_r^0)
\le\int_{\mathcal X}|\gamma_s-\gamma_r|^2\,
             \mu^0(d\gamma)
\le C_0|s-r|^2.
\label{eq:wp-initial-profile-continuity}
\end{equation}
Thus $m^0$ is $W_2$-continuous, in particular Borel measurable, which proves membership with \eqref{eq:wp-initial-second-moment}.

\smallskip
\noindent\textbf{Complete curve space.}
For the fixed-point argument, define
\begin{equation}
\mathfrak C_T:=\{m\in C([0,T];\mathfrak M_2):m(0)=m^0\},
\qquad d_\infty(m,n):=\sup_{t\in[0,T]}d(m(t),n(t)).
\label{eq:wp-curve-space}
\end{equation}
The space $\mathfrak C_T$ is nonempty (it contains the constant
curve $m^0$) and closed in the complete uniform curve space
$C([0,T];\mathfrak M_2)$, hence complete under $d_\infty$.
In the rest of the proof, the letters $m,n$ denote either a single
profile in $\mathfrak M_2$ or a curve in $\mathfrak C_T$; for a curve
$m$, we write $m(t)\in\mathfrak M_2$ for its value at time $t$, so that
$v_s[m(t)]$ is the velocity generated by this profile. The two
depth-regularity paragraphs below hold for every profile
$m\in\mathfrak M_2$.

\smallskip
\noindent\textbf{Characteristic flow for a prescribed curve.}
For $m\in\mathfrak C_T$, we solve
\begin{equation}
\frac{d}{dt}\Phi_t^{m}(s,a)=v_s[m(t)]\bigl(\Phi_t^{m}(s,a)\bigr),
\qquad \Phi_0^{m}(s,a)=a.
\label{eq:wp-frozen-characteristic}
\end{equation}
By \eqref{eq:wp-v-full-stability} and the continuity of $t\mapsto m(t)$, the vector field in \eqref{eq:wp-frozen-characteristic} is jointly continuous and globally Lipschitz in the state variable, uniformly in time. Hence, by the non-autonomous Picard-Lindel\"of theorem and its global existence extension \cite[Theorem~2.2 and Corollary~2.6]{teschl2012ordinary}, \eqref{eq:wp-frozen-characteristic} admits a unique solution on $[0,T]$.

\smallskip
\noindent\textbf{Depth regularity of the forward and adjoint fields.}
Integrating \eqref{eq:wp-forward-equation} and \eqref{eq:wp-adjoint-equation}, and using \eqref{eq:phi-linear-growth}, \eqref{eq:wp-z-bound}, \eqref{eq:wp-A-bound}, and \eqref{eq:wp-p-bound}, gives
\begin{equation}
\begin{aligned}
|Z^{m}(s;x)-Z^{m}(r;x)|+|P^{m}(s;x,y)-P^{m}(r;x,y)|
&\le C_\phi\int_{s\wedge r}^{s\vee r}\bigl(|Z^{m}(u;x)|+|P^{m}(u;x,y)|\bigr)\,du\\
&\le C|s-r|,
\qquad (x,y)\in\supp\rho.
\end{aligned}
\label{eq:wp-depth-state-adjoint-stability}
\end{equation}

\smallskip
\noindent\textbf{Depth and parameter regularity of the velocity.}
By the definition \eqref{eq:wp-velocity-definition}, the parameter
Lipschitz bound \eqref{eq:wp-v-theta-lip}, the uniform bounds on
$D_zD_\theta\phi$ and $D_\theta\phi$, the adjoint bound
\eqref{eq:wp-p-bound}, and the depth estimate
\eqref{eq:wp-depth-state-adjoint-stability}, we obtain
\begin{equation}
\begin{aligned}
|v_s[m](a)-v_r[m](b)|
&\le C|a-b|+C \E_\rho|Z^{m}(s)-Z^{m}(r)|+C\E_\rho|P^{m}(s)-P^{m}(r)|\\
&\le C\bigl(|s-r|+|a-b|\bigr).
\end{aligned}
\label{eq:wp-depth-velocity-stability}
\end{equation}

\smallskip
\noindent\textbf{Joint measurability of the characteristic flow.}
Combining \eqref{eq:wp-depth-velocity-stability} with the profile stability
estimate \eqref{eq:wp-v-profile-stability} and the continuity of
$t\mapsto m(t)$ in $\mathfrak M_2$, we conclude that
\[
(s,t,a)\mapsto v_s[m(t)](a)
\]
is jointly continuous. Moreover, applying the continuous-dependence estimate
for ODEs \cite[Theorem~2.8]{teschl2012ordinary} to the
characteristic equations \eqref{eq:wp-frozen-characteristic} at depths $s$
and $r$ with initial values $a$ and $b$, respectively, and using
\eqref{eq:wp-depth-velocity-stability}, we obtain
\begin{equation}
|\Phi_t^m(s,a)-\Phi_t^m(r,b)|
\le C_T\bigl(|s-r|+|a-b|\bigr).
\label{eq:wp-frozen-flow-depth-lipschitz}
\end{equation}
On the other hand, integrating \eqref{eq:wp-frozen-characteristic}
between $t$ and $t'$ and using the uniform velocity bound
\eqref{eq:wp-v-bound} gives
\begin{equation}
|\Phi_t^m(s,a)-\Phi_{t'}^m(s,a)|
\le C|t-t'|.
\label{eq:wp-Gamma-time-lipschitz}
\end{equation}
Combining these two estimates, we conclude that the characteristic flow
$(s,t,a)\mapsto\Phi_t^m(s,a)$ is jointly Lipschitz continuous, hence jointly
Borel measurable.

\smallskip
\noindent\textbf{The map $\Gamma$ preserves the curve space.}
We define
\begin{equation}
(\Gamma m)_s(t):=\bigl(\Phi_t^{m}(s,\cdot)\bigr)_\#\mu_s^0.
\label{eq:wp-Gamma}
\end{equation} 
We show that \eqref{eq:wp-Gamma} defines a map $\Gamma: \mathfrak{C}_T \to \mathfrak{C}_T$.

First, the joint continuity of the characteristic flow and the Borel measurability of \(s\mapsto\mu_s^0\) imply that \((s,t)\mapsto(\Gamma m)_s(t)\) is narrowly Borel measurable. By \eqref{eq:wp-v-bound}, integration of \eqref{eq:wp-frozen-characteristic} yields
\begin{equation}
|\Phi_t^{m}(s,a)-a|\le Ct,
\qquad s\in[0,1],\quad t\in[0,T].
\label{eq:wp-characteristic-displacement}
\end{equation}
Thus \eqref{eq:wp-initial-second-moment} implies
\begin{equation}
\sup_{s,t}\int|\theta|^2\,(\Gamma m)_s(t,d\theta) = \sup_{s,t} \int |\Phi_t^m(s,a)|^2 \mu_s^0(d a)
\le 2\sup_s\int|a|^2\,\mu_s^0(da)+2C^2T^2<\infty.
\label{eq:wp-Gamma-second-moment}
\end{equation}
In particular, $(\Gamma m)_s(t) \in \mathcal{P}_2(\mathbb{R}^{d_{\theta}})$. Since the narrow and \(W_2\) Borel \(\sigma\)-algebras coincide on \(\mathcal P_2(\mathbb R^{d_\theta})\), the map \((s,t)\mapsto(\Gamma m)_s(t)\) is also $W_2$-Borel measurable. Hence $(\Gamma m)(t) \in \mathfrak{M}_2$ for every $t$.

By the time-Lipschitz bound \eqref{eq:wp-Gamma-time-lipschitz}, the coupling $\bigl(\Phi_t^{m}(s,\cdot),\Phi_{t'}^{m}(s,\cdot)\bigr)_\#\mu_s^0$ gives
\begin{equation}
    W_2^2\bigl((\Gamma m)_s(t),(\Gamma m)_s(t')\bigr) \le\int|\Phi_t^{m}(s,a)-\Phi_{t'}^{m}(s,a)|^2\,\mu_s^0(da)
\le C^2|t-t'|^2.
\end{equation}
Taking the supremum over $s$ yields
\begin{equation}
    d\left( (\Gamma m)(t), (\Gamma m)(t')\right) \leq C | t - t'|, \label{eq:prop-Gamma-time-continuity}
\end{equation}
which proves continuity of $t \mapsto (\Gamma m)(t)$ in $d$. Since $\Phi_0^{m}(s,a)=a$, we have $(\Gamma m)(0)=m^0$; hence $\Gamma m\in\mathfrak C_T$.

\smallskip
\noindent\textbf{Stability of the characteristic flow.}
Let $m,n\in\mathfrak C_T$. For flows starting from the same label $a$, \eqref{eq:wp-frozen-characteristic} and \eqref{eq:wp-v-full-stability} give
\begin{equation}
\begin{aligned}
|\Phi_t^{m}(s,a)-\Phi_t^{n}(s,a)| \le C\int_0^t|\Phi_r^{m}(s,a)-\Phi_r^{n}(s,a)|\,dr +C\int_0^t d(m(r),n(r))\,dr.
\end{aligned}
\label{eq:wp-characteristic-gronwall-input}
\end{equation}
Gronwall applied to \eqref{eq:wp-characteristic-gronwall-input}
yields, uniformly in $s,a$,
\begin{equation}
|\Phi_t^{m}(s,a)-\Phi_t^{n}(s,a)|
\le C_T\int_0^t d(m(r),n(r))\,dr.
\label{eq:wp-characteristic-profile-stability}
\end{equation}
By \eqref{eq:wp-characteristic-profile-stability}, the coupling $\bigl(\Phi_t^{m}(s,\cdot),\Phi_t^{n}(s,\cdot)\bigr)_\#\mu_s^0$ yields
\begin{equation}
    W_2((\Gamma m)_s(t),(\Gamma n)_s(t)) \leq \left( \int|\Phi_t^{m}(s,a)-\Phi_{t}^{n}(s,a)|^2\,\mu_s^0(da)  \right)^{1/2} \leq C_T\int_0^t d(m(r),n(r))\,dr.
\end{equation}
Taking the supremum in $s$ proves
\begin{equation}
d\bigl((\Gamma m)(t),(\Gamma n)(t)\bigr)
\le C_T\int_0^t d(m(r),n(r))\,dr.
\label{eq:wp-Gamma-stability}
\end{equation}

\smallskip
\noindent\textbf{Contraction under a weighted metric.}
To obtain a contraction on all of $[0,T]$, we replace the ordinary supremum metric by
\begin{equation}
d_\beta(m,n):=\sup_{t\in[0,T]}e^{-\beta t}d(m(t),n(t)),
\qquad e^{-\beta T}d_\infty\le d_\beta\le d_\infty.
\label{eq:wp-weighted-metric}
\end{equation}
This equivalent metric is complete. For $\beta>C_T$,
\eqref{eq:wp-Gamma-stability} gives
\begin{equation}
\begin{aligned}
e^{-\beta t}d\bigl((\Gamma m)(t),(\Gamma n)(t)\bigr)
&\le C_T\int_0^t e^{-\beta(t-r)} \bigl[e^{-\beta r}d(m(r),n(r))\bigr]\,dr \le\frac{C_T}{\beta}(1-e^{-\beta t})d_\beta(m,n).
\end{aligned}
\end{equation}
Therefore,
\begin{equation}
    d_\beta(\Gamma m,\Gamma n) \le\frac{C_T}{\beta}d_\beta(m,n). \label{eq:wp-Gamma-contraction}
\end{equation}
Since $C_T/\beta<1$, Banach's fixed-point theorem supplies a unique
$m^\star\in\mathfrak C_T$ with $m^\star=\Gamma m^\star$. Write $\Phi_t=\Phi_t^{m^\star}$ for its
flow; then
\begin{equation}
m_s^\star(t)=\bigl(\Phi_t(s,\cdot)\bigr)_\#\mu_s^0,
\qquad \frac{d}{dt}\Phi_t(s,a)=v_s[m^\star(t)](\Phi_t(s,a)).
\label{eq:wp-marginal-fixed-point}
\end{equation}

\smallskip
\noindent\textbf{Consequences of the fixed point.}
Equations \eqref{eq:wp-Gamma-second-moment}, \eqref{eq:wp-Gamma-time-lipschitz} and inequality \eqref{eq:prop-Gamma-time-continuity}, with $m^\star=\Gamma m^\star$, give 
\begin{equation}
    \sup_{s,t} \int |\theta|^2 m_s^\star(t, d \theta) < \infty, 
\label{eq:wp-fixed-point-second-moment}
\end{equation}
and 
\begin{equation}
    |\Phi_t(s, a) - \Phi_{t'}(s,a)| \leq C|t - t'|, \qquad d(m^\star(t),m^\star(t'))\le C|t-t'|.
\label{eq:wp-fixed-point-time-lipschitz}
\end{equation}
Applying \eqref{eq:wp-z-stability} and \eqref{eq:wp-p-stability} to $m^\star(t),m^\star(t')$ consequently gives
\begin{equation}
\begin{aligned}
&\sup_{\substack{s\in[0,1]\\x\in\supp\rho_X}}|Z^{m^\star(t)}(s;x)-Z^{m^\star(t')}(s;x)|\\
&\quad+\sup_{\substack{s\in[0,1]\\(x,y)\in\supp\rho}}|P^{m^\star(t)}(s;x,y)-P^{m^\star(t')}(s;x,y)|
\le C d(m^\star(t),m^\star(t'))\le C_T|t-t'|.
\end{aligned}
\label{eq:wp-fixed-point-time-stability}
\end{equation}

\medskip
\noindent
\textbf{Step 4: Lifting the marginal evolution to path space.}\nopagebreak[4]

\smallskip
\noindent\textbf{Depth regularity of the coordinate flow.}
Since the fixed point $m^\star$ from Step~3 belongs to $\mathfrak C_T$,
estimate \eqref{eq:wp-frozen-flow-depth-lipschitz} with $m=m^\star$ gives
\begin{equation}
|\Phi_t(s,a)-\Phi_t(r,b)|\le C_T\bigl(|s-r|+|a-b|\bigr).
\label{eq:wp-depth-characteristic-stability}
\end{equation}

\smallskip
\noindent\textbf{The flow acts continuously on path space.}
For each $t \in [0,T]$, define 
\begin{align}
    (X_t(\gamma))_s:=\Phi_t(s,\gamma_s), \qquad \gamma \in \mathcal{X}. 
\label{eq:wp-path-space-flow}
\end{align}

For $\gamma\in\mathcal X$, taking $a = \gamma_s$, $b = \gamma_r$ in \eqref{eq:wp-depth-characteristic-stability}, we have 
\[
|(X_t(\gamma))_s - (X_t(\gamma))_r| \leq C_T\left( |s- r| + |\gamma_s - \gamma_r|\right), \qquad s, r \in [0,1],
\]
where the right-hand side tends to zero as $r\to s$; hence $X_t(\gamma) \in \mathcal{X}$.

Again, by \eqref{eq:wp-depth-characteristic-stability} with $s = r$ and $a = \gamma_s$, $b = \eta_s$, we have 
\[
|(X_t(\gamma))_s - (X_t(\eta))_s| \leq C_T|\gamma_s - \eta_s|, \qquad \gamma, \eta \in \mathcal{X}. 
\]
Taking the supremum over $s \in [0,1]$ on both sides gives
\[
\|X_t(\gamma)-X_t(\eta)\|_\infty \le C_T\|\gamma-\eta\|_\infty.
\]
By \eqref{eq:wp-Gamma-time-lipschitz},
\begin{equation}
\begin{aligned}
\|X_t(\gamma)-X_{t'}(\gamma)\|_\infty
&\le C_T|t-t'|.
\end{aligned}
\label{eq:wp-path-flow-lipschitz}
\end{equation}
The triangle inequality yields joint continuity, hence Borel measurability, of $(t,\gamma)\mapsto X_t(\gamma)$.

\smallskip
\noindent\textbf{Construction and marginal identification.}
Let \(\Theta^{\mathrm{in}}\) be an \(\mathcal X\)-valued random variable with law \(\mu^0\), defined on an arbitrary probability space.
We construct the path law by setting
\begin{equation}
\Theta(t):=X_t(\Theta^{\mathrm{in}}),
\qquad
\mu(t):=\Law(\Theta(t))
=(X_t)_\#\mu^0.
\label{eq:wp-path-law-lift}
\end{equation}
Since \(X_t\) maps \(\mathcal X\) into itself, \(\Theta(t)\) is an \(\mathcal X\)-valued random element. Moreover, the continuity of \(X_t:\mathcal X\to\mathcal X\) and the measurability of \(\Theta^{\mathrm{in}}\) imply that \(\Theta(t)=X_t(\Theta^{\mathrm{in}})\) is measurable. The joint continuity of \((t,\gamma)\mapsto X_t(\gamma)\) further implies joint measurability of \((t,\omega)\mapsto\Theta(t,\omega)\). Since the evaluation map \((s,\gamma)\mapsto\gamma_s\) is continuous, it follows that \((s,t,\omega)\mapsto\Theta_s(t,\omega)\) is also jointly measurable.

We next show that \(t\mapsto\mu(t)\) is narrowly continuous. Let \(t_n\to t\) in \([0,T]\), and fix any \(f\in C_b(\mathcal X)\). Here $C_b(\mathcal X)$ denotes the space of bounded continuous real-valued functions on $\mathcal X$. By the definition \eqref{eq:wp-path-law-lift},
\[
\int_{\mathcal X} f(\eta)\,\mu(t_n,d\eta)
=
\int_{\mathcal X} f(X_{t_n}(\gamma))\,\mu^0(d\gamma).
\]
For every \(\gamma\in\mathcal X\), the time-continuity estimate \eqref{eq:wp-path-flow-lipschitz} gives
\[
\|X_{t_n}(\gamma)-X_t(\gamma)\|_\infty
\le C_T|t_n-t|\longrightarrow 0.
\]
Since \(f\) is continuous, it follows that
\[
f(X_{t_n}(\gamma))\longrightarrow f(X_t(\gamma)).
\]
Moreover, \(|f(X_{t_n}(\gamma))|\le\|f\|_\infty\), which is integrable with respect to the probability measure \(\mu^0\). Thus, by the dominated convergence theorem,
\[
\begin{aligned}
\lim_{n\to\infty}
\int_{\mathcal X} f(\eta)\,\mu(t_n,d\eta) =
\int_{\mathcal X} f(X_t(\gamma))\,\mu^0(d\gamma) =
\int_{\mathcal X} f(\eta)\,\mu(t,d\eta).
\end{aligned}
\]
Since this holds for every \(f\in C_b(\mathcal X)\), the map \(t\mapsto\mu(t)\) is narrowly continuous.

It remains to identify the depth marginals of \(\mu(t)\). By the definition of \(X_t\), we have \(e_s\circ X_t=\Phi_t(s,\cdot)\circ e_s\). The fixed-point identity \eqref{eq:wp-marginal-fixed-point} gives
\begin{equation}
(e_s)_\#\mu(t) = (e_s)_\# (X_t)_{\#} \mu^0 
=\bigl(\Phi_t(s,\cdot)\bigr)_\#(e_s)_\#\mu^0
=\bigl(\Phi_t(s,\cdot)\bigr)_\#\mu_s^0
=m_s^\star(t).
\label{eq:wp-marginal-identification}
\end{equation}
Thus $\mu_s(t)=m_s^\star(t)$; their forward and adjoint fields coincide, and $v_s[\mu(t)]=v_s[m^\star(t)]$.
Applying \eqref{eq:wp-z-bound}, \eqref{eq:wp-p-bound}, and
\eqref{eq:wp-depth-state-adjoint-stability} to $m^\star(t)$ proves
the uniform state bounds \eqref{eq:wp-forward-bound}--\eqref{eq:wp-adjoint-bound}
and the depth estimates \eqref{eq:z-depth-lipschitz}--\eqref{eq:p-depth-lipschitz}.
The characteristic-flow estimate \eqref{eq:wp-flow-depth-parameter-lipschitz}
is precisely \eqref{eq:wp-depth-characteristic-stability}.
In particular, \eqref{eq:wp-fixed-point-second-moment} yields the moment bound
\eqref{eq:wp-uniform-second-moment};
\eqref{eq:wp-fixed-point-time-lipschitz} yields the characteristic-flow and marginal time estimates
\eqref{eq:wp-flow-time-lipschitz} and \eqref{eq:wp-law-time-lipschitz};
and \eqref{eq:wp-fixed-point-time-stability} yields the forward--adjoint time estimate
\eqref{eq:wp-state-adjoint-time-lipschitz}.

\smallskip
\noindent\textbf{Propagation of path-law depth regularity.}
By \eqref{eq:wp-path-space-flow} and \eqref{eq:wp-path-law-lift}, together with \eqref{eq:wp-depth-characteristic-stability}, we obtain
\[
\begin{aligned}
\int_{\mathcal X}|\gamma_s-\gamma_r|^2\,\mu(t,d\gamma) & =\int_{\mathcal X}
|\Phi_t(s,\gamma_s)-\Phi_t(r,\gamma_r)|^2
\,\mu^0(d\gamma)\\
&\le C_T^2\int_{\mathcal X}
\bigl(|s-r|+|\gamma_s-\gamma_r|\bigr)^2
\,\mu^0(d\gamma)\\
&\le 2C_T^2\left(
|s-r|^2+
\int_{\mathcal X}|\gamma_s-\gamma_r|^2\,\mu^0(d\gamma)
\right)\\
&\le 2C_T^2(1+C_0)|s-r|^2, \qquad \forall t \in [0,T],
\end{aligned}
\]
where the last inequality follows from \eqref{eq:initial-depth-L2-regularity} in Assumption~\ref{ass:trained-lln}. This proves \eqref{eq:propagated-depth-L2-regularity}.

\smallskip
\noindent\textbf{$C^1$ regularity in training time.}
We show that for every $\gamma\in\mathcal X$, the curve
$t\mapsto X_t(\gamma)$ belongs to
$C^1([0,T];\mathcal X)$.

For fixed $\gamma\in\mathcal X$, the coordinates of the velocity satisfy
\[
\bigl(v[\mu(t)](X_t(\gamma))\bigr)_s
=
v_s[m^\star(t)]\bigl(\Phi_t(s,\gamma_s)\bigr),
\qquad s\in[0,1].
\]
By \eqref{eq:wp-depth-velocity-stability} and the continuity of
$s\mapsto\Phi_t(s,\gamma_s)$ (which follows from \eqref{eq:wp-depth-characteristic-stability} and $\gamma \in \mathcal{X}$), the map
$s\mapsto v_s[m^\star(t)]\bigl(\Phi_t(s,\gamma_s)\bigr)$ is continuous.
Thus $v[\mu(t)](X_t(\gamma))\in\mathcal X$ for every $t$.

By \eqref{eq:wp-v-full-stability}, for every $s\in[0,1]$,
\begin{align*}
&\left|
v_s[m^\star(t)]\bigl(\Phi_t(s,\gamma_s)\bigr)
-v_s[m^\star(t')]\bigl(\Phi_{t'}(s,\gamma_s)\bigr)
\right|\\
&\quad\leq
C|\Phi_t(s,\gamma_s)
      -\Phi_{t'}(s,\gamma_s)|
+C\,d(m^\star(t),m^\star(t')).
\end{align*}
Using \eqref{eq:wp-Gamma-time-lipschitz} and \eqref{eq:wp-fixed-point-time-lipschitz}, we therefore obtain
\[
\|v[\mu(t)](X_t(\gamma))-v[\mu(t')](X_{t'}(\gamma))\|_\infty
\leq C_T|t-t'|.
\]
In particular, the map $t \mapsto v[\mu(t)](X_t(\gamma))$ belongs to $C([0,T]; \mathcal{X})$. 

On the other hand, the integral form of the
coordinate characteristic equation \eqref{eq:wp-marginal-fixed-point} gives
\[
\Phi_t(s,\gamma_s)
=
\gamma_s+
\int_0^t
v_s[m^\star(r)]\bigl(\Phi_r(s,\gamma_s)\bigr)\,dr.
\]
Since $r\mapsto v[\mu(r)](X_r(\gamma))$ is continuous as an
$\mathcal X$-valued function, its Bochner
integral is well-defined. The preceding
coordinate identities therefore combine into
the identity in $\mathcal X$
\[
X_t(\gamma)
=
\gamma+\int_0^t v[\mu(r)](X_r(\gamma))\,dr.
\]
The fundamental theorem of calculus for
Banach-space-valued integrals now yields
\[
\frac{d}{dt}X_t(\gamma)
=
v[\mu(t)]\bigl(X_t(\gamma)\bigr)
\quad\text{in }\mathcal X.
\]
Consequently,
\[
X_\cdot(\gamma)\in C^1([0,T];\mathcal X)
\qquad\text{for every }\gamma\in\mathcal X.
\]
Taking $\gamma=\Theta^{\mathrm{in}}(\omega)$
proves that
\[
\Theta\in C^1([0,T];\mathcal X)
\quad\text{almost surely},
\]
and that $\Theta$ solves \eqref{eq:continuum-characteristic} as an
$\mathcal X$-valued differential equation.

\smallskip
\noindent\textbf{Uniqueness of the path law.}
Let \((\widetilde\Theta,\widetilde\mu)\) be another self-consistent characteristic solution on \([0,T]\), in the sense of Section~\ref{subsec:continuum-model}, satisfying
\[
\frac{d}{dt}\widetilde\Theta(t)
=
v[\widetilde\mu(t)](\widetilde\Theta(t)),
\qquad
\widetilde\mu(t)=\operatorname{Law}(\widetilde\Theta(t)),
\qquad
\widetilde\mu(0)=\mu^0.
\]
Applying the evaluation map \(e_s\) to the characteristic equation gives, for every \(s\in[0,1]\),
\[
\frac{d}{dt}\widetilde\Theta_s(t)
=
v_s[\widetilde\mu(t)](\widetilde\Theta_s(t)).
\]
Define its marginal profile by
\[
\widetilde m_s(t):=\operatorname{Law}(\widetilde\Theta_s(t)).
\]
Since the velocity depends on a path law only through its depth marginals, we have
\[
v_s[\widetilde\mu(t)](\theta)
=
v_s[\widetilde m(t)](\theta).
\]
Consequently,
\begin{equation}
    \frac{d}{dt}\widetilde\Theta_s(t)
=
v_s[\widetilde m(t)](\widetilde\Theta_s(t)).
\label{eq:tilde-char-eqn-depth-wise}
\end{equation}

We first verify that
$\widetilde m\in\mathfrak C_T$, where $\mathfrak C_T$ is defined in \eqref{eq:wp-curve-space}. By the uniform velocity bound \eqref{eq:wp-v-bound}, the preceding characteristic equation implies
\[
|\widetilde\Theta_s(t)-\widetilde\Theta_s(t')|
\le C|t-t'|,
\]
uniformly in \(s\in[0,1]\).
In particular,
\[
|\widetilde\Theta_s(t)|
\leq|\widetilde\Theta_s(0)|+CT.
\]
Using \eqref{eq:wp-initial-second-moment} and $\widetilde{\Theta}_s(0) \sim \mu_s^0$,
we obtain
\[
\sup_{t\in[0,T]}\sup_{s\in[0,1]}
\mathbb E|\widetilde\Theta_s(t)|^2
\leq
2\sup_s\mathbb E|\widetilde\Theta_s(0)|^2
+2C^2T^2
<\infty,
\]
that is, 
\[
\sup_{t,s} \int |\theta|^2 \widetilde{m}_s(t, d \theta) < \infty.
\]

For each fixed \(t\), since \(\widetilde\Theta(t)\) is an \(\mathcal X\)-valued random variable, the map \(s\mapsto\widetilde\Theta_s(t)\) is almost surely continuous. Thus, for any sequence \(s_n\to s\) and any bounded continuous function \(f:\mathbb R^{d_\theta}\to\mathbb R\), the dominated convergence theorem gives
\[
\begin{aligned}
\int f(\theta)\,\widetilde m_{s_n}(t,d\theta)=\mathbb E[f(\widetilde\Theta_{s_n}(t))] \longrightarrow\mathbb E[f(\widetilde\Theta_s(t))]=\int f(\theta)\,\widetilde m_s(t,d\theta).
\end{aligned}
\]
Hence \(s\mapsto\widetilde m_s(t)\) is narrowly continuous. In particular, it is Borel measurable with respect to the \(W_2\) topology, since the narrow and \(W_2\) topologies generate the same Borel \(\sigma\)-algebra on \(\mathcal P_2(\mathbb R^{d_\theta})\).

Moreover, coupling the two marginals by
$(\widetilde\Theta_s(t),
  \widetilde\Theta_s(t'))$ yields
\[
W_2\bigl(\widetilde m_s(t),
          \widetilde m_s(t')\bigr)
\leq
\left(
\mathbb E|\widetilde\Theta_s(t)
-\widetilde\Theta_s(t')|^2
\right)^{1/2}
\leq C|t-t'|.
\]
Taking the supremum over $s$ gives
\[
d(\widetilde m(t),\widetilde m(t'))
\leq C|t-t'|.
\]
Thus $t \mapsto \widetilde{m}(t)$ is continuous in $d$. Since $\widetilde m(0)=m^0$, we conclude
that $\widetilde m\in\mathfrak C_T$.

Now fix this marginal curve $\widetilde m$. Applying to \eqref{eq:tilde-char-eqn-depth-wise} the uniqueness of solutions to the characteristic ODE \eqref{eq:wp-frozen-characteristic} for a prescribed marginal curve in $\mathfrak C_T$, we obtain 
\[
\widetilde\Theta_s(t)
=
\Phi_t^{\widetilde m}
\bigl(s,\widetilde\Theta_s(0)\bigr).
\]
Taking laws gives
\[
\widetilde m_s(t)
=
\bigl(\Phi_t^{\widetilde m}(s,\cdot)\bigr)_\#
\mu_s^0
=
(\Gamma\widetilde m)_s(t).
\]
Hence
\[
\widetilde m=\Gamma\widetilde m.
\]

But Step 3 established that $\Gamma$ has
a unique fixed point in $\mathfrak C_T$.
Therefore
\[
\widetilde m=m^\star.
\]
By uniqueness of the characteristic ODE \eqref{eq:wp-frozen-characteristic}, we have
\[
\Phi_t^{\widetilde m}(s,a)=\Phi_t(s,a)
\]
for all \(t\in[0,T]\), \(s\in[0,1]\), and \(a\in\mathbb R^{d_\theta}\). Consequently,
\[
\widetilde\Theta_s(t)
=\Phi_t^{\widetilde m}(s,\widetilde\Theta_s(0))
=\Phi_t(s,\widetilde\Theta_s(0))
=\bigl(X_t(\widetilde\Theta(0))\bigr)_s,
\]
where the last equality follows from the definition \eqref{eq:wp-path-space-flow} of the path-space flow \(X_t\). Hence
\[
\widetilde\Theta(t)=X_t(\widetilde\Theta(0))
\quad\text{in }\mathcal X,\quad\text{almost surely}.
\]
Taking laws yields
\[
\widetilde\mu(t)
=(X_t)_\#\widetilde\mu(0)
=(X_t)_\#\mu^0
=\mu(t),
\qquad t\in[0,T].
\]

\smallskip
\noindent\textbf{Pathwise uniqueness on the same probability space. }
Let $\Theta^{(1)}$ and $\Theta^{(2)}$ be two self-consistent characteristic solutions on the same probability space:
\begin{equation}
    \dfrac{d }{dt} \Theta^{(i)}(t) = v[\mu^{(i)}(t)] ( \Theta^{(i)}(t)), \qquad \mu^{(i)}(t) = \Law(\Theta^{(i)}(t)), \qquad i = 1,2,
    \label{eq:compare-same-prob-sp}
\end{equation}
with the same prescribed initial random path:
\[
\Theta^{(1)}(0)
=
\Theta^{(2)}(0)
=
\Theta^{\mathrm{in}}
\quad\text{almost surely}.
\]
By the preceding uniqueness of the path law, 
\[
\mu^{(i)}(t) = \mu(t), \qquad t \in [0,T], \quad i = 1,2.
\]
Almost surely, for every $t\in[0,T]$, the integral form of
\eqref{eq:compare-same-prob-sp} with the same initial condition and the
Lipschitz bound \eqref{eq:wp-v-theta-lip} give
\begin{align*}
\|\Theta^{(1)}(t)-\Theta^{(2)}(t)\|_{\mathcal X} & \le
\int_0^t
\|v[\mu(r)](\Theta^{(1)}(r))
-v[\mu(r)](\Theta^{(2)}(r))\|_{\mathcal X}\,dr\\
& \le
C\int_0^t
\|\Theta^{(1)}(r)-\Theta^{(2)}(r)\|_{\mathcal X}\,dr.
\end{align*}
By Gronwall's inequality,
\[
\Theta^{(1)}(t)=\Theta^{(2)}(t)
\quad\text{in }\mathcal X,
\qquad t\in[0,T], \text{ a.s.}
\]

Moreover, the constructed solution $\Theta(t) = X_t(\Theta^{\mathrm{in}})$ satisfies \eqref{eq:continuum-characteristic}, the same $\mathcal X$-valued equation with the same initial condition. Applying the same argument
therefore yields
\[
\Theta^{(1)}(t) = \Theta^{(2)}(t) = \Theta(t) \quad\text{in }\mathcal X, \qquad t\in[0,T],
\]
almost surely. This proves pathwise uniqueness
and completes the proof.
\end{proof}

\subsection{Depth regularity of the marginal laws and averaged fields}
\label{app:proof-depth-regularity}

\begin{lemma}[{Depth regularity of the marginal laws and averaged fields}]
\label{lem:depth-regularity}
Under Assumption~\ref{ass:trained-lln}, let $\mu(t)$
be the continuum path law provided by
Proposition~\ref{prop:continuum-wellposedness}.
There exists $C_T<\infty$, depending only on $T$, $C_0$, $V$,
and the regularity and data bounds, such that, for all $s,r\in[0,1]$,
\begin{equation}
\sup_{t\in[0,T]}
W_2\bigl(\mu_s(t),\mu_r(t)\bigr)
\le
C_T|s-r|.
\label{eq:propagated-W2-depth-regularity}
\end{equation}
In particular, the averaged vector fields satisfy
\begin{align}
&
\left|
\int
\phi(z,\theta)\,\mu_s(t,d\theta)
-
\int
\phi(z,\theta)\,\mu_r(t,d\theta)
\right|
\le
C_T|s-r|\,|z|,
\label{eq:derived-phi-depth-regularity}
\\
&
\left\|
\int
D_z\phi(z,\theta)\,\mu_s(t,d\theta)
-
\int
D_z\phi(z,\theta)\,\mu_r(t,d\theta)
\right\|
\le
C_T|s-r|,
\label{eq:derived-Dzphi-depth-regularity}
\end{align}
uniformly for $t\in[0,T]$ and $z\in\mathbb R^{d_z}$.
\end{lemma}

\begin{proof}
By the moment bound \eqref{eq:wp-uniform-second-moment} in Proposition~\ref{prop:continuum-wellposedness}, the depth marginals belong to \(\mathcal P_2(\mathbb R^{d_\theta})\). Since \((e_s,e_r)_\#\mu(t)\) is a coupling of \(\mu_s(t)\) and \(\mu_r(t)\), the propagated depth estimate \eqref{eq:propagated-depth-L2-regularity} yields
\[
W_2^2(\mu_s(t),\mu_r(t))
\le \int_{\mathcal{X}} |\gamma_s-\gamma_r|^2\,\mu(t,d\gamma)
\le C_T|s-r|^2, \qquad \forall t \in [0,T].
\]
This proves \eqref{eq:propagated-W2-depth-regularity}.

Since $\phi(0,\theta)=0$ for every $\theta$, we have $D_\theta\phi(0,\theta)=0$. By Assumption~\ref{ass:trained-lln}~(ii),
\[
\|D_\theta\phi(z,\theta)\|
=\left\|\int_0^1D_zD_\theta\phi(\tau z,\theta)[z]\,d\tau\right\|
\le C_\phi|z|.
\]
For any coupling $\pi$ of $\mu_s(t)$ and $\mu_r(t)$, it follows that
\begin{align*}
\left|\int\phi(z,\theta)\,(\mu_s(t)-\mu_r(t))(d\theta)\right|
&=\left|\iint\bigl(\phi(z,\theta)-\phi(z,\eta)\bigr)
\,\pi(d\theta,d\eta)\right|\\
&\le C_\phi|z|\left(\iint|\theta-\eta|^2
\,\pi(d\theta,d\eta)\right)^{1/2}.
\end{align*}
Taking the infimum over couplings and using
\eqref{eq:propagated-W2-depth-regularity} yields
\[
\left|\int\phi(z,\theta)\,(\mu_s(t)-\mu_r(t))(d\theta)\right|
\le C_\phi|z|W_2(\mu_s(t),\mu_r(t))
\le C_T|s-r|\,|z|,
\]
which proves \eqref{eq:derived-phi-depth-regularity} uniformly for $t \in [0,T]$.

Finally, the uniform bound on $D_\theta D_z\phi$ and the same coupling
argument give
\[
\left\|\int D_z\phi(z,\theta)\,(\mu_s(t)-\mu_r(t))(d\theta)\right\|
\le C_\phi W_2(\mu_s(t),\mu_r(t))
\le C_T|s-r|.
\]
This proves \eqref{eq:derived-Dzphi-depth-regularity}, uniformly for all
$z\in\mathbb R^{d_z}$ and $t\in[0,T]$.
\end{proof}

\section{Proofs for Section~\ref{sec:trained-lln}}
\label{app:trained-lln-proofs}

\subsection{Proof of Lemma~\ref{lem:aux-forward-lln}}
\label{app:proof-aux-forward-lln}

\begin{proof}
    We focus on fixed $x \in\supp\rho_X$ and $t \in [0,T]$ and write
    \[
    \widebar z_{\ell,L} := \widebar z_{\ell,L}(t;x),
    \qquad
    Z_t(s) := Z_t(s;x),
    \qquad
    \mu_s := \mu_s(t),
    \qquad
    \widebar \theta_{\ell,L} := \widebar \theta_{\ell,L}(t).
    \]
    Throughout this proof, unless otherwise indicated,
    $\E$ denotes expectation with respect to the initialization randomness.
    By Assumption~\ref{ass:trained-lln-independent-init}
    and the deterministic characteristic representation in
    Proposition~\ref{prop:continuum-wellposedness}, the auxiliary
    characteristics are independent and satisfy
    \[
    \widebar\theta_{\ell,L} \sim \mu_{s_\ell},
    \qquad
    \ell=0,\ldots,L-1.
    \]

    Consider
    \[
    e_{\ell,L}
    :=
    \sqrt{L}\bigl(\widebar z_{\ell,L}-Z_t(s_\ell)\bigr).
    \]
    By the equation for $Z_t(s)$, we have
    \begin{align}
        Z_t(s_{\ell+1})
        &=
        Z_t(s_\ell)
        +
        \int_{s_\ell}^{s_{\ell+1}}
        \E_{\theta\sim\mu_r}
        [\phi(Z_t(r),\theta)]\,dr
        \nonumber\\
        &=
        Z_t(s_\ell)
        +
        \frac1L
        \phi(Z_t(s_\ell),\widebar\theta_{\ell,L})
        -
        \frac1L
        \Bigl(
        \phi(Z_t(s_\ell),\widebar\theta_{\ell,L})
        -
        \E_{\theta\sim\mu_{s_\ell}}
        [\phi(Z_t(s_\ell),\theta)]
        \Bigr)
        \nonumber\\
        &\hspace{6em}
        -
        \Bigl(
        \frac1L
        \E_{\theta\sim\mu_{s_\ell}}
        [\phi(Z_t(s_\ell),\theta)]
        -
        \int_{s_\ell}^{s_{\ell+1}}
        \E_{\theta\sim\mu_r}
        [\phi(Z_t(r),\theta)]\,dr
        \Bigr).
        \label{eq:z-relation}
    \end{align}
    Since
    \begin{equation}
        \widebar z_{\ell+1,L}
        =
        \widebar z_{\ell,L}
        +
        \frac1L
        \phi(\widebar z_{\ell,L},\widebar\theta_{\ell,L}),
        \label{eq:iter}
    \end{equation}
    subtracting \eqref{eq:z-relation} from \eqref{eq:iter} and
    multiplying by $\sqrt L$ gives
    \begin{equation}
        e_{\ell+1,L}
        =
        e_{\ell,L}
        +
        I_{\ell,L}
        +
        J_{\ell,L}
        +
        K_{\ell,L},
        \label{eq:e-ijk}
    \end{equation}
    where
    \begin{align*}
        I_{\ell,L}
        &=
        \frac1{\sqrt L}
        \Bigl(
        \phi(\widebar z_{\ell,L},\widebar\theta_{\ell,L})
        -
        \phi(Z_t(s_\ell),\widebar\theta_{\ell,L})
        \Bigr),
        \\
        J_{\ell,L}
        &=
        \frac1{\sqrt L}
        \Bigl(
        \phi(Z_t(s_\ell),\widebar\theta_{\ell,L})
        -
        \E_{\theta\sim\mu_{s_\ell}}
        [\phi(Z_t(s_\ell),\theta)]
        \Bigr),
        \\
        K_{\ell,L}
        &=
        \frac1{\sqrt L}
        \Bigl(
        \E_{\theta\sim\mu_{s_\ell}}
        [\phi(Z_t(s_\ell),\theta)]
        -
        L
        \int_{s_\ell}^{s_{\ell+1}}
        \E_{\theta\sim\mu_r}
        [\phi(Z_t(r),\theta)]\,dr
        \Bigr).
    \end{align*}
    From \eqref{eq:e-ijk}, we obtain
    \begin{align}
        |e_{\ell+1,L}|^2
        &=
        |e_{\ell,L}|^2
        +
        |I_{\ell,L}|^2
        +
        |J_{\ell,L}|^2
        +
        |K_{\ell,L}|^2
        \nonumber\\
        &\quad
        +
        2e_{\ell,L}^\top I_{\ell,L}
        +
        2e_{\ell,L}^\top J_{\ell,L}
        +
        2e_{\ell,L}^\top K_{\ell,L}
        \nonumber\\
        &\quad
        +
        2I_{\ell,L}^\top J_{\ell,L}
        +
        2I_{\ell,L}^\top K_{\ell,L}
        +
        2J_{\ell,L}^\top K_{\ell,L}
        \nonumber\\
        &\le
        |e_{\ell,L}|^2
        +
        3|I_{\ell,L}|^2
        +
        3|J_{\ell,L}|^2
        +
        3|K_{\ell,L}|^2
        \nonumber\\
        &\quad
        +
        2e_{\ell,L}^\top I_{\ell,L}
        +
        2e_{\ell,L}^\top J_{\ell,L}
        +
        2e_{\ell,L}^\top K_{\ell,L}.
        \label{eq:e-norm-bound}
    \end{align}

    We now estimate the expectation of the right-hand side of
    \eqref{eq:e-norm-bound} term by term.

    By the bound \eqref{eq:wp-forward-bound} in
    Proposition~\ref{prop:continuum-wellposedness},
    \begin{equation}
        \sup_{s\in[0,1]}|Z_t(s)|
        \le C_T.
        \label{eq:bdd-z-c}
    \end{equation}
    This bound is uniform in $t\in[0,T]$ and $x\in\supp\rho_X$,
    independently of $L$ and the auxiliary initialization samples.
    Here and below, the value of $C_T$ may change from line to line.

    We first estimate $|I_{\ell,L}|^2$.
    By the uniform Lipschitz bound in Assumption~\ref{ass:trained-lln}~(ii),
    \begin{equation}
        |I_{\ell,L}|
        \le
        \frac{C_\phi}{\sqrt L}
        |\widebar z_{\ell,L}-Z_t(s_\ell)|
        =
        \frac{C_\phi}{L}|e_{\ell,L}|.
        \label{eq:I-lip}
    \end{equation}
    Therefore, directly,
    \begin{equation}
        \E |I_{\ell,L}|^2
        \le
        \frac{C_T}{L^2}
        \E|e_{\ell,L}|^2.
        \label{eq:I-square-bound}
    \end{equation}

    We next estimate $|J_{\ell,L}|^2$.
    Since $\widebar\theta_{\ell,L}\sim\mu_{s_\ell}$, the random variable
    \[
    \phi(Z_t(s_\ell),\widebar\theta_{\ell,L})
    -
    \E_{\theta\sim\mu_{s_\ell}}
    [\phi(Z_t(s_\ell),\theta)]
    \]
    is centered. Using $\E|X-\E X|^2\le \E|X|^2$ with
    $X=\phi(Z_t(s_\ell),\widebar\theta_{\ell,L})$, we obtain
    \begin{align}
        \E|J_{\ell,L}|^2
        &=
        \frac1L
        \E
        \left|
        \phi(Z_t(s_\ell),\widebar\theta_{\ell,L})
        -
        \E_{\theta\sim\mu_{s_\ell}}
        [\phi(Z_t(s_\ell),\theta)]
        \right|^2\le
        \frac1L
        \E_{\theta\sim\mu_{s_\ell}}
        |\phi(Z_t(s_\ell),\theta)|^2.
        \label{eq:J-variance-bound}
    \end{align}
    By \eqref{eq:phi-linear-growth} and \eqref{eq:bdd-z-c},
    \begin{align}
        \E|J_{\ell,L}|^2
        &\le
        \frac{C_\phi^2|Z_t(s_\ell)|^2}{L}
        \le
        \frac{C_T}{L}.
        \label{eq:J-square-bound}
    \end{align}

    We next estimate $|K_{\ell,L}|^2$. By the state bound and depth estimate
    \eqref{eq:wp-forward-bound}, \eqref{eq:z-depth-lipschitz} in
    Proposition~\ref{prop:continuum-wellposedness}, the averaged-field
    estimate \eqref{eq:derived-phi-depth-regularity} in
    Lemma~\ref{lem:depth-regularity}, and the bound on $D_z\phi$,
    \[
    \begin{aligned}
    |\E_{\theta\sim\mu_s}[\phi(Z_t(s),\theta)]-\E_{\theta\sim\mu_r}[\phi(Z_t(r),\theta)]|
    &\le C_\phi|Z_t(s)-Z_t(r)|
    +C_T|s-r|\,|Z_t(r)|\\
    &\le C_T|s-r|,
    \qquad s,r\in[0,1].
    \end{aligned}
    \]
    Since $s_{\ell+1}-s_\ell=1/L$, the definition of $K_{\ell,L}$ gives
    \[
    K_{\ell,L}
    =\sqrt L\int_{s_\ell}^{s_{\ell+1}}
    \bigl(\E_{\theta\sim\mu_{s_\ell}}[\phi(Z_t(s_\ell),\theta)]-\E_{\theta\sim\mu_r}[\phi(Z_t(r),\theta)]\bigr)\,dr.
    \]
    Therefore,
    \begin{equation}
        |K_{\ell,L}|
        \le
        C_T\sqrt L
        \int_{s_\ell}^{s_{\ell+1}}
        (r-s_\ell)\,dr
        \le
        \frac{C_T}{L^{3/2}}.
        \label{eq:K-bound}
    \end{equation}
    In particular,
    \begin{equation}
        |K_{\ell,L}|^2
        \le
        \frac{C_T}{L^3}.
        \label{eq:K-square-bound}
    \end{equation}

    We now consider the cross terms involving $e_{\ell,L}$.

    For $e_{\ell,L}^\top I_{\ell,L}$, by
    \eqref{eq:I-lip},
    \begin{align}
        \E[e_{\ell,L}^\top I_{\ell,L}]
        &\le
        \E\bigl[
        |e_{\ell,L}|\,|I_{\ell,L}|
        \bigr] \le
        \frac{C_\phi}{L}
        \E|e_{\ell,L}|^2
        \le
        \frac{C_T}{L}
        \E|e_{\ell,L}|^2.
        \label{eq:eI-bound}
    \end{align}

    For the term $e_{\ell,L}^\top J_{\ell,L}$, let
    \[
    \mathcal F_\ell
    :=
    \sigma(
        \widebar\theta_{0,L},\ldots,
        \widebar\theta_{\ell-1,L}
    ).
    \]
    Since $\widebar z_{\ell,L}$ depends only on
    $\widebar\theta_{0,L},\ldots,\widebar\theta_{\ell-1,L}$,
    the random variable $e_{\ell,L}$ is
    $\mathcal F_\ell$-measurable. On the other hand,
    $\widebar\theta_{\ell,L}$ is independent of $\mathcal F_\ell$ and
    has law $\mu_{s_\ell}$. Hence
    \begin{align*}
        \E[J_{\ell,L}\mid\mathcal F_\ell]
        &=
        \frac1{\sqrt L}
        \left(
        \E[
        \phi(Z_t(s_\ell),\widebar\theta_{\ell,L})
        \mid\mathcal F_\ell]
        -
        \E_{\theta\sim\mu_{s_\ell}}
        [\phi(Z_t(s_\ell),\theta)]
        \right)
        =0.
    \end{align*}
    Consequently,
    \begin{align}
        \E[e_{\ell,L}^\top J_{\ell,L}]
        &=
        \E\left[
        \E[
        e_{\ell,L}^\top J_{\ell,L}
        \mid\mathcal F_\ell]
        \right] =
        \E\left[
        e_{\ell,L}^\top
        \E[J_{\ell,L}\mid\mathcal F_\ell]
        \right]
        =0.
        \label{eq:eJ-zero}
    \end{align}

    Finally, for $e_{\ell,L}^\top K_{\ell,L}$, by
    Cauchy--Schwarz and \eqref{eq:K-square-bound},
    \[
    \E\bigl[
    e_{\ell,L}^\top K_{\ell,L}
    \bigr]
    \le
    \sqrt{\E|e_{\ell,L}|^2}
    \sqrt{\E|K_{\ell,L}|^2}
    \le
    \frac{C_T}{L^{3/2}}
    \sqrt{\E|e_{\ell,L}|^2}.
    \]
    By Young's inequality, with parameter $1/L$,
    \begin{equation}
        2\E\bigl[
        e_{\ell,L}^\top K_{\ell,L}
        \bigr]
        \le
        \frac1L
        \E|e_{\ell,L}|^2
        +
        \frac{C_T}{L^2}.
        \label{eq:eK-bound}
    \end{equation}

    Plugging
    \eqref{eq:I-square-bound},
    \eqref{eq:J-square-bound},
    \eqref{eq:K-square-bound},
    \eqref{eq:eI-bound},
    \eqref{eq:eJ-zero},
    and \eqref{eq:eK-bound}
    into \eqref{eq:e-norm-bound}, we obtain
    \[
    \E|e_{\ell+1,L}|^2
    \le
    \left(
        1+\frac{C_T}{L}
    \right)
    \E|e_{\ell,L}|^2
    +
    \frac{C_T}{L},
    \qquad
    \ell=0,\ldots,L-1.
    \]
    Since $e_{0,L}=0$, the discrete Gronwall inequality yields
    \[
    \max_{0\le\ell\le L}
    \E|e_{\ell,L}|^2
    \le
    C_T.
    \]
    Recalling the definition of $e_{\ell,L}$, we therefore obtain
    \[
    \max_{0\le\ell\le L}
    \E
    |\widebar z_{\ell,L}-Z_t(s_\ell)|^2
    \le
    \frac{C_T}{L}.
    \]

    All constants above are uniform in $t\in[0,T]$ by
    Assumption~\ref{ass:trained-lln}~(ii),
    Proposition~\ref{prop:continuum-wellposedness}, and
    Lemma~\ref{lem:depth-regularity}. Moreover, since the data distribution
    has compact support and $V$ is fixed, $|Vx|$ is uniformly bounded
    for $x$ in the support of the data distribution. Hence the
    preceding estimate is uniform in both $t$ and $x$. Therefore,
    \[
    \sup_{t\in[0,T]}
    \max_{0\le\ell\le L}
    \sup_{x\in\operatorname{supp}\rho_X}
    \E
    \left|
    \widebar z_{\ell,L}(t;x)-Z_t(s_\ell;x)
    \right|^2
    \le
    \frac{C_T}{L},
    \]
    as claimed.
\end{proof}

\subsection{Uniform bounds and stability of discrete forward--adjoint systems}
\label{app:proof-discrete-forward-adjoint-stability}

\begin{lemma}[Uniform bounds and stability of discrete forward--adjoint systems]
\label{lem:discrete-forward-adjoint-stability}
Let Assumption~\ref{ass:trained-lln} hold. For $L\ge1$ and $i=1,2$,
let $\zeta_0^{(i)},\pi_L^{(i)}\in\mathbb R^{d_z}$ be arbitrary initial
and terminal values, let $\vartheta_j^{(i)}\in\mathbb R^{d_\theta}$ and
$u_j^{(i)}\in\mathbb R^{d_z}$, $0\le j<L$, be arbitrary deterministic
sequences, and define $\zeta_\ell^{(i)}$ and $\pi_\ell^{(i)}$ by
\[
\begin{aligned}
\zeta_{\ell+1}^{(i)}
&=\zeta_\ell^{(i)}+\frac1L
\phi(\zeta_\ell^{(i)},\vartheta_\ell^{(i)}),\\
\pi_\ell^{(i)}
&=\left[I+\frac1L
D_z\phi(u_\ell^{(i)},\vartheta_\ell^{(i)})\right]^\top\pi_{\ell+1}^{(i)},
\qquad 0\le \ell<L.
\end{aligned}
\]
The state inputs $u_j^{(i)}$ need not be generated by a discrete forward recursion. The following estimates are deterministic inequalities. When applied to random inputs, they hold for each fixed realization.
\begin{enumerate}
\item[(i)] Uniform boundedness:
\begin{equation}
\max_{0\le \ell\le L}|\zeta_\ell^{(i)}|
\le e^{C_\phi}|\zeta_0^{(i)}|,
\qquad
\max_{0\le \ell\le L}|\pi_\ell^{(i)}|
\le e^{C_\phi}|\pi_L^{(i)}|.
\label{eq:discrete-pathwise-bounds}
\end{equation}

\item[(ii)] Forward stability: there exists $C<\infty$, depending only
on $C_\phi$, such that
\begin{equation}
\max_{0\le \ell\le L}|\zeta_\ell^{(1)}-\zeta_\ell^{(2)}|
\le C\left(
|\zeta_0^{(1)}-\zeta_0^{(2)}|
+\frac1L\sum_{j=0}^{L-1}
|\vartheta_j^{(1)}-\vartheta_j^{(2)}|
\right).
\label{eq:discrete-forward-stability}
\end{equation}

\item[(iii)] Adjoint stability: if
$\max_{i=1,2}|\pi_L^{(i)}|\le M$, then there exists
$C_M<\infty$, depending only on $C_\phi$ and $M$, such that
\begin{equation}
\begin{aligned}
\max_{0\le \ell\le L}|\pi_\ell^{(1)}-\pi_\ell^{(2)}|
\le C_M\Bigg(|\pi_L^{(1)}-\pi_L^{(2)}| +\frac1L\sum_{j=0}^{L-1}
\bigl(|u_j^{(1)}-u_j^{(2)}|
+|\vartheta_j^{(1)}-\vartheta_j^{(2)}|\bigr)
\Bigg).
\end{aligned}
\label{eq:discrete-adjoint-stability}
\end{equation}
The stability constants are independent of $L$ and of the parameter
and state-input sequences.
\end{enumerate}
Consequently, there exists $C_T<\infty$, independent of $L$,
training time, and initialization samples, such that the finite and
auxiliary forward states and adjoints satisfy
\begin{equation}
\sup_{t\in[0,T]}\max_{0\le\ell\le L}
\sup_{x\in\operatorname{supp}\rho_X}
\bigl(|z_{\ell,L}(t;x)|+|\widebar z_{\ell,L}(t;x)|\bigr)
\le C_T,
\label{eq:finite-forward-uniform-bound}
\end{equation}
\begin{equation}
\sup_{t\in[0,T]}\max_{0\le\ell\le L}
\sup_{(x,y)\in\operatorname{supp}\rho}
\bigl(|p_{\ell,L}(t;x,y)|+|\widebar p_{\ell,L}(t;x,y)|\bigr)
\le C_T,
\label{eq:finite-adjoint-uniform-bound}
\end{equation}
and the intermediate adjoint satisfies
\begin{equation}
\sup_{t\in[0,T]}\max_{0\le\ell\le L}
\sup_{(x,y)\in\operatorname{supp}\rho}
|\widetilde p_{\ell,L}(t;x,y)|
\le C_T.
\label{eq:aux-intermediate-adjoint-uniform-bound}
\end{equation}
The first two bounds depend only on $C_\phi$, $V$, and the data
support; the last one also uses the continuum forward bound
\eqref{eq:wp-forward-bound} of
Proposition~\ref{prop:continuum-wellposedness}.
\end{lemma}

\begin{proof}
All estimates below are deterministic. We use $C$ for constants
depending only on $C_\phi$, and $C_M$ when dependence on the terminal
bound $M$ is also allowed.

\smallskip
\noindent\textbf{Uniform boundedness.}
By the growth bound \eqref{eq:phi-linear-growth} and the uniform bound
on $D_z\phi$, the forward and backward recursions imply
\[
|\zeta_{\ell+1}^{(i)}|
\le\left(1+\frac{C_\phi}{L}\right)|\zeta_\ell^{(i)}|,
\qquad
|\pi_\ell^{(i)}|
\le\left(1+\frac{C_\phi}{L}\right)|\pi_{\ell+1}^{(i)}|.
\]
Iterating in the corresponding directions and using
$(1+C_\phi/L)^L\le e^{C_\phi}$ proves
\eqref{eq:discrete-pathwise-bounds}.

For the finite and auxiliary forward states, the initial state is
$Vx$, uniformly bounded on $\operatorname{supp}\rho_X$.
Thus \eqref{eq:discrete-pathwise-bounds} proves
\eqref{eq:finite-forward-uniform-bound}. Their adjoints have terminal
values $z_{L,L}-y$ and $\widebar z_{L,L}-y$, respectively, which are
uniformly bounded by this forward bound and compactness of the data
support. The backward estimate then proves
\eqref{eq:finite-adjoint-uniform-bound}. For the intermediate adjoint,
the terminal value is $Z_t(1;x)-y$; the continuum forward bound
\eqref{eq:wp-forward-bound} in
Proposition~\ref{prop:continuum-wellposedness} supplies the corresponding
terminal bound. The same backward estimate proves
\eqref{eq:aux-intermediate-adjoint-uniform-bound}; here the state input
$u_\ell=Z_t(s_\ell;x)$ is not generated by a discrete forward
recursion, which the lemma allows. These arguments are uniform over
$t\in[0,T]$ and all initialization samples.

\smallskip
\noindent\textbf{Forward stability.}
Set $d_\ell:=|\zeta_\ell^{(1)}-\zeta_\ell^{(2)}|$ and
$\delta\vartheta_\ell:=|\vartheta_\ell^{(1)}-\vartheta_\ell^{(2)}|$.
The mean value theorem and the uniform bounds on $D_z\phi$ and
$D_\theta\phi$ give
\[
d_{\ell+1}
\le\left(1+\frac{C_\phi}{L}\right)d_\ell
+\frac{C_\phi}{L}\delta\vartheta_\ell.
\]
Iteration yields, for $0\le \ell\le L$,
\[
\begin{aligned}
d_\ell \le\left(1+\frac{C_\phi}{L}\right)^\ell d_0
+\frac{C_\phi}{L}\sum_{j=0}^{\ell-1}
\left(1+\frac{C_\phi}{L}\right)^{\ell-1-j}
\delta\vartheta_j \le e^{C_\phi}\left(d_0+
\frac{C_\phi}{L}\sum_{j=0}^{L-1}\delta\vartheta_j\right),
\end{aligned}
\]
where the sum is empty for $\ell=0$. Taking the maximum proves
\eqref{eq:discrete-forward-stability}.

\smallskip
\noindent\textbf{Adjoint stability.}
Write
\[
A_\ell^{(i)}:=D_z\phi(u_\ell^{(i)},\vartheta_\ell^{(i)}),
\qquad e_\ell:=\pi_\ell^{(1)}-\pi_\ell^{(2)}.
\]
By the mean value theorem and the uniform bounds on $D_z^2\phi$ and
$D_\theta D_z\phi$,
\[
\|A_\ell^{(1)}-A_\ell^{(2)}\|
\le C_\phi\bigl(
|u_\ell^{(1)}-u_\ell^{(2)}|
+|\vartheta_\ell^{(1)}-\vartheta_\ell^{(2)}|\bigr).
\]
Subtracting the backward recursions gives
\[
e_\ell
=\left(I+\frac1L A_\ell^{(1)}\right)^\top e_{\ell+1}
+\frac1L(A_\ell^{(1)}-A_\ell^{(2)})^\top\pi_{\ell+1}^{(2)}.
\]
The terminal bound and \eqref{eq:discrete-pathwise-bounds} imply
$\max_\ell|\pi_\ell^{(2)}|\le e^{C_\phi}M$. Hence
\[
|e_\ell|
\le\left(1+\frac{C_\phi}{L}\right)|e_{\ell+1}|
+\frac{C_M}{L}\bigl(
|u_\ell^{(1)}-u_\ell^{(2)}|
+|\vartheta_\ell^{(1)}-\vartheta_\ell^{(2)}|\bigr).
\]
Backward iteration yields, for $0\le \ell\le L$,
\[
\begin{aligned}
|e_\ell|
&\le\left(1+\frac{C_\phi}{L}\right)^{L-\ell}|e_L| +\frac{C_M}{L}\sum_{j=\ell}^{L-1}
\left(1+\frac{C_\phi}{L}\right)^{j-\ell}
\bigl(|u_j^{(1)}-u_j^{(2)}|
+|\vartheta_j^{(1)}-\vartheta_j^{(2)}|\bigr)\\
&\le e^{C_\phi}\left(
|e_L|+\frac{C_M}{L}\sum_{j=0}^{L-1}
\bigl(|u_j^{(1)}-u_j^{(2)}|
+|\vartheta_j^{(1)}-\vartheta_j^{(2)}|\bigr)\right),
\end{aligned}
\]
where the sum is empty for $\ell=L$. Taking the maximum proves
\eqref{eq:discrete-adjoint-stability}.
\end{proof}

\subsection{Proof of Lemma~\ref{lem:aux-adjoint-lln}}
\label{app:proof-aux-adjoint-lln}

\begin{proof}
We split the proof into two steps.

\medskip
\noindent
\textbf{Step 1: Comparison of $\widetilde p_{\ell,L}$ with
$P_t(s_\ell)$.}

We focus on fixed $(x,y)\in\supp\rho$ and $t \in [0,T]$ and write
    \[
    \widetilde p_{\ell,L} := \widetilde p_{\ell,L}(t;x,y),
    \quad
    P_t(s) := P_t(s;x,y),
    \quad
    Z_t(s) := Z_t(s;x),\quad
    \mu_s := \mu_s(t),
    \quad
    \widebar \theta_{\ell,L} := \widebar \theta_{\ell,L}(t).
    \]
    Throughout this proof, unless otherwise indicated,
    $\E$ denotes expectation with respect to the initialization randomness.
    By Assumption~\ref{ass:trained-lln-independent-init}
    and the deterministic characteristic representation in
    Proposition~\ref{prop:continuum-wellposedness}, the auxiliary
    characteristics are independent and satisfy
    \[
    \widebar\theta_{\ell,L} \sim \mu_{s_\ell},
    \qquad
    \ell=0,\ldots,L-1.
    \]

    Consider
    \[
    e_{\ell,L}
    :=
    \sqrt{L}\bigl(\widetilde p_{\ell,L}-P_t(s_\ell)\bigr).
    \]
    By the equation for $P_t(s)$, we have
    \begin{align}
        P_t(s_{\ell+1})
        &=
        P_t(s_\ell)
        -
        \int_{s_\ell}^{s_{\ell+1}}
        \E_{\theta\sim\mu_r}
        [D_z \phi(Z_t(r),\theta)]^\top P_t(r) \,dr
        \nonumber\\
        &=
        P_t(s_\ell)
        -
        \frac1L
        D_z \phi(Z_t(s_\ell),\widebar\theta_{\ell,L})^\top P_t(s_{\ell+1})
        \nonumber\\
        &\quad+
        \frac1L
        \Bigl(
        D_z \phi(Z_t(s_\ell),\widebar\theta_{\ell,L})^\top P_t(s_{\ell+1})
        -
        \E_{\theta\sim\mu_{s_\ell}}
        [D_z \phi(Z_t(s_\ell),\theta)]^\top P_t(s_{\ell+1})
        \Bigr)
        \nonumber\\
        &\quad+
        \Bigl(
        \frac1L
        \E_{\theta\sim\mu_{s_\ell}}
        [D_z \phi(Z_t(s_\ell),\theta)]^\top P_t(s_{\ell+1})
        \nonumber\\
        &\qquad-
        \int_{s_\ell}^{s_{\ell+1}}
        \E_{\theta\sim\mu_r}
        [D_z \phi(Z_t(r),\theta)]^\top P_t(r) \,dr
        \Bigr).
        \label{eq:p-relation}
    \end{align}
    Since
    \begin{equation}
        \widetilde p_{\ell+1,L}
        =
        \widetilde p_{\ell,L}
        -
        \frac1L
        D_z \phi(Z_t(s_\ell),\widebar\theta_{\ell,L})^\top \widetilde{p}_{\ell+1, L},
        \label{eq:iter-p}
    \end{equation}
    subtracting \eqref{eq:p-relation} from \eqref{eq:iter-p},
rearranging in the backward direction, and multiplying by $\sqrt L$
gives
\begin{equation}
e_{\ell,L}
=
e_{\ell+1,L}
+
\widehat I_{\ell,L}
+
\widehat J_{\ell,L}
+
\widehat K_{\ell,L},
\label{eq:e-ijk-p-backward}
\end{equation}
where
\begin{align*}
\widehat I_{\ell,L}
&:=
\frac1L
D_z\phi(Z_t(s_\ell),\widebar\theta_{\ell,L})^\top
e_{\ell+1,L},
\\
\widehat J_{\ell,L}
&:=
\frac1{\sqrt L}
\Bigl(
D_z\phi(Z_t(s_\ell),\widebar\theta_{\ell,L})^\top
P_t(s_{\ell+1})
-
\E_{\theta\sim\mu_{s_\ell}}
[D_z\phi(Z_t(s_\ell),\theta)]^\top
P_t(s_{\ell+1})
\Bigr),
\\
\widehat K_{\ell,L}
&:=
-\frac1{\sqrt L}
\Bigl(
L\int_{s_\ell}^{s_{\ell+1}}
\E_{\theta\sim\mu_r}
[D_z\phi(Z_t(r),\theta)]^\top P_t(r)\,dr
-
\E_{\theta\sim\mu_{s_\ell}}
[D_z\phi(Z_t(s_\ell),\theta)]^\top
P_t(s_{\ell+1})
\Bigr).
\end{align*}
Thus
\begin{align}
|e_{\ell,L}|^2
&\le
|e_{\ell+1,L}|^2
+
3|\widehat I_{\ell,L}|^2
+
3|\widehat J_{\ell,L}|^2
+
3|\widehat K_{\ell,L}|^2
\nonumber\\
&\quad
+
2e_{\ell+1,L}^\top\widehat I_{\ell,L}
+
2e_{\ell+1,L}^\top\widehat J_{\ell,L}
+
2e_{\ell+1,L}^\top\widehat K_{\ell,L}.
\label{eq:e-norm-bound-p-backward}
\end{align}

    We now estimate the expectation of the right-hand side of
\eqref{eq:e-norm-bound-p-backward} term by term.

We first record bounds for the averaged Jacobian and the continuum adjoint.
By Assumption~\ref{ass:trained-lln}~(ii),
\begin{equation}
    \left\|
\E_{\theta\sim\mu_s}
[D_z\phi(Z_t(s),\theta)]
\right\|
\le
 C_\phi. \label{eq:est-vec-fld-p}
\end{equation}
By the bound \eqref{eq:wp-adjoint-bound} in
Proposition~\ref{prop:continuum-wellposedness},
\begin{equation}
\sup_{s\in[0,1]}|P_t(s)|
\le C_T.
\label{eq:p-uniform-bound}
\end{equation}
This bound is uniform in $t\in[0,T]$ and $(x,y)\in\supp\rho$,
independently of $L$ and the auxiliary initialization samples.

We first estimate $|\widehat I_{\ell,L}|^2$. By the uniform bound on
$D_z\phi$,
\begin{equation}
\E|\widehat I_{\ell,L}|^2
\le
\frac{C_\phi^2}{L^2}
\E|e_{\ell+1,L}|^2.
\label{eq:I-p-square}
\end{equation}

We next estimate $|\widehat J_{\ell,L}|^2$. Since
$\widebar\theta_{\ell,L}\sim\mu_{s_\ell}$, the random vector
\[
D_z\phi(Z_t(s_\ell),\widebar\theta_{\ell,L})^\top
P_t(s_{\ell+1})
-
\E_{\theta\sim\mu_{s_\ell}}
[D_z\phi(Z_t(s_\ell),\theta)]^\top
P_t(s_{\ell+1})
\]
is centered. Using $\E|X-\E X|^2\le\E|X|^2$ with
$X=D_z\phi(Z_t(s_\ell),\widebar\theta_{\ell,L})^\top P_t(s_{\ell+1})$,
we obtain
\begin{align}
\E|\widehat J_{\ell,L}|^2
&=
\frac1L
\E
\left|
D_z\phi(Z_t(s_\ell),\widebar\theta_{\ell,L})^\top
P_t(s_{\ell+1})
-
\E_{\theta\sim\mu_{s_\ell}}
[D_z\phi(Z_t(s_\ell),\theta)]^\top
P_t(s_{\ell+1})
\right|^2
\nonumber\\
&\le
\frac1L
\E_{\theta\sim\mu_{s_\ell}}
\left|
D_z\phi(Z_t(s_\ell),\theta)^\top
P_t(s_{\ell+1})
\right|^2
\nonumber\\
&\le
\frac{C_\phi^2|P_t(s_{\ell+1})|^2}{L}.
\end{align}
Using \eqref{eq:p-uniform-bound}, we conclude that
\begin{equation}
\E|\widehat J_{\ell,L}|^2
\le
\frac{C_T}{L}.
\label{eq:J-p-square}
\end{equation}

We next estimate the deterministic discretization error
$\widehat K_{\ell,L}$. For convenience, define the averaged Jacobian
as a function of the state,
\[
\bar A_s(z)
:=
\E_{\theta\sim\mu_s}
[D_z\phi(z,\theta)].
\]
Then
\begin{align}
\widehat K_{\ell,L}
&=
-\sqrt L
\int_{s_\ell}^{s_{\ell+1}}
\Bigl(
\bar A_r(Z_t(r))^\top P_t(r)
-
\bar A_{s_\ell}(Z_t(s_\ell))^\top P_t(s_{\ell+1})
\Bigr)
\,dr.
\label{eq:K-p-rewrite}
\end{align}
Together with the uniform bound on $D_z^2\phi$ and the averaged-Jacobian
estimate \eqref{eq:derived-Dzphi-depth-regularity} in
Lemma~\ref{lem:depth-regularity},
the depth estimate \eqref{eq:z-depth-lipschitz} in
Proposition~\ref{prop:continuum-wellposedness} implies
\[
\begin{aligned}
\|\bar A_s(Z_t(s))-\bar A_r(Z_t(r))\|
&\le C_\phi|Z_t(s)-Z_t(r)|+C_T|s-r|\\
&\le C_T|s-r|,
\qquad s,r\in[0,1].
\end{aligned}
\]
Combining this with \eqref{eq:est-vec-fld-p}, \eqref{eq:p-uniform-bound},
and the adjoint depth estimate \eqref{eq:p-depth-lipschitz} in
Proposition~\ref{prop:continuum-wellposedness} gives
\[
\left|
\bar A_s(Z_t(s))^\top P_t(s)-\bar A_r(Z_t(r))^\top P_t(r)
\right|
\le C_T|s-r|.
\]
For $r\in[s_\ell,s_{\ell+1}]$, add and subtract
$\bar A_{s_\ell}(Z_t(s_\ell))^\top P_t(s_\ell)$ to account for the shifted
adjoint in \eqref{eq:K-p-rewrite}. The same adjoint depth estimate yields
\[
\begin{aligned}
&\left|
\bar A_r(Z_t(r))^\top P_t(r)
-\bar A_{s_\ell}(Z_t(s_\ell))^\top P_t(s_{\ell+1})
\right|\\
&\quad\le C_T|r-s_\ell|
+C_\phi|P_t(s_\ell)-P_t(s_{\ell+1})|\\
&\quad\le C_T\bigl(|r-s_\ell|+L^{-1}\bigr).
\end{aligned}
\]
Consequently, \eqref{eq:K-p-rewrite} gives
\begin{align}
|\widehat K_{\ell,L}|
&\le C_T\sqrt L\int_{s_\ell}^{s_{\ell+1}}
\bigl(|r-s_\ell|+L^{-1}\bigr)\,dr
\le \frac{C_T}{L^{3/2}}.
\end{align}
Therefore,
\begin{equation}
\E|\widehat K_{\ell,L}|^2
=
|\widehat K_{\ell,L}|^2
\le
\frac{C_T}{L^3}.
\label{eq:K-p-square}
\end{equation}

For the first cross term, using
$\|D_z\phi(z,\theta)\|\le C_\phi$, we have
\begin{align}
2\E\left[
e_{\ell+1,L}^\top\widehat I_{\ell,L}
\right]
&=
\frac{2}{L}
\E\left[
e_{\ell+1,L}^\top
D_z\phi(Z_t(s_\ell),\widebar\theta_{\ell,L})^\top
e_{\ell+1,L}
\right] \le
\frac{2C_\phi}{L}
\E|e_{\ell+1,L}|^2.
\label{eq:cross-I-p}
\end{align}

For the centered sampling term, let
\[
\mathcal F_{\ell+1}^+
:=
\sigma(
\widebar\theta_{\ell+1,L},\ldots,
\widebar\theta_{L-1,L}).
\]
By construction, $e_{\ell+1,L}$ is
$\mathcal F_{\ell+1}^+$-measurable, whereas
$\widebar\theta_{\ell,L}$ is independent of
$\mathcal F_{\ell+1}^+$. Moreover,
since $\widebar\theta_{\ell,L}\sim\mu_{s_\ell}$,
\[
\E\left[
\widehat J_{\ell,L}
\mid
\mathcal F_{\ell+1}^+
\right]
=
0.
\]
Therefore,
\begin{align}
\E\left[
e_{\ell+1,L}^\top\widehat J_{\ell,L}
\right]
&=
\E\left[
e_{\ell+1,L}^\top
\E\left[
\widehat J_{\ell,L}
\mid
\mathcal F_{\ell+1}^+
\right]
\right]
=0.
\label{eq:cross-J-p}
\end{align}

Finally, for the discretization cross term, Young's inequality gives
\[
2
\left|
e_{\ell+1,L}^\top\widehat K_{\ell,L}
\right|
\le
\frac1L
|e_{\ell+1,L}|^2
+
L|\widehat K_{\ell,L}|^2.
\]
Using \eqref{eq:K-p-square}, we obtain
\begin{equation}
2\E
\left|
e_{\ell+1,L}^\top\widehat K_{\ell,L}
\right|
\le
\frac1L
\E|e_{\ell+1,L}|^2
+
\frac{C_T}{L^2}.
\label{eq:cross-K-p}
\end{equation}

Combining
\eqref{eq:I-p-square},
\eqref{eq:J-p-square},
\eqref{eq:K-p-square},
and
\eqref{eq:cross-I-p}--\eqref{eq:cross-K-p},
we obtain
\begin{equation}
\E|e_{\ell,L}|^2
\le
\left(1+\frac{C_T}{L}\right)
\E|e_{\ell+1,L}|^2
+
\frac{C_T}{L}.
\label{eq:backward-gronwall-p}
\end{equation}
Since
\[
e_{L,L}
=
\sqrt L\,
(\widetilde p_{L,L}-P_t(1))
=
0,
\]
a backward discrete Gronwall argument yields
\[
\max_{0\le\ell\le L}
\E|e_{\ell,L}|^2
\le C_T.
\]
Equivalently,
\begin{equation}
\max_{0\le\ell\le L}
\E
\left|
\widetilde p_{\ell,L}
-
P_t(s_\ell)
\right|^2
\le
\frac{C_T}{L}.
\label{eq:tilde-p-lln}
\end{equation}
All constants above are uniform in $t\in[0,T]$ by
    Assumption~\ref{ass:trained-lln}~(ii),
    Proposition~\ref{prop:continuum-wellposedness}, and
    Lemma~\ref{lem:depth-regularity}. Moreover, since the data distribution
    has compact support, the
    preceding estimate is uniform in $t$ and $(x,y)$. This proves
    \eqref{eq:aux-intermediate-adjoint-lln} and completes Step~1.

\medskip
\noindent
\textbf{Step 2: Comparison of $\widebar p_{\ell,L}$ with
$\widetilde p_{\ell,L}$.}

Let
\[
r_{\ell,L}
:=
\widebar p_{\ell,L}-\widetilde p_{\ell,L}.
\]
At the terminal depth,
\[
r_{L,L}
=
\widebar z_{L,L}-Z_t(1),
\]
and therefore Lemma~\ref{lem:aux-forward-lln} gives
\begin{equation}
\sup_{(x,y)\in\operatorname{supp}\rho}
\E |r_{L,L}|^2
\le
\frac{C_T}{L}.
\label{eq:r-terminal}
\end{equation}

Applying Lemma~\ref{lem:discrete-forward-adjoint-stability}(iii) to the
two adjoint systems, whose terminal values are bounded by
\eqref{eq:finite-forward-uniform-bound}, \eqref{eq:wp-forward-bound},
and the compactness of the data support, gives
\[
\max_{0\le\ell\le L}|r_{\ell,L}|
\le C_T\left(
|r_{L,L}|+
\frac1L\sum_{j=0}^{L-1}
|\widebar z_{j,L}-Z_t(s_j)|
\right).
\]
Squaring, applying Cauchy--Schwarz to the depth sum, and then taking
expectation and the supremum over the data support yields
\begin{align*}
\max_{0\le\ell\le L}
\sup_{(x,y)\in\operatorname{supp}\rho}
\E|r_{\ell,L}|^2 \le C_T\Bigg(
\sup_{(x,y)\in\operatorname{supp}\rho}\E|r_{L,L}|^2 +
\frac1L\sum_{j=0}^{L-1}
\sup_{x\in\operatorname{supp}\rho_X}
\E|\widebar z_{j,L}-Z_t(s_j)|^2
\Bigg).
\end{align*}

Using \eqref{eq:r-terminal} and
Lemma~\ref{lem:aux-forward-lln}, we conclude that
\begin{equation}
\sup_{t\in[0,T]}
\max_{0\le\ell\le L}
\sup_{(x,y)\in\operatorname{supp}\rho}
\E
|\widebar p_{\ell,L}-\widetilde p_{\ell,L}|^2
\le
\frac{C_T}{L}.
\label{eq:bar-tilde-p}
\end{equation}

Finally,
\[
|\widebar p_{\ell,L}-P_t(s_\ell)|^2
\le
2|\widebar p_{\ell,L}-\widetilde p_{\ell,L}|^2
+
2|\widetilde p_{\ell,L}-P_t(s_\ell)|^2.
\]
Combining \eqref{eq:aux-intermediate-adjoint-lln} and
\eqref{eq:bar-tilde-p} proves
\eqref{eq:aux-adjoint-lln}.

\end{proof}

\subsection{Proof of Proposition~\ref{prop:parameter-coupling}}
\label{app:proof-parameter-coupling}

\begin{proof}
We first compare the forward and adjoint variables generated by the
two parameter systems.

Throughout this proof, we adopt the following
notational convention: we suppress the parenthesized time argument $t$ from all
quantities except those directly acted on by $d/dt$, retaining the
training-time subscripts in $Z_t$ and $P_t$, and suppress the data argument
$x$ from the forward variables, and the data arguments $(x,y)$ from
the adjoint variables, unless they are needed explicitly. Thus, for
example, $z_{\ell,L}$ denotes
$z_{\ell,L}(t;x)$, while $p_{\ell,L}$ denotes
$p_{\ell,L}(t;x,y)$. Let
\[
\delta\theta_\ell
:=
\theta_{\ell,L}-\widebar\theta_{\ell,L},
\qquad
\delta z_\ell
:=
z_{\ell,L}-\widebar z_{\ell,L}.
\]
Define the mean-square parameter coupling error
\begin{equation}
A_L(t)
:=
\frac1L
\sum_{\ell=0}^{L-1}
\E
\left|
\theta_{\ell,L}(t)-\widebar\theta_{\ell,L}(t)
\right|^2.
\label{eq:parameter-coupling-error}
\end{equation}

The finite and auxiliary forward systems have the same initial state
$Vx$. Applying \eqref{eq:discrete-forward-stability} in
Lemma~\ref{lem:discrete-forward-adjoint-stability} gives, pathwise,
\[
\max_{0\le \ell\le L}|\delta z_\ell|
\le
\frac{C_T}{L}\sum_{j=0}^{L-1}|\delta\theta_j|.
\]
Therefore, by Cauchy--Schwarz, for every $\ell$,
\[
|\delta z_\ell|^2
\le
\frac{C_T}{L^2}
\left(\sum_{j=0}^{L-1}|\delta\theta_j|\right)^2
\le
\frac{C_T}{L}\sum_{j=0}^{L-1}|\delta\theta_j|^2.
\]
Taking expectation with respect to the initialization randomness and
then taking the supremum over the support of $\rho_X$, we obtain
\[
\sup_{x\in\operatorname{supp}\rho_X}
\mathbb{E}|\delta z_\ell|^2
\le
C_T
\frac{1}{L}
\sum_{j=0}^{L-1}
\mathbb{E}|\delta\theta_j|^2
=
C_T A_L(t).
\]
Hence
\begin{equation}
\max_{0\le \ell\le L}
\sup_{x\in\operatorname{supp}\rho_X}
\mathbb{E}
|\delta z_\ell|^2
\le
C_T A_L(t).
\label{eq:forward-coupling-stability}
\end{equation}

Combining this with Lemma~\ref{lem:aux-forward-lln}, we obtain
\begin{equation}
\max_{0\le\ell\le L}
\sup_{x\in\operatorname{supp}\rho_X}
\E
|z_{\ell,L}-Z_t(s_\ell)|^2
\le
C_T
\left(
A_L(t)+\frac1L
\right).
\label{eq:full-forward-error}
\end{equation}
In particular, the same bound holds after integration with respect to
the data distribution.

Next let
\[
\delta p_\ell
:=
p_{\ell,L}-\widebar p_{\ell,L}.
\]
At the terminal depth,
\[
\delta p_L
=
z_{L,L}-\widebar z_{L,L}
=
\delta z_L.
\]
Applying Lemma~\ref{lem:discrete-forward-adjoint-stability}(iii), with
the terminal values bounded by \eqref{eq:finite-forward-uniform-bound}
and the compactness of the data support, gives
\[
\max_{0\le \ell\le L}|\delta p_\ell|
\le
C_T\left(
|\delta z_L|
+\frac1L\sum_{j=0}^{L-1}
\bigl(|\delta z_j|+|\delta\theta_j|\bigr)
\right).
\]
Using $(a+b+c)^2\le C(a^2+b^2+c^2)$ and Cauchy--Schwarz gives, for every
$\ell$,
\[
|\delta p_\ell|^2
\le
C_T|\delta z_L|^2
+
\frac{C_T}{L}\sum_{j=0}^{L-1}|\delta z_j|^2
+
\frac{C_T}{L}\sum_{j=0}^{L-1}|\delta\theta_j|^2.
\]
Indeed,
\[
\left(\frac1L\sum_{j=0}^{L-1}|\delta z_j|\right)^2
\le\frac1L\sum_{j=0}^{L-1}|\delta z_j|^2,
\]
and the same estimate holds for the $\delta\theta_j$-term.

Taking expectation with respect to the initialization randomness and
then the supremum over $(x,y)\in\operatorname{supp}\rho$, we obtain
\[
\sup_{(x,y)\in\operatorname{supp}\rho}
\mathbb{E}|\delta p_\ell|^2
\le
C_T
\left[
\sup_{(x,y)\in\operatorname{supp}\rho}
\mathbb{E}|\delta z_L|^2
+
\frac1L
\sum_{j=0}^{L-1}
\sup_{(x,y)\in\operatorname{supp}\rho}
\mathbb{E}|\delta z_j|^2
+
\frac1L
\sum_{j=0}^{L-1}
\mathbb{E}|\delta\theta_j|^2
\right].
\]
By \eqref{eq:forward-coupling-stability},
\[
\sup_{(x,y)\in\operatorname{supp}\rho}
\mathbb{E}|\delta z_L|^2
\le
C_TA_L(t),
\qquad
\frac1L
\sum_{j=0}^{L-1}
\sup_{(x,y)\in\operatorname{supp}\rho}
\mathbb{E}|\delta z_j|^2
\le
C_TA_L(t),
\]
while, by definition,
\[
\frac1L
\sum_{j=0}^{L-1}
\mathbb{E}|\delta\theta_j|^2
=
A_L(t).
\]
Therefore,
\begin{equation}
\max_{0\le \ell\le L}
\sup_{(x,y)\in\operatorname{supp}\rho}
\mathbb{E}
|\delta p_\ell|^2
\le
C_T A_L(t).
\label{eq:adjoint-coupling-stability}
\end{equation}

Combining \eqref{eq:adjoint-coupling-stability} with
Lemma~\ref{lem:aux-adjoint-lln}, we obtain
\begin{equation}
\max_{0\le \ell\le L}
\sup_{(x,y)\in\operatorname{supp}\rho}
\E
|p_{\ell,L}-P_t(s_\ell)|^2
\le
C_T\left(
A_L(t)+\frac1L
\right).
\label{eq:full-adjoint-error}
\end{equation}

We now return to the parameter dynamics. The finite parameters satisfy
\[
\frac{d}{dt}\theta_{\ell,L}(t)
=
-
\E_\rho
\left[
D_\theta\phi(
z_{\ell,L},
\theta_{\ell,L}
)^\top
p_{\ell+1,L}
\right],
\]
whereas the auxiliary characteristics satisfy
\[
\frac{d}{dt}\widebar\theta_{\ell,L}(t)
=
-
\E_\rho
\left[
D_\theta\phi(
Z_t(s_\ell),
\widebar\theta_{\ell,L}
)^\top
P_t(s_\ell)
\right].
\]
Hence
\begin{align}
\frac{d}{dt}\delta\theta_\ell(t)
=
-
\E_\rho
\Big[
D_\theta\phi(
z_{\ell,L},
\theta_{\ell,L}
)^\top
p_{\ell+1,L}
-
D_\theta\phi(
Z_t(s_\ell),
\widebar\theta_{\ell,L}
)^\top
P_t(s_\ell)
\Big].
\label{eq:parameter-error-dynamics}
\end{align}
For convenience, we set
\[
B_\ell
:=
D_\theta\phi(z_{\ell,L},\theta_{\ell,L}),
\qquad
\widebar B_\ell
:=
D_\theta\phi(Z_t(s_\ell),\widebar\theta_{\ell,L}).
\]
We split the difference in the integrand of
\eqref{eq:parameter-error-dynamics} as
\begin{align*}
B_\ell^\top p_{\ell+1,L}
-\widebar B_\ell^\top P_t(s_\ell)
&=
B_\ell^\top
\bigl(p_{\ell+1,L}-P_t(s_\ell)\bigr) +
\bigl(B_\ell-\widebar B_\ell\bigr)^\top
P_t(s_\ell).
\end{align*}
Assumption~\ref{ass:trained-lln}~(ii) gives $\|B_\ell\|\le C_\phi$. Moreover, applying the mean-value theorem first in the state variable
and then in the parameter variable, and using the bounds on
$D_\theta D_z\phi$ and $D_\theta^2\phi$, yields
\begin{align*}
\|B_\ell-\widebar B_\ell\|
&\le
\|D_\theta\phi(z_{\ell,L},\theta_{\ell,L})
-D_\theta\phi(Z_t(s_\ell),\theta_{\ell,L})\|
+
\|D_\theta\phi(Z_t(s_\ell),\theta_{\ell,L})
-D_\theta\phi(Z_t(s_\ell),\widebar\theta_{\ell,L})\|
\\
&\le
C_\phi
\bigl(
|z_{\ell,L}-Z_t(s_\ell)|
+|\delta\theta_\ell|
\bigr).
\end{align*}
The continuum adjoint is uniformly bounded on $[0,T]$
by Proposition~\ref{prop:continuum-wellposedness}; hence the
preceding decomposition implies the pointwise estimate
\begin{align*}
\left|
B_\ell^\top p_{\ell+1,L}
-\widebar B_\ell^\top P_t(s_\ell)
\right| \le
C_T\Bigl(
|p_{\ell+1,L}-P_t(s_\ell)|
+|z_{\ell,L}-Z_t(s_\ell)|
+|\delta\theta_\ell|
\Bigr).
\end{align*}
Taking the $\rho$-expectation in
\eqref{eq:parameter-error-dynamics}, using
$|\E_\rho X|\le \E_\rho|X|$, and then applying Cauchy--Schwarz to the
two data-dependent error terms gives
\begin{align}
\left|
\frac{d}{dt}\delta\theta_\ell(t)
\right|
\le
C_T
\Big(
|\delta\theta_\ell(t)|
+
\left(\E_\rho|z_{\ell,L}-Z_t(s_\ell)|^2\right)^{1/2}
+
\left(\E_\rho|p_{\ell+1,L}-P_t(s_\ell)|^2\right)^{1/2}
\Big).
\label{eq:parameter-error-bound}
\end{align}

Since
\[
\frac{d}{dt} |\delta\theta_\ell(t)|^2
=
2\delta\theta_\ell(t)^\top
\frac{d}{dt}\delta\theta_\ell(t),
\]
we have
\[
\frac{d}{dt} |\delta\theta_\ell(t)|^2
\le
2|\delta\theta_\ell(t)|
\left|
\frac{d}{dt}\delta\theta_\ell(t)
\right|.
\]
Using \eqref{eq:parameter-error-bound}, we therefore have
\[
\begin{aligned}
\frac{d}{dt} |\delta\theta_\ell(t)|^2
\le C_T |\delta\theta_\ell(t)|
\Bigg(
&|\delta\theta_\ell(t)|
+
\Big(
\E_\rho |z_{\ell,L}-Z_t(s_\ell)|^2
\Big)^{1/2}+
\Big(
\E_\rho |p_{\ell+1,L}-P_t(s_\ell)|^2
\Big)^{1/2}
\Bigg).
\end{aligned}
\]
Applying Young's inequality to the last two products yields
\[
\begin{aligned}
\frac{d}{dt} |\delta\theta_\ell(t)|^2
\le C_T \Big(
|\delta\theta_\ell(t)|^2
+
\E_\rho |z_{\ell,L}-Z_t(s_\ell)|^2+
\E_\rho |p_{\ell+1,L}-P_t(s_\ell)|^2
\Big).
\end{aligned}
\]
Since $D_\theta\phi$, the finite adjoints, and the continuum adjoint
are uniformly bounded by
Lemma~\ref{lem:discrete-forward-adjoint-stability} and
Proposition~\ref{prop:continuum-wellposedness}, the finite and
auxiliary parameter velocities are bounded on $[0,T]$ by a deterministic
constant $C_T$. Both parameter systems start from the same parameters
by the construction in Section~\ref{subsec:independent-characteristics},
so $\delta\theta_\ell(0)=0$ and hence $|\delta\theta_\ell(t)|\le C_Tt$.
Consequently,
$\frac{d}{dt}|\delta\theta_\ell(t)|^2
=2\,\delta\theta_\ell(t)\cdot\frac{d}{dt}\delta\theta_\ell(t)$
is bounded by a deterministic constant, which justifies differentiation
under the initialization expectation.
Taking expectation with respect to the initialization gives
\[
\begin{aligned}
\frac{d}{dt}\E |\delta\theta_\ell(t)|^2
\le C_T \Big(
&\E |\delta\theta_\ell(t)|^2
+
\E\,\E_\rho |z_{\ell,L}-Z_t(s_\ell)|^2 +
\E\,\E_\rho |p_{\ell+1,L}-P_t(s_\ell)|^2
\Big).
\end{aligned}
\]

It remains to bound the last two terms by $C_T(A_L(t)+1/L)$.
For the forward discrepancy, \eqref{eq:full-forward-error}
directly gives
\[
\E\,\E_\rho
|z_{\ell,L}-Z_t(s_\ell)|^2
\le
C_T\left(A_L(t)+\frac{1}{L}\right).
\]
For the adjoint discrepancy, the index in
$p_{\ell+1,L}$ requires a small shift. We write
\[
p_{\ell+1,L}-P_t(s_\ell)
=
\big(
p_{\ell+1,L}-P_t(s_{\ell+1})
\big)
+
\big(
P_t(s_{\ell+1})-P_t(s_\ell)
\big).
\]
Therefore,
\[
\begin{aligned}
\E\,\E_\rho
|p_{\ell+1,L}-P_t(s_\ell)|^2
\le {}&
2\E\,\E_\rho
|p_{\ell+1,L}-P_t(s_{\ell+1})|^2 +
2\E_\rho
|P_t(s_{\ell+1})-P_t(s_\ell)|^2.
\end{aligned}
\]
The first term is controlled by integrating the stronger estimate
\eqref{eq:full-adjoint-error} over $\rho$. For the second one, by the depth estimate
\eqref{eq:p-depth-lipschitz} in Proposition~\ref{prop:continuum-wellposedness},
\[
|P_t(s_{\ell+1})-P_t(s_\ell)| \le \frac{C_T}{L}.
\]
Consequently,
\[
\E\,\E_\rho
|p_{\ell+1,L}-P_t(s_\ell)|^2
\le
C_T\left(
A_L(t)+\frac{1}{L}
\right),
\]
where the $O(L^{-2})$ contribution from the shift has been absorbed
into $O(L^{-1})$.

Combining the preceding estimates, for every
$\ell=0,\ldots,L-1$,
\[
\frac{d}{dt}\E |\delta\theta_\ell(t)|^2
\le
C_T\left(
\E |\delta\theta_\ell(t)|^2
+
A_L(t)
+
\frac{1}{L}
\right).
\]
Averaging over $\ell$ and recalling the definition of $A_L(t)$,
we obtain
\[
\begin{aligned}
\frac{d}{dt}A_L(t)
&=
\frac{1}{L}
\sum_{\ell=0}^{L-1}
\frac{d}{dt}
\E |\delta\theta_\ell(t)|^2
\le
C_T\left(
\frac{1}{L}
\sum_{\ell=0}^{L-1}
\E |\delta\theta_\ell(t)|^2
+
A_L(t)
+
\frac{1}{L}
\right)
\le
C_T\left(
A_L(t)+\frac{1}{L}
\right).
\end{aligned}
\]
Thus
\[
\frac{d}{dt}A_L(t)
\le
C_T\left(
A_L(t)+\frac{1}{L}
\right).
\]

Since $\delta\theta_\ell(0)=0$, as noted above, we have $A_L(0)=0$.
Gronwall's inequality therefore gives
\[
A_L(t)
\le
\frac{C_T}{L}
\int_0^t e^{C_T(t-r)}\,dr
\le
\frac{C_T}{L},
\qquad t\in[0,T],
\]
after enlarging $C_T$ if necessary. Hence
\[
\sup_{t\in[0,T]}
\frac{1}{L}
\sum_{\ell=0}^{L-1}
\E
\big|
\theta_{\ell,L}(t)-\widebar\theta_{\ell,L}(t)
\big|^2
\le
\frac{C_T}{L},
\]
which proves the first assertion. Substituting this bound into
\eqref{eq:forward-coupling-stability} gives
\[
\sup_{t\in[0,T]}
\max_{0\le\ell\le L}
\sup_{x\in\operatorname{supp}\rho_X}
\E
\left|
z_{\ell,L}(t;x)-\widebar z_{\ell,L}(t;x)
\right|^2
\le
\frac{C_T}{L}.
\]
Finally, combining \eqref{eq:full-adjoint-error} with the bound on
$A_L(t)$ gives
\[
\sup_{t\in[0,T]}
\max_{0\le\ell\le L}
\sup_{(x,y)\in\operatorname{supp}\rho}
\E
\left|
p_{\ell,L}(t;x,y)-P_t(s_\ell;x,y)
\right|^2
\le
\frac{C_T}{L}.
\]
This proves all three assertions of the proposition.
\end{proof}

\section{Proofs for Section~\ref{sec:trained-clt}}
\label{app:trained-clt-proofs}

\subsection{Properties of the sampling profiles}
\label{app:proof-sampling-profile-properties}

\begin{lemma}[Properties of the sampling profiles]
\label{lem:sampling-profile-properties}
Under Assumption~\ref{ass:trained-lln}, there exists $C_T<\infty$ such that the following hold.
\begin{enumerate}
    \item[(i)] Uniform boundedness:
    \[
    \sup_{x\in\operatorname{supp}\rho_X}
    |\Psi_t^Z(s,a;x)|
    +
    \sup_{(x,y)\in\operatorname{supp}\rho}
    |\Psi_t^P(s,a;x,y)|
    \le C_T
    \]
    for all $t\in[0,T]$, $s\in[0,1]$,
    and $a\in\mathbb R^{d_\theta}$. Consequently,
    \[
    \sup_{t\in[0,T]}\sup_{s\in[0,1]}
    \sup_{a\in\mathbb R^{d_\theta}}
    \|\Psi_t(s,a)\|_{\mathcal E}
    \le C_T.
    \]

    \item[(ii)] Centering: for all $t\in[0,T]$ and $s\in[0,1]$,
    \[
    \begin{aligned}
    &\int \Psi_t^Z(s,a;x)\,\mu_s^0(da)=0,
    &&x\in\operatorname{supp}\rho_X,\\
    &\int \Psi_t^P(s,a;x,y)\,\mu_s^0(da)=0,
    &&(x,y)\in\operatorname{supp}\rho.
    \end{aligned}
    \]
    In particular, $\int \Psi_t(s,a)\,\mu_s^0(da)=0$ in $\mathcal E$.

    \item[(iii)] Joint Lipschitz regularity:
    \[
    \begin{aligned}
    &\sup_{x\in\operatorname{supp}\rho_X}
    |\Psi_t^Z(s,a;x)-\Psi_{t'}^Z(r,b;x)| +
    \sup_{(x,y)\in\operatorname{supp}\rho}
    |\Psi_t^P(s,a;x,y)-\Psi_{t'}^P(r,b;x,y)|\\
    &\qquad \qquad\le C_T\bigl(|t-t'|+|s-r|+|a-b|\bigr).
    \end{aligned}
    \]
    Consequently,
    \[
    \|\Psi_t(s,a)-\Psi_{t'}(r,b)\|_{\mathcal E}
    \le C_T\bigl(
    |t-t'|+|s-r|+|a-b|
    \bigr)
    \]
    for all $t,t'\in[0,T]$, $s,r\in[0,1]$,
    and $a,b\in\mathbb R^{d_\theta}$.
\end{enumerate}
\end{lemma}

\begin{proof}
For (i), combine the growth bound \eqref{eq:phi-linear-growth} and the
uniform bound on $D_z\phi$ in Assumption~\ref{ass:trained-lln}~(ii) with
the uniform bounds \eqref{eq:wp-forward-bound}--\eqref{eq:wp-adjoint-bound} in
Proposition~\ref{prop:continuum-wellposedness}.

For (ii), the characteristic representation $(\Phi_t(s,\cdot))_\#\mu_s^0=\mu_s(t)$
from \eqref{eq:wp-characteristic-flow} in
Proposition~\ref{prop:continuum-wellposedness}, together with
the definitions \eqref{eq:Psi-Z}--\eqref{eq:Psi-P},
gives the centering identities for each fixed data point; the identity
in $\mathcal E$ follows.

For (iii), fix $t,t'\in[0,T]$, $s,r\in[0,1]$,
and $a,b\in\mathbb R^{d_\theta}$, and set
\[
\delta:=|t-t'|+|s-r|+|a-b|.
\]
By the depth and time regularity estimates
\eqref{eq:wp-flow-depth-parameter-lipschitz}--\eqref{eq:p-depth-lipschitz},
\eqref{eq:wp-flow-time-lipschitz}, and
\eqref{eq:wp-state-adjoint-time-lipschitz} in
Proposition~\ref{prop:continuum-wellposedness},
we have
\begin{equation}
\begin{aligned}
&\sup_{x\in\operatorname{supp}\rho_X}
|Z_t(s;x)-Z_{t'}(r;x)| +
\sup_{(x,y)\in\operatorname{supp}\rho}
|P_t(s;x,y)-P_{t'}(r;x,y)|\\
&\quad+
|\Phi_t(s,a)-\Phi_{t'}(r,b)|
\le C_T\delta.
\end{aligned}
\label{eq:sampling-state-flow-regularity}
\end{equation}

We next verify the corresponding regularity of
the averaged fields. By \eqref{eq:wp-law-time-lipschitz} in
Proposition~\ref{prop:continuum-wellposedness}
and \eqref{eq:propagated-W2-depth-regularity} in
Lemma~\ref{lem:depth-regularity},
\[
\begin{aligned}
W_2(\mu_s(t),\mu_r(t')) \le W_2(\mu_s(t),\mu_s(t'))+W_2(\mu_s(t'),\mu_r(t')) \le C_T(|t-t'|+|s-r|).
\end{aligned}
\]
Write
\[
\bar\phi_t(s;x)
:=\int\phi(Z_t(s;x),\theta)\,\mu_s(t,d\theta).
\]
The uniform bounds on $D_z\phi$, $D_\theta\phi$,
$D_z^2\phi$, and $D_\theta D_z\phi$ in
Assumption~\ref{ass:trained-lln}~(ii), together with the coupling
characterization of $W_2$, give
\[
\begin{aligned}
|\bar\phi_t(s;x)-\bar\phi_{t'}(r;x)| \le C_\phi
\bigl(
|Z_t(s;x)-Z_{t'}(r;x)|
+W_2(\mu_s(t),\mu_r(t'))
\bigr),
\end{aligned}
\]
and similarly, using \eqref{eq:clt-A},
\[
\begin{aligned}
\|A_t(s;x)-A_{t'}(r;x)\| \le C_\phi
\bigl(
|Z_t(s;x)-Z_{t'}(r;x)|
+W_2(\mu_s(t),\mu_r(t'))
\bigr).
\end{aligned}
\]
Consequently,
\begin{equation}
\begin{aligned}
\sup_{x\in\operatorname{supp}\rho_X}
\bigl(
|\bar\phi_t(s;x)-\bar\phi_{t'}(r;x)| +\|A_t(s;x)-A_{t'}(r;x)\|
\bigr)
\le C_T\delta.
\end{aligned}
\label{eq:sampling-averaged-field-regularity}
\end{equation}

Returning to the definitions of the sampling
profiles \eqref{eq:Psi-Z}--\eqref{eq:Psi-P}, we combine
\eqref{eq:sampling-state-flow-regularity} and
\eqref{eq:sampling-averaged-field-regularity} with the uniform bounds on
$D_z\phi$ and $D_\theta\phi$ in Assumption~\ref{ass:trained-lln}~(ii) to obtain
\begin{equation}
\begin{aligned}
|\Psi_t^Z(s,a;x)-\Psi_{t'}^Z(r,b;x)| \le C_T\delta,
\end{aligned}
\label{eq:sampling-profile-Z-regularity}
\end{equation}
uniformly in $x\in\operatorname{supp}\rho_X$.
Likewise, applying \eqref{eq:sampling-state-flow-regularity} and
\eqref{eq:sampling-averaged-field-regularity} to \eqref{eq:Psi-P},
and using the derivative bounds in Assumption~\ref{ass:trained-lln}~(ii)
and the adjoint bound \eqref{eq:wp-adjoint-bound}, we obtain
\begin{equation}
\begin{aligned}
|\Psi_t^P(s,a;x,y)-\Psi_{t'}^P(r,b;x,y)| \le C_T\delta,
\end{aligned}
\label{eq:sampling-profile-P-regularity}
\end{equation}
uniformly in $(x,y)\in\operatorname{supp}\rho$.

Since $\rho_X$ and $\rho$ are probability
measures, \eqref{eq:sampling-profile-Z-regularity} and
\eqref{eq:sampling-profile-P-regularity} yield the corresponding bounds in
$\mathcal H_Z$ and $\mathcal H_P$.
Combining these bounds using \eqref{eq:Psi} proves (iii).
\end{proof}

\subsection{Proof of Proposition~\ref{prop:sampling-field}}
\label{app:proof-sampling-field}

\begin{proof}
We divide the proof into three steps.

\medskip
\noindent\textbf{Step 1: Hilbert-valued finite-dimensional convergence.}
Fix $(t_1,s_1),\ldots,(t_m,s_m)$ and consider
\[
Y_L:=\bigl(W_L(t_i,s_i)\bigr)_{i=1}^m\in \mathcal E^m.
\]
For $t,t'\in[0,T]$ and $u\in[0,1]$, define the operator
\begin{equation}
K_{t,t'}(u)
:=
\int_{\mathbb{R}^{d_\theta}}
\Psi_t(u,a)\otimes \Psi_{t'}(u,a)\,\mu_u^0(da).
\label{eq:sampling-field-covariance-kernel}
\end{equation}
By Lemma~\ref{lem:sampling-profile-properties}~(i), $K_{t,t'}(u)$ is trace class. Using \eqref{eq:sampling-field-grid} and
Lemma~\ref{lem:sampling-profile-properties}~(ii), the $(i,j)$-block of the covariance operator
$\Sigma_L:=\operatorname{Cov}(Y_L)$ is
\begin{equation}
\Sigma_L^{ij}
=
\frac1L\sum_{\ell=0}^{L-1}
\chi_{\ell,L}(s_i)\chi_{\ell,L}(s_j)
K_{t_i,t_j}(s_\ell).
\label{eq:sampling-field-covariance-block}
\end{equation}
Here independence of $a_{\ell,L}$ and $a_{\ell',L}$ for $\ell\neq\ell'$ follows from
Assumption~\ref{ass:trained-lln-independent-init}.

In view of \eqref{eq:W-covariance} and \eqref{eq:sampling-field-covariance-kernel}, define
\begin{equation}
\Sigma^{ij}
:=
\int_0^{s_i\wedge s_j}K_{t_i,t_j}(u)\,du.
\label{eq:sampling-field-limit-covariance-block}
\end{equation}
For a trace-class operator $S$ on a Hilbert space, we write
$\|S\|_1:=\operatorname{tr}((S^*S)^{1/2})$ for its trace norm, where
$S^*$ denotes the Hilbert-space adjoint.
We show that
\[
\|\Sigma_L-\Sigma\|_1\longrightarrow 0
\qquad\text{on }\mathcal E^m.
\]
First, by Lemma~\ref{lem:sampling-profile-properties}~(i),
\begin{equation}
\sup_{t,t'\in[0,T]}\sup_{u\in[0,1]}
\|K_{t,t'}(u)\|_1
\le C_T.
\label{eq:sampling-field-kernel-trace-bound}
\end{equation}
Moreover,
\begin{equation}
\|K_{t,t'}(u)-K_{t,t'}(v)\|_1
\le C_T|u-v|,
\qquad t,t'\in[0,T],\quad u,v\in[0,1].
\label{eq:sampling-field-kernel-depth-lipschitz}
\end{equation}
Indeed, let
\[
a_u=e_u(\gamma)\sim\mu_u^0,
\qquad
a_v=e_v(\gamma)\sim\mu_v^0.
\]
By \eqref{eq:sampling-field-covariance-kernel},
\begin{align*}
&\|K_{t,t'}(u)-K_{t,t'}(v)\|_1\\
&\quad=
\left\|
\int_{\mathcal X}
\Bigl(
\Psi_t(u,a_u)\otimes\Psi_{t'}(u,a_u)
-
\Psi_t(v,a_v)\otimes\Psi_{t'}(v,a_v)
\Bigr)\,\mu^0(d\gamma)
\right\|_1\\
&\quad\le
\int_{\mathcal X}
\Bigl(
\|\Psi_t(u,a_u)-\Psi_t(v,a_v)\|_{\mathcal E}
\,\|\Psi_{t'}(u,a_u)\|_{\mathcal E}\\
&\hspace{4.9cm}
+
\|\Psi_t(v,a_v)\|_{\mathcal E}
\,\|\Psi_{t'}(u,a_u)-\Psi_{t'}(v,a_v)\|_{\mathcal E}
\Bigr)\,\mu^0(d\gamma)\\
&\quad\le
\int_{\mathcal X} C_T\bigl(|u-v|+|a_u-a_v|\bigr)\,\mu^0(d\gamma)\\
&\quad\le C_T|u-v|,
\end{align*}
where the last two inequalities use Lemma~\ref{lem:sampling-profile-properties}~(i), (iii), and
\eqref{eq:initial-depth-L2-regularity} in Assumption~\ref{ass:trained-lln}~(iii).

Now fix $i,j$, and write
\[
s_{ij}:=s_i\wedge s_j,
\qquad
k:=\lfloor Ls_{ij}\rfloor.
\]
By \eqref{eq:sampling-interpolation-weights}, the product
$\chi_{\ell,L}(s_i)\chi_{\ell,L}(s_j)$ agrees with
$\mathbf{1}_{\{\ell<k\}}$ except possibly at $\ell=k$.
Hence \eqref{eq:sampling-field-covariance-block} and
\eqref{eq:sampling-field-kernel-trace-bound} give
\begin{equation}
\left\|
\Sigma_L^{ij}
-
\frac1L\sum_{\ell=0}^{k-1}K_{t_i,t_j}(s_\ell)
\right\|_1
\le
\frac1L\sup_{u\in[0,1]}\|K_{t_i,t_j}(u)\|_1
\le \frac{C_T}{L}.
\label{eq:sampling-field-covariance-grid-error}
\end{equation}
When $s_{ij}=1$, we have $k=L$ and there is no endpoint contribution.

On the other hand, the full-cell Riemann sum satisfies
\begin{equation}
\begin{aligned}
\frac1L\sum_{\ell=0}^{k-1}K_{t_i,t_j}(s_\ell)
-\int_0^{s_{ij}} K_{t_i,t_j}(u)\,du =
\sum_{\ell=0}^{k-1}
\int_{s_\ell}^{s_{\ell+1}}
\bigl(K_{t_i,t_j}(s_\ell)-K_{t_i,t_j}(u)\bigr)\,du -
\int_{s_k}^{s_{ij}} K_{t_i,t_j}(u)\,du.
\end{aligned}
\label{eq:sampling-field-riemann-decomposition}
\end{equation}
Applying \eqref{eq:sampling-field-kernel-trace-bound} and
\eqref{eq:sampling-field-kernel-depth-lipschitz} to
\eqref{eq:sampling-field-riemann-decomposition}, we obtain
\begin{equation}
\begin{aligned}
\left\|
\frac1L\sum_{\ell=0}^{k-1}K_{t_i,t_j}(s_\ell)
-\int_0^{s_{ij}} K_{t_i,t_j}(u)\,du
\right\|_1
&\le
C_T\sum_{\ell=0}^{k-1}
\int_{s_\ell}^{s_{\ell+1}}(u-s_\ell)\,du
+C_T(s_{ij}-s_k)\\
&\le
\frac{C_T k}{2L^2}+\frac{C_T}{L}
\le \frac{3C_T}{2L},
\end{aligned}
\label{eq:sampling-field-riemann-error}
\end{equation}
where $0\le s_{ij}-s_k<L^{-1}$ and $k\le L$.
Combining \eqref{eq:sampling-field-covariance-grid-error} and
\eqref{eq:sampling-field-riemann-error} with
\eqref{eq:sampling-field-limit-covariance-block} therefore gives
\[
\|\Sigma_L^{ij}-\Sigma^{ij}\|_1
\le \frac{C_T}{L}\longrightarrow 0.
\]
Since $\Sigma_L$ and $\Sigma$ have only $m^2$ blocks,
\begin{equation}
\|\Sigma_L-\Sigma\|_1\longrightarrow 0.
\label{eq:sampling-field-covariance-convergence}
\end{equation}

We may write
\[
Y_L=\sum_{\ell=0}^{L-1}X_{\ell,L},
\qquad
X_{\ell,L}
:=
\frac1{\sqrt L}
\bigl(
\chi_{\ell,L}(s_i)\Psi_{t_i}(s_\ell,a_{\ell,L})
\bigr)_{i=1}^m.
\]
The summands are independent by Assumption~\ref{ass:trained-lln-independent-init}.
Lemma~\ref{lem:sampling-profile-properties}~(i)--(ii) gives centering and square integrability. By
Lemma~\ref{lem:sampling-profile-properties}~(i) and
\eqref{eq:sampling-interpolation-weights}, $0\le\chi_{\ell,L}(s_i)\le1$, so
\begin{equation}
\|X_{\ell,L}\|_{\mathcal E^m}^2
=
\frac1L\sum_{i=1}^m
|\chi_{\ell,L}(s_i)|^2
\|\Psi_{t_i}(s_\ell,a_{\ell,L})\|_{\mathcal E}^2
\le
\frac{mC_T^2}{L}.
\label{eq:sampling-field-summand-bound}
\end{equation}
We now apply the Hilbert-valued triangular-array central limit
theorem \cite[Theorem~6]{kraus2019inferential}.
By \eqref{eq:sampling-field-covariance-convergence}, we have
\[
\|\Sigma_L-\Sigma\|_{\mathrm{op}}\to0,
\qquad
\operatorname{tr}\Sigma_L\to\operatorname{tr}\Sigma.
\]
It therefore remains to verify the Lindeberg condition: for every
$\varepsilon>0$,
\begin{equation}
\sum_{\ell=0}^{L-1}
\mathbb{E}\left[
\|X_{\ell,L}\|_{\mathcal E^m}^2
\mathbf{1}_{\{\|X_{\ell,L}\|_{\mathcal E^m}>
\varepsilon\|\Sigma_L\|_{\mathrm{op}}\}}
\right]
\longrightarrow0.
\label{eq:sampling-field-lindeberg}
\end{equation}

If $\Sigma\neq0$, then
$\|\Sigma_L\|_{\mathrm{op}}\to\|\Sigma\|_{\mathrm{op}}>0$.
Hence, by \eqref{eq:sampling-field-summand-bound}, the sum in
\eqref{eq:sampling-field-lindeberg} vanishes for all sufficiently large $L$.
If $\Sigma=0$, independence and centering give
\[
\sum_{\ell=0}^{L-1}
\mathbb{E}\|X_{\ell,L}\|_{\mathcal E^m}^2
=\operatorname{tr}\Sigma_L\to0,
\]
which again yields \eqref{eq:sampling-field-lindeberg}. Thus the hypotheses of the Hilbert-valued triangular-array central limit theorem are satisfied,
and together with the covariance identification
\eqref{eq:W-covariance}, we obtain
\begin{equation}
Y_L
\Longrightarrow
Y:=\bigl(W(t_i,s_i)\bigr)_{i=1}^m
\qquad\text{in }\mathcal E^m.
\label{eq:sampling-field-finite-dimensional-convergence}
\end{equation}

\medskip
\noindent\textbf{Step 2: Tightness in $C([0,T]\times[0,1];\mathcal E)$.}

\smallskip
\noindent\textbf{Depth increments.}
Fix $t\in[0,T]$ and let $s\ge r$. By \eqref{eq:sampling-field-grid},
\begin{equation}
W_L(t,s)-W_L(t,r)
=
\frac1{\sqrt L}
\sum_{\ell=0}^{L-1}
\bigl(\chi_{\ell,L}(s)-\chi_{\ell,L}(r)\bigr)
\Psi_t(s_\ell,a_{\ell,L}).
\label{eq:sampling-field-depth-increment}
\end{equation}
By \eqref{eq:sampling-interpolation-weights},
\[
\sum_{\ell=0}^{L-1}\chi_{\ell,L}(s)=Ls.
\]
Thus
\[
0\le \chi_{\ell,L}(s)-\chi_{\ell,L}(r)\le1, \qquad \sum_{\ell=0}^{L-1}
\bigl(\chi_{\ell,L}(s)-\chi_{\ell,L}(r)\bigr)
=L(s-r).
\]
Therefore,
\begin{equation}
\sum_{\ell=0}^{L-1}
\bigl(\chi_{\ell,L}(s)-\chi_{\ell,L}(r)\bigr)^2
\le
L|s-r|.
\label{eq:sampling-field-depth-weight-bound}
\end{equation}
By Assumption~\ref{ass:trained-lln-independent-init} and
Lemma~\ref{lem:sampling-profile-properties}~(i)--(ii), the summands in
\eqref{eq:sampling-field-depth-increment} are independent, centered, and uniformly bounded in $\mathcal E$.
Applying the martingale moment inequality in \cite[Theorem~2.6, Eq.~(2.10)]{pinelis1994optimum} with $g(u)=u^p$ and using the fact that Hilbert spaces are $(2,1)$-smooth, we obtain, together with \eqref{eq:sampling-field-depth-weight-bound}, for every $p\geq 2$,
\begin{align}
\mathbb{E}\|W_L(t,s)-W_L(t,r)\|_{\mathcal E}^p
&\le
\frac{C_{T,p}}{L^{p/2}}
\left(
\sum_{\ell=0}^{L-1}
\bigl(\chi_{\ell,L}(s)-\chi_{\ell,L}(r)\bigr)^2
\right)^{p/2}
\notag\\
&\le
\frac{C_{T,p}}{L^{p/2}}
\bigl(L|s-r|\bigr)^{p/2}
\le
C_{T,p}|s-r|^{p/2}.
\label{eq:sampling-field-depth-moment}
\end{align}

\smallskip
\noindent\textbf{Training-time increments.}
Fix $s\in[0,1]$ and let $t,t'\in[0,T]$. By \eqref{eq:sampling-field-grid},
\begin{equation}
W_L(t,s)-W_L(t',s)
=
\frac1{\sqrt L}
\sum_{\ell=0}^{L-1}
\chi_{\ell,L}(s)
\bigl[
\Psi_t(s_\ell,a_{\ell,L})
-
\Psi_{t'}(s_\ell,a_{\ell,L})
\bigr].
\label{eq:sampling-field-time-increment}
\end{equation}
By Lemma~\ref{lem:sampling-profile-properties}~(iii),
\[
\|\Psi_t(s_\ell,a_{\ell,L})-
\Psi_{t'}(s_\ell,a_{\ell,L})\|_{\mathcal E}
\le C_T|t-t'|.
\]
Again, since the summands in \eqref{eq:sampling-field-time-increment} are independent and centered, the same Hilbert-space moment inequality yields, for every $p\ge2$,
\begin{align}
\mathbb{E}\|W_L(t,s)-W_L(t',s)\|_{\mathcal E}^p \le
\frac{C_p C_T^p|t-t'|^p}{L^{p/2}}
\left(
\sum_{\ell=0}^{L-1}\chi_{\ell,L}(s)^2
\right)^{p/2} \le
C_{T,p}|t-t'|^p,
\label{eq:sampling-field-time-moment}
\end{align}
where \eqref{eq:sampling-interpolation-weights} gives $0\le\chi_{\ell,L}(s)\le1$ and
\[
\sum_{\ell=0}^{L-1}\chi_{\ell,L}(s)^2
\le
\sum_{\ell=0}^{L-1}\chi_{\ell,L}(s)
=Ls
\le L.
\]
Combining \eqref{eq:sampling-field-depth-moment} and \eqref{eq:sampling-field-time-moment} by the triangle inequality,
\[
\mathbb{E}
\|W_L(t,s)-W_L(t',r)\|_{\mathcal E}^p
\le
C_{T,p}
\bigl(
|t-t'|^p+|s-r|^{p/2}
\bigr).
\]
Choose $p=8$. Since $[0,T]\times[0,1]$ is bounded,
\begin{equation}
\mathbb{E}
\|W_L(t,s)-W_L(t',r)\|_{\mathcal E}^8
\le
C_T\bigl(|t-t'|+|s-r|\bigr)^4.
\label{eq:sampling-field-joint-moment}
\end{equation}
The domain $[0,T]\times[0,1]$ has covering number of order $\delta^{-2}$ at scale $\delta$. Applying the Kolmogorov--Chentsov theorem \cite[Theorem~1.1, Eq.~(4)]{kraetschmer2023kolmogorov} to \eqref{eq:sampling-field-joint-moment} on a countable dense subset, and using the continuity of $W_L$, we obtain, for every $0<\kappa<1/4$,
\begin{equation}
\sup_{L\ge1}
\mathbb{E}\left[
\sup_{(t,s) \ne (t',r)}
\frac{\|W_L(t,s)-W_L(t',r)\|_{\mathcal E}^8}
{\bigl(|t-t'|+|s-r|\bigr)^{8\kappa}}
\right]
\le
C_{T,\kappa}.
\label{eq:sampling-field-kolmogorov-bound}
\end{equation}
Define
\[
\omega_L(\delta)
:=
\sup_{\substack{t,t'\in[0,T],\ s,r\in[0,1]\\
|t-t'|+|s-r|\le\delta}}
\|W_L(t,s)-W_L(t',r)\|_{\mathcal E}.
\]
By \eqref{eq:sampling-field-kolmogorov-bound},
\[
\mathbb{E}[\omega_L(\delta)^8]
\le
C_{T,\kappa}\delta^{8\kappa}.
\]
By Markov's inequality,
\[
\sup_{L\ge1}
\mathbb{P}\bigl(\omega_L(\delta)>\eta\bigr)
\le
\frac{C_{T,\kappa}\delta^{8\kappa}}{\eta^8}.
\]
Therefore, for every $\eta>0$,
\begin{equation}
\lim_{\delta\to0}
\sup_{L\ge1}
\mathbb{P}\bigl(\omega_L(\delta)>\eta\bigr)
=0.
\label{eq:sampling-field-equicontinuity}
\end{equation}
Taking $m=1$ in \eqref{eq:sampling-field-finite-dimensional-convergence}, for each
$(t,s)\in[0,T]\times[0,1]$ we have
\[
W_L(t,s)\Longrightarrow W(t,s)
\qquad\text{in }\mathcal E.
\]
Since weak convergence in a Polish space implies tightness,
\begin{equation}
\{W_L(t,s)\}_{L\ge1}
\quad\text{is tight in }\mathcal E,
\qquad \text{for all }
(t,s)\in[0,T]\times[0,1].
\label{eq:sampling-field-pointwise-tightness}
\end{equation}
Combining \eqref{eq:sampling-field-equicontinuity} and \eqref{eq:sampling-field-pointwise-tightness},
the standard tightness criterion for continuous processes with values in a separable
Hilbert space \cite[Theorem~A.1]{kraetschmer2023kolmogorov} yields
\begin{equation}
\{W_L\}_{L\ge1}
\quad\text{is tight in }
C([0,T]\times[0,1];\mathcal E).
\label{eq:sampling-field-process-tightness}
\end{equation}

\medskip
\noindent\textbf{Step 3: Identifying the limit.}
We first verify that the Gaussian field $W$ admits a continuous
modification. By the finite-dimensional convergence \eqref{eq:sampling-field-finite-dimensional-convergence}, for any $(t,s),(t',r)\in[0,T]\times[0,1]$,
\[
(W_L(t,s),W_L(t',r))
\Longrightarrow
(W(t,s),W(t',r))
\quad\text{in }\mathcal E^2.
\]
Hence, by the Portmanteau theorem and the eighth-moment
increment bound \eqref{eq:sampling-field-joint-moment},
\[
\begin{aligned}
\mathbb E\|W(t,s)-W(t',r)\|_{\mathcal E}^8 &\le
\liminf_{L\to\infty}
\mathbb E\|W_L(t,s)-W_L(t',r)\|_{\mathcal E}^8\\
&\le
C_T\bigl(|t-t'|+|s-r|\bigr)^4.
\end{aligned}
\]
Since the domain $[0,T] \times [0,1]$ satisfies the covering number condition established in Step 2 and $\mathcal{E}$ is complete, the Kolmogorov--Chentsov theorem \cite[Theorem~1.1]{kraetschmer2023kolmogorov} implies that $W$ admits a continuous modification. We henceforth identify $W$ with this modification.

By \eqref{eq:sampling-field-process-tightness} and Prokhorov's theorem, for any subsequence $\{W_{L_n}\}$ of $\{W_L\}$, there exist a further subsequence $\{W_{L_{n_k}}\}$ and a $C([0,T]\times[0,1];\mathcal E)$-valued random element $\widetilde W$ such that
\begin{equation}
W_{L_{n_k}}
\Longrightarrow
\widetilde W
\qquad\text{in }C([0,T]\times[0,1];\mathcal E).
\label{eq:sampling-field-subsequence-convergence}
\end{equation}
For any $(t_1,s_1),\ldots,(t_m,s_m)$, the evaluation map
\begin{align*}
    \pi_{(t_1,s_1),\ldots,(t_m,s_m)}:
C([0,T]\times[0,1];\mathcal E)& \longrightarrow \mathcal E^m,\\
f& \longmapsto
\bigl(f(t_1,s_1),\ldots,f(t_m,s_m)\bigr)
\end{align*}
is continuous. Applying the continuous mapping theorem to
\eqref{eq:sampling-field-subsequence-convergence}, we obtain
\[
\bigl(W_{L_{n_k}}(t_i,s_i)\bigr)_{i=1}^m
\Longrightarrow
\bigl(\widetilde W(t_i,s_i)\bigr)_{i=1}^m
\qquad\text{in }\mathcal E^m.
\]
By \eqref{eq:sampling-field-finite-dimensional-convergence},
\[
\bigl(W_{L_{n_k}}(t_i,s_i)\bigr)_{i=1}^m
\Longrightarrow
\bigl(W(t_i,s_i)\bigr)_{i=1}^m
\qquad\text{in }\mathcal E^m.
\]
It follows that
\[
\bigl(\widetilde W(t_i,s_i)\bigr)_{i=1}^m
\overset{d}{=}
\bigl(W(t_i,s_i)\bigr)_{i=1}^m.
\]
Therefore $\widetilde W$ and $W$ have the same finite-dimensional distributions. Since probability laws on $C([0,T]\times[0,1];\mathcal E)$ are uniquely determined by their finite-dimensional distributions,
\[
\operatorname{Law}(\widetilde W)
=
\operatorname{Law}(W).
\]
Finally, since every subsequence admits a further subsequence converging weakly to $W$, the entire sequence converges weakly to $W$, i.e.,
\[
W_L\Longrightarrow W
\qquad\text{in }C([0,T]\times[0,1];\mathcal E).
\]
\end{proof}

\subsection{State-operator bounds and depth integrability}
\label{app:proof-linear-state-bounds}

\begin{lemma}[Bounds and depth integrability of the state operators]
\label{lem:linear-state-bounds}
Under Assumption~\ref{ass:trained-lln}, there exists $C_T<\infty$ such that, uniformly
in $(t,s)\in[0,T]\times[0,1]$,
\[
 \begin{gathered}
 \|A_t(s)g\|_{\mathcal H_Z}\le C_T\|g\|_{\mathcal H_Z},\qquad 
 \|A_t(s)^\top h\|_{\mathcal H_P}\le C_T\|h\|_{\mathcal H_P},\\
 \|\bigl(B_t(s)[g]\bigr)^\top P_t(s)\|_{\mathcal H_P}
  \le C_T\|g\|_{\mathcal H_Z}.
 \end{gathered}
\]
Moreover, for every $Q\in\mathcal H_\Theta$ and almost every $s$,
\[
 \|C_t(s)[Q]\|_{\mathcal H_Z}
 +\|\bigl(D_t(s)[Q]\bigr)^\top P_t(s)\|_{\mathcal H_P}
 \le C_T\Bigl(\int_{\mathbb R^{d_\theta}}
  |Q(s,a)|^2\,\mu_s^0(da)\Bigr)^{1/2}.
\]
In particular, the depth-integrated estimates are
\[
 \begin{gathered}
 \int_0^1\|C_t(s)[Q]\|_{\mathcal H_Z}\,ds
 \le C_T\|Q\|_{\mathcal H_\Theta},\qquad 
 \int_0^1\|\bigl(D_t(s)[Q]\bigr)^\top P_t(s)\|_{\mathcal H_P}\,ds
 \le C_T\|Q\|_{\mathcal H_\Theta}.
 \end{gathered}
\]
Thus both terms are Bochner integrable in depth. Their depth integrals
depend only on the $\nu_0$-equivalence class of $Q$, not on the chosen
representative.
\end{lemma}

\begin{proof}
By Assumption~\ref{ass:trained-lln} and the uniform bound on $P_t$ in
Proposition~\ref{prop:continuum-wellposedness}, all the matrix and tensor coefficients appearing
in the definitions of $A_t$, $B_t$, $C_t$ and $D_t$ are uniformly
bounded.
In the matrix-valued $L^2$ estimates below, we use the equivalence of the operator and Frobenius norms, absorbing the resulting dimension-dependent factors into $C_T$.
In particular, for $g\in \mathcal H_Z$ and $h\in \mathcal H_P$,
\[
\begin{gathered}
\|A_t(s)g\|_{\mathcal H_Z}+\|A_t(s)^\top h\|_{\mathcal H_P}
 \le C_T\bigl(\|g\|_{\mathcal H_Z}+\|h\|_{\mathcal H_P}\bigr),\\
\|\bigl(B_t(s)[g]\bigr)^\top P_t(s)\|_{\mathcal H_P}
 \le C_T\|g\|_{\mathcal H_Z}.
\end{gathered}
\]
For $Q\in \mathcal H_\Theta$, let
\[
 m_Q(s):=\left(\int_{\mathbb R^{d_\theta}}
       |Q(s,a)|^2\,\mu_s^0(da)\right)^{1/2},
\]
which is finite for almost every $s$. Since $\mu_s^0$ is a
probability measure, Cauchy--Schwarz yields
\begin{align*}
\|C_t(s)[Q]\|_{\mathcal H_Z}
 &\le C_\phi\int |Q(s,a)|\,\mu_s^0(da)
 \le C_\phi m_Q(s),\\
\|\bigl(D_t(s)[Q]\bigr)^\top P_t(s)\|_{\mathcal H_P}
 &\le C_T\int |Q(s,a)|\,\mu_s^0(da)
 \le C_T m_Q(s).
\end{align*}
Finally, Cauchy--Schwarz in the depth variable gives
\[
 \int_0^1 m_Q(s)\,ds
 \le \left(\int_0^1 m_Q(s)^2\,ds\right)^{1/2}
 =\|Q\|_{\mathcal H_\Theta}.
\]
This proves the depth-integrated estimates. 
The measurability of $s\mapsto\mu_s^0$ follows from the marginal
construction in Assumption~\ref{ass:trained-lln}~(iii).
Together with the regularity of $Z,P,\Phi$ in
Proposition~\ref{prop:continuum-wellposedness} and a jointly measurable
representative of $Q$, this ensures that the depth integrands defined
through~\eqref{eq:linear-fluctuation-CD} are strongly measurable;
thus the stated Bochner integrals are well-defined.
Finally, $C_t(s)$ and $D_t(s)$ are linear in $Q$. If $Q$ and $Q'$ are
two representatives of the same class, then $Q=Q'$ $\nu_0$-a.e., and
applying the depth-integrated estimates to $Q-Q'$ shows that the
integrals of $C_t(s)[Q]$ and $C_t(s)[Q']$, and of
$(D_t(s)[Q])^\top P_t(s)$ and $(D_t(s)[Q'])^\top P_t(s)$, coincide.
\end{proof}

\subsection{Parameter coefficients and fundamental matrix}
\label{app:proof-linear-parameter-bounds}

\begin{lemma}[Parameter coefficients and fundamental matrix]
\label{lem:linear-parameter-bounds}
Under Assumption~\ref{ass:trained-lln}, there exists $C_T<\infty$ such that
\[
 \begin{gathered}
 \|M_t(s,a)\|_{\mathrm{op}}\le C_T,\quad
 |F_t(s,a;g,h)|
 \le C_T\bigl(\|g\|_{\mathcal H_Z}+\|h\|_{\mathcal H_P}\bigr)
 \end{gathered}
\]
for every $(t,s,a)$, $g\in\mathcal H_Z$ and $h\in\mathcal H_P$.
In particular, $\mathcal M_t$ and $\mathcal F_t$ are bounded linear
operators on their respective domains, with norms at most $C_T$.
Let $\mathcal U(t,r;s,a)$ solve
\begin{equation}\label{eq:linear-fluctuation-fundamental}
 \partial_t\mathcal U(t,r;s,a)
 =M_t(s,a)\mathcal U(t,r;s,a),\qquad
 \mathcal U(r,r;s,a)=I_{d_\theta},
 \quad 0\le r\le t\le T.
\end{equation}
Then
\[
 \|\mathcal U(t,r;s,a)\|_{\mathrm{op}}
 \le \exp\bigl(C_T(t-r)\bigr),\qquad 0\le r\le t\le T,
\]
uniformly in $(s,a)$.
\end{lemma}

\begin{proof}
The bounds on $D_\theta^2\phi$, $D_zD_\theta\phi$ and
$D_\theta\phi$ in Assumption~\ref{ass:trained-lln}, together with the uniform
bound on $P_t$ from Proposition~\ref{prop:continuum-wellposedness}, imply
\[
 \|M_t(s,a)\|_{\mathrm{op}}\le C_T
\]
and, by Cauchy--Schwarz with respect to $\rho$,
\[
 |F_t(s,a;g,h)|
 \le C_T\bigl(\|g\|_{\mathcal H_Z}+\|h\|_{\mathcal H_P}\bigr).
\]
Integrating the squared inequalities against
$\nu_0(ds,da)=ds\,\mu_s^0(da)$ shows that
\[
\begin{aligned}
 \|\mathcal M_t[Q]\|_{\mathcal H_\Theta}
 &\le C_T\|Q\|_{\mathcal H_\Theta},\\
 \|\mathcal F_t(\widetilde g,\widetilde h)\|_{\mathcal H_\Theta}
 &\le C_T\bigl(\|\widetilde g\|_{C([0,1];\mathcal H_Z)}
              +\|\widetilde h\|_{C([0,1];\mathcal H_P)}\bigr).
\end{aligned}
\]
Finally, the fundamental matrix equation~\eqref{eq:linear-fluctuation-fundamental} and Gronwall's
inequality yield
\[
 \|\mathcal U(t,r;s,a)\|_{\mathrm{op}}
 \le \exp\!\bigl(C_T(t-r)\bigr),
 \qquad 0\le r\le t\le T,
\]
uniformly in $(s,a)$.
\end{proof}

\subsection{Training-time regularity of the linearized coefficients}
\label{app:proof-linear-coefficient-time}

\begin{lemma}[Training-time regularity of the linearized coefficients]
\label{lem:linear-coefficient-time}
Under Assumption~\ref{ass:clt}, there is $C_T<\infty$
such that, for all $t,t'\in[0,T]$,
\[
 \begin{gathered}
 \sup_s\bigl\|A_t(s)-A_{t'}(s)\bigr\|_{\mathcal L(\mathcal H_Z)}
 \le C_T|t-t'|,\\
 \sup_s\bigl\|A_t(s)^\top-A_{t'}(s)^\top\bigr\|_{\mathcal L(\mathcal H_P)}
 \le C_T|t-t'|,\\
 \sup_s\sup_{\|g\|_{\mathcal H_Z}\le1}
 \bigl\|\bigl(B_t(s)[g]\bigr)^\top P_t(s)
 -\bigl(B_{t'}(s)[g]\bigr)^\top P_{t'}(s)\bigr\|_{\mathcal H_P}
 \le C_T|t-t'|.
 \end{gathered}
\]
For every $s\in[0,1]$ and every bounded measurable label profile
$f:\mathbb R^{d_\theta}\to\mathbb R^{d_\theta}$, we also have the
pointwise-in-depth estimates
\[
 \begin{gathered}
 \|(C_t(s)-C_{t'}(s))[f]\|_{\mathcal H_Z}
 \le C_T|t-t'|\sup_a|f(a)|,\\
 \|\bigl(D_t(s)[f]\bigr)^\top P_t(s)
 -\bigl(D_{t'}(s)[f]\bigr)^\top P_{t'}(s)\|_{\mathcal H_P}
 \le C_T|t-t'|\sup_a|f(a)|.
 \end{gathered}
\]
Here $C_t(s)[f]$ and $D_t(s)[f]$ denote the defining integrals
in \eqref{eq:linear-fluctuation-CD}, with the depth section
$Q(s,\cdot)$ replaced by $f$.
Finally, the parameter coefficients satisfy
\[
 \begin{gathered}
 \sup_{s,a}\|M_t(s,a)-M_{t'}(s,a)\|_{\mathrm{op}}
 \le C_T|t-t'|,\\
 \sup_{s,a}|F_t(s,a;g,h)-F_{t'}(s,a;g,h)|
 \le C_T|t-t'|
   \bigl(\|g\|_{\mathcal H_Z}+\|h\|_{\mathcal H_P}\bigr).
 \end{gathered}
\]
\end{lemma}

\begin{proof}
By the pushforward identity
$\mu_s(t)=(\Phi_t(s,\cdot))_\#\mu_s^0$ from
Proposition~\ref{prop:continuum-wellposedness}, the averaged coefficients can be written as
\begin{equation}\label{eq:linear-coefficient-AB-representations}
\begin{aligned}
 A_t(s;x)
 &=\int D_z\phi\bigl(Z_t(s;x),\Phi_t(s,a)\bigr)
                   \,\mu_s^0(da),\\
 B_t(s;x)
 &=\int D_z^2\phi\bigl(Z_t(s;x),\Phi_t(s,a)\bigr)
                   \,\mu_s^0(da).
\end{aligned}
\end{equation}
Proposition~\ref{prop:continuum-wellposedness} gives, uniformly in $(s,a)$ and in the data
variables,
\[
 |Z_t(s;x)-Z_{t'}(s;x)|
 +|P_t(s;x,y)-P_{t'}(s;x,y)|
 +|\Phi_t(s,a)-\Phi_{t'}(s,a)|
 \le C_T|t-t'|.
\]
Under Assumption~\ref{ass:clt}, every first- or second-order derivative
$D^\alpha\phi$ is globally Lipschitz.
Here $\alpha$ is a multi-index in the joint variables
$(z,\theta)$, and $|\alpha|$ denotes its total order.
Consequently, for
$1\le|\alpha|\le2$,
\begin{equation}\label{eq:linear-coefficient-derivative-time-bound}
 \sup_{\substack{s,a\\x\in\operatorname{supp}\rho_X}}
 \bigl|D^\alpha\phi\bigl(Z_t(s;x),\Phi_t(s,a)\bigr)
       -D^\alpha\phi\bigl(Z_{t'}(s;x),\Phi_{t'}(s,a)\bigr)
 \bigr|
 \le C_T|t-t'|.
\end{equation}
Applying this estimate to the integral representations of
$A_t$ and $B_t$ in~\eqref{eq:linear-coefficient-AB-representations},
and using the uniform bound~\eqref{eq:wp-adjoint-bound} on $P_t$
and the bound on $B_t$ implied by Assumption~\ref{ass:trained-lln}~(ii),
proves the three stated estimates involving $A_t$,
$A_t^\top$, and $(B_t[\cdot])^\top P_t$.

For the operators $C_t$ and $D_t$, the estimate~\eqref{eq:linear-coefficient-derivative-time-bound} and the
definitions~\eqref{eq:linear-fluctuation-CD} give, for every $f\in L^2(\mu_s^0;\mathbb R^{d_\theta})$,
\begin{align*}
 &\|(C_t(s)-C_{t'}(s))[f]\|_{\mathcal H_Z} +\|\bigl(D_t(s)[f]\bigr)^\top P_t(s)
-\bigl(D_{t'}(s)[f]\bigr)^\top P_{t'}(s)\|_{\mathcal H_P}\\
 &\hspace{2cm}\le C_T|t-t'| \left(\int |f(a)|^2\,\mu_s^0(da)\right)^{1/2}.
\end{align*}
Indeed, each difference of coefficients is bounded by
$C_T|t-t'|$, and the difference of the adjoint factors is
controlled by Proposition~\ref{prop:continuum-wellposedness}. For bounded $f$, the last
factor is at most $\sup_a|f(a)|$, giving the pointwise-in-depth
estimates.

Finally, $M_t$ and $F_t$ are defined by \eqref{eq:linear-fluctuation-M}--\eqref{eq:linear-fluctuation-F} in terms of
$P_t$ and derivatives of $\phi$ of order at most two. The
uniform time-Lipschitz bounds~\eqref{eq:wp-state-adjoint-time-lipschitz}
and~\eqref{eq:linear-coefficient-derivative-time-bound}, followed by Cauchy--Schwarz
against $\rho$ for the terms involving $g$ and $h$, give
\begin{align*}
 \sup_{s,a}\|M_t(s,a)-M_{t'}(s,a)\|_{\mathrm{op}}
 &\le C_T|t-t'|,\\
 \sup_{s,a}|F_t(s,a;g,h)-F_{t'}(s,a;g,h)|
 &\le C_T|t-t'|\bigl(\|g\|_{\mathcal H_Z}+\|h\|_{\mathcal H_P}\bigr).
\end{align*}
This completes the proof.
\end{proof}

\subsection{Proof of Proposition~\ref{prop:linear-fluctuation-system}}
\label{app:proof-linear-fluctuation-system}

\begin{proof}
\medskip\noindent\textbf{Step 1: Forward and backward Volterra equations for a fixed parameter profile.}\par
Define $\mathcal B_\Theta$ as the set of functions
\[
 q:[0,T]\times[0,1]\times\mathbb R^{d_\theta}
 \longrightarrow\mathbb R^{d_\theta}
\]
such that
\begin{enumerate}
 \item $q$ is bounded and jointly Borel measurable;
 \item for every $(s,a)$, the map $t\mapsto q_t(s,a)$ is continuous;
 \item $q_0(s,a)=0$.
\end{enumerate}
Define
\[
 \|q\|_{\mathcal B_\Theta}:=\sup_{t,s,a}|q_t(s,a)|.
\]
It is not hard to verify that $(\mathcal B_\Theta,\|\cdot\|_{\mathcal B_\Theta})$
is a Banach space. For notational convenience, write
\[
 \|q_t\|_\infty:=\sup_{s,a}|q_t(s,a)|,
 \qquad t\in[0,T].
\]
Given $q\in\mathcal B_\Theta$ and $t\in[0,T]$, we solve for 
$G_t^q$ and $H_t^q$. The forward variable $G_t^q$ satisfies
\begin{equation}\label{eq:linear-fluctuation-forward-q}
 G_t^q(s)=w_t^Z(s)
 +\int_0^s A_t(r)G_t^q(r)\,dr
 +\int_0^s C_t(r)[q_t] \,dr.
\end{equation}
For each fixed $t\in[0,T]$, this is a linear Volterra equation
in $\mathcal H_Z$. By Lemma~\ref{lem:linear-state-bounds}
and the depth regularity estimates~\eqref{eq:z-depth-lipschitz}
and~\eqref{eq:derived-Dzphi-depth-regularity},
the operator family $r\mapsto A_t(r)$ is uniformly bounded
and continuous. Moreover, since $q\in\mathcal B_\Theta$,
Lemma~\ref{lem:linear-state-bounds} ensures that
$r\mapsto C_t(r)[q_t]$ is Bochner integrable.
Together with the continuity of $w_t^Z$, these properties
guarantee that \eqref{eq:linear-fluctuation-forward-q} admits a unique solution
\begin{equation}\label{eq:linear-fluctuation-forward-depth-continuity}
 G_t^q\in C([0,1];\mathcal H_Z),\qquad \forall t\in[0,T].
\end{equation}
Moreover, by forward Gronwall and Lemma~\ref{lem:linear-state-bounds},
\begin{equation}\label{eq:handlinear-11}
 \|G_t^q\|_{C([0,1];\mathcal H_Z)}
 \le C_T\left(
 \|w_t^Z\|_{C([0,1];\mathcal H_Z)}+\|q_t\|_\infty
 \right),\qquad \forall t\in[0,T].
\end{equation}
The adjoint variable $H_t^q$ satisfies
\begin{equation}\label{eq:linear-fluctuation-adjoint-q}
\begin{aligned}
 H_t^q(s)={}&G_t^q(1)+w_t^P(1)-w_t^P(s)
 +\int_s^1 A_t(r)^\top H_t^q(r)\,dr\\
 &+\int_s^1 \bigl(B_t(r)[G_t^q(r)]\bigr)^\top P_t(r)\,dr
 +\int_s^1 \bigl(D_t(r)[q_t]\bigr)^\top P_t(r)\,dr.
\end{aligned}
\end{equation}
For each fixed $t\in[0,T]$, this is a linear Volterra
equation in $\mathcal H_P$. After transposing, the operator family $r\mapsto A_t(r)^\top$ remains uniformly bounded and continuous. Moreover, since
$G_t^q\in C([0,1];\mathcal H_Z)$ and $q\in\mathcal B_\Theta$,
Lemma~\ref{lem:linear-state-bounds} ensures that
the terms involving $B_t$ and $D_t$ are Bochner integrable.
Together with the continuity of $w_t^P$,
these properties guarantee that \eqref{eq:linear-fluctuation-adjoint-q} admits
a unique solution
\begin{equation}\label{eq:linear-fluctuation-adjoint-depth-continuity}
 H_t^q\in C([0,1];\mathcal H_P),\qquad \forall t\in[0,T].
\end{equation}
Moreover, by backward Gronwall and Lemma~\ref{lem:linear-state-bounds},
\begin{equation}\label{eq:handlinear-12}
 \|H_t^q\|_{C([0,1];\mathcal H_P)}
 \le C_T\left(
 \|w_t^P\|_{C([0,1];\mathcal H_P)}
 +\|q_t\|_\infty
 +\|G_t^q\|_{C([0,1];\mathcal H_Z)}
 \right).
\end{equation}
Combining \eqref{eq:handlinear-11} and \eqref{eq:handlinear-12}, we have
\begin{equation}\label{eq:linear-fluctuation-profile-bound}
 \|G_t^q\|_{C([0,1];\mathcal H_Z)}
 +\|H_t^q\|_{C([0,1];\mathcal H_P)}
 \le C_T\left(
 \|w\|_{C([0,T]\times[0,1];\mathcal E)}+\|q_t\|_\infty
 \right),\quad \forall t \in [0,T].
\end{equation}

\medskip\noindent\textbf{Step 2: Banach fixed point.}\par
Define $\mathcal T:\mathcal B_\Theta\to\mathcal B_\Theta$ by
\[
 (\mathcal T q)_t(s,a)
 :=\int_0^t \mathcal U(t,r;s,a)
 F_r\bigl(s,a;G_r^q(s),H_r^q(s)\bigr)\,dr.
\]
We first verify that $\mathcal T$ maps $\mathcal B_\Theta$ into itself.
For $q\in\mathcal B_\Theta$, the Volterra equations in Step~1
yield uniformly bounded, jointly Borel measurable
solutions $G^q$ and $H^q$, with measurability following
from successive approximation.
By Lemma~\ref{lem:linear-parameter-bounds},
the integrand defining $\mathcal Tq$ is bounded and
jointly measurable. Moreover, the continuity of
$\mathcal U(t,r;s,a)$ in $t$ and dominated convergence
imply that $t\mapsto(\mathcal Tq)_t(s,a)$ is continuous
for every $(s,a)$. Since $(\mathcal Tq)_0=0$,
we conclude that $\mathcal Tq\in\mathcal B_\Theta$.

We want to find a fixed point of $\mathcal T$.
First, we show that
\begin{equation}\label{eq:linear-fluctuation-profile-stability}
 \begin{aligned}
 \|G_t^q-G_t^{\widetilde q}\|_{C([0,1];\mathcal H_Z)} \le C_T\|q_t-\widetilde q_t\|_\infty,\qquad
 \|H_t^q-H_t^{\widetilde q}\|_{C([0,1];\mathcal H_P)}
\le C_T\|q_t-\widetilde q_t\|_\infty.
 \end{aligned}
\end{equation}
Subtracting the two $\mathcal H_Z$-valued Volterra equations,
\begin{align*}
G_t^q(s)-G_t^{\widetilde q}(s)
 = \int_0^s A_t(r)
 \bigl(G_t^q(r)-G_t^{\widetilde q}(r)\bigr) \,dr +\int_0^s C_t(r)[q_t-\widetilde q_t] \,dr.
\end{align*}
By forward Gronwall,
\begin{equation}\label{eq:handlinear-star}
 \|G_t^q-G_t^{\widetilde q}\|_{C([0,1];\mathcal H_Z)}
 \le C_T\|q_t-\widetilde q_t\|_\infty.
\end{equation}
Similarly, subtracting the two $\mathcal H_P$-valued Volterra
 equations and applying backward Gronwall together with
 \eqref{eq:handlinear-star} gives the second inequality in
 \eqref{eq:linear-fluctuation-profile-stability}.

We compute, by the definition of $\mathcal T$ and linearity of $F$,
\begin{align*}
(\mathcal T q)_t(s,a)-(\mathcal T\widetilde q)_t(s,a)=\int_0^t\mathcal U(t,r;s,a)
 F_r\bigl(s,a;G_r^q(s)-G_r^{\widetilde q}(s),
 H_r^q(s)-H_r^{\widetilde q}(s)\bigr)\,dr.
\end{align*}
By Lemma~\ref{lem:linear-parameter-bounds} and
\eqref{eq:linear-fluctuation-profile-stability},
\begin{align*}
 &\left|F_r\bigl(s,a;G_r^q(s)-G_r^{\widetilde q}(s),
 H_r^q(s)-H_r^{\widetilde q}(s)\bigr)\right|\\
 &\quad\le C_T\left(
 \|G_r^q(s)-G_r^{\widetilde q}(s)\|_{\mathcal H_Z}
 +\|H_r^q(s)-H_r^{\widetilde q}(s)\|_{\mathcal H_P}
 \right)
 \le C_T\|q_r-\widetilde q_r\|_\infty.
\end{align*}
Therefore,
\[
 \| (\mathcal T q)_t-(\mathcal T\widetilde q)_t\|_\infty
 \le C_T\int_0^t\|q_r-\widetilde q_r\|_\infty\,dr.
\]
Introduce an exponentially weighted norm:
\[
 \|q\|_\beta:=\sup_{t,s,a}e^{-\beta t}|q_t(s,a)|.
\]
Since
\[
 e^{-\beta T}\|q\|_{\mathcal B_\Theta}\le\|q\|_\beta\le\|q\|_{\mathcal B_\Theta},
\]
the two norms are equivalent, so $(\mathcal B_\Theta,\|\cdot\|_\beta)$ is
also complete. Moreover,
\begin{align*}
 e^{-\beta t}\| (\mathcal T q)_t-(\mathcal T\widetilde q)_t\|_\infty
\le C_T\int_0^t e^{-\beta(t-r)}
 e^{-\beta r}\|q_r-\widetilde q_r\|_\infty\,dr \le \frac{C_T}{\beta}\|q-\widetilde q\|_\beta.
\end{align*}
Therefore,
\[
 \|\mathcal T q-\mathcal T\widetilde q\|_\beta
 \le\frac{C_T}{\beta}\|q-\widetilde q\|_\beta.
\]
Choose $\beta>C_T$; then $\mathcal T$ is a contraction on the complete
space $(\mathcal B_\Theta,\|\cdot\|_\beta)$. By the Banach fixed-point theorem,
there exists a unique $q^w\in\mathcal B_\Theta$ such that
\[
q^w=\mathcal Tq^w.
\]

\medskip\noindent\textbf{Step 3: Uniform bounds and membership in $\mathcal Y$.}\par
The fixed-point equation $q^w=\mathcal Tq^w$ gives
\begin{equation}\label{eq:linear-fluctuation-representative}
 q_t^w(s,a)=\int_0^t\mathcal U(t,r;s,a)
 F_r\bigl(s,a;G_r^{q^w}(s),H_r^{q^w}(s)\bigr)\,dr.
\end{equation}
By Lemma~\ref{lem:linear-parameter-bounds} and Step~1,
\begin{align*}
 |q_t^w(s,a)|
 &\le C_T\int_0^t\left(
 \|G_r^{q^w}(s)\|_{\mathcal H_Z}
 +\|H_r^{q^w}(s)\|_{\mathcal H_P}\right)dr\\
 &\le C_T\int_0^t\bigl(\|w\|_{C([0,T]\times[0,1];\mathcal E)}
 +\|q_r^w\|_\infty\bigr)dr\\
 &\le TC_T\|w\|_{C([0,T]\times[0,1];\mathcal E)}
 +C_T\int_0^t\|q_r^w\|_\infty\,dr.
\end{align*}
By Gronwall,
\begin{equation}\label{eq:linear-fluctuation-q-bound}
 \sup_{t,s,a}|q_t^w(s,a)|
 \le C_T\|w\|_{C([0,T]\times[0,1];\mathcal E)}.
\end{equation}
Substituting this bound into \eqref{eq:linear-fluctuation-profile-bound}
gives, for every $t\in[0,T]$,
\begin{equation}\label{eq:linear-fluctuation-response-bound}
 \|G_t^{q^w}\|_{C([0,1];\mathcal H_Z)}
 +\|H_t^{q^w}\|_{C([0,1];\mathcal H_P)}
 \le C_T\|w\|_{C([0,T]\times[0,1];\mathcal E)}.
\end{equation}

We show that $q^w\in C([0,T];\mathcal H_\Theta)$.
First, since $\nu_0(ds,da)=ds\,\mu_s^0(da)$ is a probability measure,
the uniform bound~\eqref{eq:linear-fluctuation-q-bound} gives,
for every $t\in[0,T]$,
\begin{align*}
 \|q_t^w\|_{\mathcal H_\Theta}^2 =\int_0^1\int_{\mathbb R^{d_\theta}}
 |q_t^w(s,a)|^2\,\mu_s^0(da)\,ds \le C_T\|w\|_{C([0,T]\times[0,1];\mathcal E)}^2<\infty.
\end{align*}
Therefore, $q_t^w\in\mathcal H_\Theta$ for every $t\in[0,T]$.
Next, we show that
\[
 \|q_{t'}^w-q_t^w\|_{\mathcal H_\Theta}\longrightarrow0
 \quad\text{as }t'\to t.
\]
By the fixed-point equation and the composition property of the
fundamental matrix, for every $(s,a)$ and $0\le t\le t'\le T$,
\begin{equation}\label{eq:handlinear-q-time-increment}
\begin{aligned}
 q_{t'}^w(s,a)-q_t^w(s,a)
 ={}&\bigl[\mathcal U(t',t;s,a)-I_{d_\theta}\bigr]q_t^w(s,a)\\
 &+\int_t^{t'}\mathcal U(t',r;s,a)
 F_r\bigl(s,a;G_r^{q^w}(s),H_r^{q^w}(s)\bigr)\,dr.
\end{aligned}
\end{equation}
By the coefficient bounds in Lemma~\ref{lem:linear-parameter-bounds}
and the fundamental matrix equation~\eqref{eq:linear-fluctuation-fundamental},
\[
 \|\mathcal U(t',t;s,a)-I_{d_\theta}\|_{\mathrm{op}}
 \le C_T|t'-t|.
\]
Together with the bounds~\eqref{eq:linear-fluctuation-q-bound}
and~\eqref{eq:linear-fluctuation-response-bound} and the
identity~\eqref{eq:handlinear-q-time-increment}, this gives the
following estimate, which extends to all pairs in $[0,T]$ by
interchanging $t$ and $t'$:
\begin{equation}\label{eq:linear-fluctuation-q-time-lipschitz}
 |q_{t'}^w(s,a)-q_t^w(s,a)|
 \le C_T\|w\|_{C([0,T]\times[0,1];\mathcal E)}|t'-t|.
\end{equation}
Since $\nu_0$ is a probability measure,
\eqref{eq:linear-fluctuation-q-time-lipschitz} gives
\[
 \|q_{t'}^w-q_t^w\|_{\mathcal H_\Theta}
 \le C_T\|w\|_{C([0,T]\times[0,1];\mathcal E)}|t'-t|
 \longrightarrow0\qquad\text{as }t'\to t.
\]
In summary, $q^w\in C([0,T];\mathcal H_\Theta)$.

We show that
\[
G^{q^w}\in C([0,T]\times[0,1];\mathcal H_Z),\qquad H^{q^w}\in C([0,T]\times[0,1];\mathcal H_P).
\]
By \eqref{eq:linear-fluctuation-forward-depth-continuity} and
\eqref{eq:linear-fluctuation-adjoint-depth-continuity}, it suffices to show that
\[
 \begin{aligned}
 \|G_{t'}^{q^w}-G_t^{q^w}\|_{C([0,1];\mathcal H_Z)}&\to0,\\
 \|H_{t'}^{q^w}-H_t^{q^w}\|_{C([0,1];\mathcal H_P)}&\to0,
 \end{aligned}
 \qquad\text{as }t'\to t.
\]
First, we show the continuity of $t\mapsto G_t^{q^w}$ in $C([0,1]; \mathcal{H}_Z)$.
Subtracting \eqref{eq:linear-fluctuation-forward-q} at times $t'$ and $t$,
with $q=q^w$, and using Lemmas~\ref{lem:linear-state-bounds}
and~\ref{lem:linear-coefficient-time}, together with
\eqref{eq:linear-fluctuation-q-bound}--\eqref{eq:linear-fluctuation-q-time-lipschitz}, we obtain
\begin{align*}
 \|G_{t'}^{q^w}(s)-G_t^{q^w}(s)\|_{\mathcal H_Z}
 &\le\|w_{t'}^Z-w_t^Z\|_{C([0,1];\mathcal H_Z)} +C_T\|w\|_{C([0,T]\times[0,1];\mathcal E)}|t'-t|\\
 &\quad+C_T\int_0^s
 \|G_{t'}^{q^w}(r)-G_t^{q^w}(r)\|_{\mathcal H_Z}\,dr.
\end{align*}
By Gronwall and continuity of $t\mapsto w_t^Z$,
\[
 \sup_{s\in[0,1]}
 \|G_{t'}^{q^w}(s)-G_t^{q^w}(s)\|_{\mathcal H_Z}
 \longrightarrow0\qquad\text{as }t'\to t,
\]
that is,
\begin{equation}\label{eq:linear-fluctuation-forward-time-continuity}
 \|G_{t'}^{q^w}-G_t^{q^w}\|_{C([0,1];\mathcal H_Z)}
 \longrightarrow0\qquad\text{as }t'\to t.
\end{equation}
Similarly, subtracting \eqref{eq:linear-fluctuation-adjoint-q}
at times $t'$ and $t$, and applying backward Gronwall
with Lemmas~\ref{lem:linear-state-bounds}
and~\ref{lem:linear-coefficient-time}, together with
\eqref{eq:linear-fluctuation-q-bound}--\eqref{eq:linear-fluctuation-q-time-lipschitz},
we obtain
\[
\begin{aligned}
&\|H_{t'}^{q^w}-H_t^{q^w}\|_{C([0,1];\mathcal H_P)}\\
&\quad\le C_T\Bigl(
\|G_{t'}^{q^w}-G_t^{q^w}\|_{C([0,1];\mathcal H_Z)}
+\|w_{t'}^P-w_t^P\|_{C([0,1];\mathcal H_P)}
+\|w\|_{C([0,T]\times[0,1];\mathcal E)}|t'-t|
\Bigr).
\end{aligned}
\]
By \eqref{eq:linear-fluctuation-forward-time-continuity}
and the continuity of $w^P$, we conclude that
$t\mapsto H_t^{q^w}$ is continuous in
$C([0,1];\mathcal H_P)$.

For each fixed $(s,a)$, the coefficient estimates in
Lemmas~\ref{lem:linear-parameter-bounds} and~\ref{lem:linear-coefficient-time},
together with the continuity of $G^{q^w}$ and $H^{q^w}$, imply that the map
\[
 t\longmapsto F_t\bigl(s,a;G_t^{q^w}(s),H_t^{q^w}(s)\bigr)
\]
is continuous. Differentiating the variation-of-constants
formula~\eqref{eq:linear-fluctuation-representative} using
\eqref{eq:linear-fluctuation-fundamental} yields
\[
 \begin{aligned}
 \partial_t q_t^w(s,a)
=M_t(s,a)q_t^w(s,a)+F_t\bigl(s,a;G_t^{q^w}(s),H_t^{q^w}(s)\bigr).
 \end{aligned}
\]
Since the right-hand side is continuous in $t$, we conclude that
$q_\cdot^w(s,a)\in C^1([0,T];\mathbb R^{d_\theta})$.

Combining the results, we conclude that
\[
(G^{q^w},H^{q^w},Q)\in\mathcal Y,
\qquad Q_t:=[q_t^w]\in\mathcal H_\Theta.
\]
Moreover, $Q$ satisfies \eqref{eq:linear-fluctuation-parameter}.
Indeed, since $q_0^w=0$ by \eqref{eq:linear-fluctuation-representative}, integrating the pointwise identity for
$\partial_tq_t^w(s,a)$ gives, for every $(s,a)$ and $t\in[0,T]$,
\[
 q_t^w(s,a)
 =\int_0^t\Bigl(M_r(s,a)q_r^w(s,a)
 +F_r\bigl(s,a;G_r^{q^w}(s),H_r^{q^w}(s)\bigr)\Bigr)\,dr .
\]
The map $r\mapsto\mathcal M_r[Q_r]+\mathcal F_r(G_r^{q^w},H_r^{q^w})$
is continuous from $[0,T]$ into $\mathcal H_\Theta$: this follows from
the time-Lipschitz bounds on $M_t$ and $F_t$ in
Lemma~\ref{lem:linear-coefficient-time}, the bounds in
Lemma~\ref{lem:linear-parameter-bounds},
\eqref{eq:linear-fluctuation-q-time-lipschitz}, and the continuity of
$G^{q^w}$ and $H^{q^w}$. Hence it is Bochner integrable in
$\mathcal H_\Theta$, and its Bochner integral coincides
$\nu_0$-a.e.\ with the pointwise integral above. This gives
\eqref{eq:linear-fluctuation-parameter} in $\mathcal H_\Theta$.
Hence $(G^{q^w},H^{q^w},Q)$ solves the full system.

\medskip\noindent\textbf{Step 4: Uniqueness and continuity of the solution map.}\par
Suppose
\[
 (G,H,Q),\qquad (\widetilde G,\widetilde H,\widetilde Q)\in\mathcal Y
\]
are two solutions of~\eqref{eq:linear-fluctuation-system}
that correspond to $w$.
Denote
\[
 \delta G:=G-\widetilde G,\qquad
 \delta H:=H-\widetilde H,\qquad
 \delta Q:=Q-\widetilde Q.
\]
Subtracting~\eqref{eq:linear-fluctuation-forward} for the two solutions gives
\[
 \delta G_t(s)=\int_0^s A_t(r)\delta G_t(r)\,dr
 +\int_0^s C_t(r)[\delta Q_t] \,dr.
\]
By Lemma~\ref{lem:linear-state-bounds} and Gronwall,
\begin{equation}\label{eq:handlinear-unique-star}
 \sup_s\|\delta G_t(s)\|_{\mathcal H_Z}
 \le C_T\|\delta Q_t\|_{\mathcal H_\Theta}.
\end{equation}
Similarly, by \eqref{eq:linear-fluctuation-adjoint},
\eqref{eq:handlinear-unique-star}, and
Lemma~\ref{lem:linear-state-bounds},
\begin{equation}\label{eq:handlinear-unique-starstar}
 \sup_s\|\delta H_t(s)\|_{\mathcal H_P}
 \le C_T\|\delta Q_t\|_{\mathcal H_\Theta}.
\end{equation}
Subtracting~\eqref{eq:linear-fluctuation-parameter} for the two solutions gives
\[
 \delta Q_t=\int_0^t
 \bigl(\mathcal M_r[\delta Q_r]
 +\mathcal F_r(\delta G_r,\delta H_r)\bigr)\,dr
 \qquad\text{in }\mathcal H_\Theta.
\]
By Lemma~\ref{lem:linear-parameter-bounds} and
\eqref{eq:handlinear-unique-star}--\eqref{eq:handlinear-unique-starstar},
\[
 \|\delta Q_t\|_{\mathcal H_\Theta}
 \le C_T\int_0^t\|\delta Q_r\|_{\mathcal H_\Theta}\,dr.
\]
By Gronwall,
\[
 \delta Q_t=0\quad\text{in }\mathcal H_\Theta,
 \qquad\forall t\in[0,T].
\]
Substituting this back into \eqref{eq:handlinear-unique-star} and
\eqref{eq:handlinear-unique-starstar}, we obtain
\[
 \delta G_t(s)=\delta H_t(s)=0,\qquad \forall t,s.
\]
Therefore,
\[
 (G,H,Q)=(\widetilde G,\widetilde H,\widetilde Q)
 \qquad\text{in }\mathcal Y.
\]

The linearity of~\eqref{eq:linear-fluctuation-system} and uniqueness
imply that $\mathcal S$ is linear. Moreover, $\mathcal S$ is bounded:
\[
 \|\mathcal S(w)\|_{\mathcal Y}
 \le C_T\|w\|_{C([0,T]\times[0,1];\mathcal E)}
\]
follows from~\eqref{eq:linear-fluctuation-q-bound}
and~\eqref{eq:linear-fluctuation-response-bound}.
\end{proof}

\subsection{Exact finite fluctuation system}
\label{app:finite-fluctuation-system}

We retain full notation for continuous-depth fields and use the following
abbreviations in finite-layer calculations.

\begin{definition}
At a fixed $t\in[0,T]$, write
\[
    Z_{\ell,L}(x):=Z_t(s_\ell;x),\qquad
    P_{\ell,L}(x,y):=P_t(s_\ell;x,y),\qquad
    \widebar\theta_{\ell,L}:=\widebar\theta_{\ell,L}(t)=\Phi_t(s_\ell,a_{\ell,L}),
\]
and
\[
    G_{\ell,L}:=G_L(t,s_\ell),\qquad
    H_{\ell,L}:=H_L(t,s_\ell),\qquad
    Q_{\ell,L}:=Q_{\ell,L}(t).
\]
The symbols $Z_{\ell,L},P_{\ell,L},G_{\ell,L},H_{\ell,L}$ are defined for
$0\le\ell\le L$, whereas $\widebar\theta_{\ell,L},Q_{\ell,L}$ are defined for
$0\le\ell<L$. The forward fields depend on $x$, the adjoint fields on
$(x,y)$, and $\widebar\theta_{\ell,L},Q_{\ell,L}$ are $\mathbb R^{d_\theta}$-valued.
Here $\widebar\theta_{\ell,L}$ is the independent auxiliary characteristic;
the interacting trained parameter is
$\theta_{\ell,L}(t)=\widebar\theta_{\ell,L}+L^{-1/2}Q_{\ell,L}$.
The training-time argument is suppressed in these grid symbols and
restored when needed.

For $0\le\ell<L$, set
\[
    J_{\ell,L}(x) :=D_z\phi(Z_{\ell,L}(x),\widebar\theta_{\ell,L}),
    \qquad
    K_{\ell,L}(x) :=D_\theta\phi(Z_{\ell,L}(x),\widebar\theta_{\ell,L}).
\]
Finally, $\bar\phi_t(s;x)=\int\phi(Z_t(s;x),\theta)\,\mu_s(t,d\theta)$
denotes the averaged forward field introduced in the proof of
Lemma~\ref{lem:sampling-profile-properties}.
\end{definition}

Subtracting the continuum dynamics from the finite forward, adjoint,
and parameter dynamics, and using \eqref{eq:GL}--\eqref{eq:QL}, gives the
following coupled exact finite fluctuation system. For
$\ell=0,\ldots,L-1$,
\begin{equation}
\begin{aligned}
&G_{\ell+1,L}(x)-G_{\ell,L}(x)
\\
&\quad=
\frac{1}{\sqrt L}
\phi\left(
Z_{\ell,L}(x)
+\frac{1}{\sqrt L}G_{\ell,L}(x),
\widebar\theta_{\ell,L}
+\frac{1}{\sqrt L}Q_{\ell,L}
\right) 
-\sqrt L
\int_{s_\ell}^{s_{\ell+1}}
\bar\phi_t(r;x)\,dr .
\end{aligned}
\label{eq:finite-fluctuation-forward}
\end{equation}

Similarly,
\begin{equation}
\begin{aligned}
&H_{\ell,L}(x,y)-H_{\ell+1,L}(x,y)
\\
&\quad=
\frac{1}{\sqrt L}
D_z\phi\left(
Z_{\ell,L}(x)
+\frac{1}{\sqrt L}G_{\ell,L}(x),
\widebar\theta_{\ell,L}
+\frac{1}{\sqrt L}Q_{\ell,L}
\right)^\top
\left(
P_{\ell+1,L}(x,y)
+\frac{1}{\sqrt L}H_{\ell+1,L}(x,y)
\right)
\\
&\qquad
-\sqrt L
\int_{s_\ell}^{s_{\ell+1}}
A_t(r;x)^\top P_t(r;x,y)\,dr .
\end{aligned}
\label{eq:finite-fluctuation-adjoint}
\end{equation}

For the parameter fluctuation,
\begin{equation}
\begin{aligned}
\partial_t Q_{\ell,L}
=
-\sqrt L\,\E_{(x,y)\sim\rho}\Bigg[
&
D_\theta\phi\left(
Z_{\ell,L}(x)
+\frac{1}{\sqrt L}G_{\ell,L}(x),
\widebar\theta_{\ell,L}
+\frac{1}{\sqrt L}Q_{\ell,L}
\right)^\top
\\
&\qquad\times
\left(
P_{\ell+1,L}(x,y)
+\frac{1}{\sqrt L}H_{\ell+1,L}(x,y)
\right)
\\
&-
D_\theta\phi\bigl(
Z_{\ell,L}(x),
\widebar\theta_{\ell,L}
\bigr)^\top
P_{\ell,L}(x,y)
\Bigg].
\end{aligned}
\label{eq:finite-fluctuation-parameter}
\end{equation}

The boundary and initial conditions are
\begin{equation}
G_{0,L}(x)=0, \qquad
H_{L,L}(x,y)=G_{L,L}(x), \qquad
Q_{\ell,L}\big|_{t=0}=0.
\label{eq:finite-fluctuation-boundary}
\end{equation}

We refer to
\eqref{eq:finite-fluctuation-forward}--\eqref{eq:finite-fluctuation-boundary}
as the finite forward--adjoint--parameter fluctuation system.

\subsection{Depth regularity of the linearized state coefficients}
\label{app:proof-linear-coefficient-depth}

\begin{lemma}[Depth regularity of the linearized state coefficients]
\label{lem:linear-coefficient-depth}
Under Assumption~\ref{ass:clt}, there exists $C_T<\infty$ such that,
for every $t\in[0,T]$ and $s,r\in[0,1]$,
\begin{equation}
\begin{gathered}
 \|A_t(s)-A_t(r)\|_{\mathcal L(\mathcal H_Z)}
 \le C_T|s-r|,\\
 \|A_t(s)^\top-A_t(r)^\top\|_{\mathcal L(\mathcal H_P)}
 \le C_T|s-r|,\\
 \|B_t(s)-B_t(r)\|_{
 \mathcal L(\mathcal H_Z,L^2(\rho_X;\mathbb R^{d_z\times d_z}))}
 \le C_T|s-r|.
\end{gathered}
\label{eq:linear-coefficient-depth-bounds}
\end{equation}
These bounds hold pointwise in the data variable: for all $t\in[0,T]$
and $s,r\in[0,1]$,
\begin{equation}
\sup_{x\in\operatorname{supp}\rho_X}
\|A_t(s;x)-A_t(r;x)\|_{\mathrm{op}}
+
\sup_{x\in\operatorname{supp}\rho_X}
\|B_t(s;x)-B_t(r;x)\|_{
\mathcal L(\mathbb R^{d_z},\mathbb R^{d_z\times d_z})}
\le C_T|s-r|.
\label{eq:linear-coefficient-depth-pointwise}
\end{equation}
\end{lemma}

\begin{proof}
By the definition \eqref{eq:clt-A}, it suffices to estimate
$A_t(s;x)-A_t(r;x)$ uniformly in $x\in\operatorname{supp}\rho_X$.
To compare the initial depth marginals, use the coupling
\[
 \pi_{s,r}^0:=(e_s,e_r)_\#\mu^0,
 \qquad
 \int|a-b|^2\,\pi_{s,r}^0(da,db)
 \le C_0|s-r|^2,
\]
where the bound follows from
\eqref{eq:initial-depth-L2-regularity}.
The characteristic representation \eqref{eq:wp-characteristic-flow}
gives
\begin{align*}
 A_t(s;x)-A_t(r;x)
 ={}&\int\Bigl[
 D_z\phi\bigl(Z_t(s;x),\Phi_t(s,a)\bigr)
 -D_z\phi\bigl(Z_t(r;x),\Phi_t(s,a)\bigr)
 \Bigr]\,\mu_s^0(da)
 \\
 &+\int\Bigl[
 D_z\phi\bigl(Z_t(r;x),\Phi_t(s,a)\bigr)
 -D_z\phi\bigl(Z_t(r;x),\Phi_t(r,b)\bigr)
 \Bigr]\,\pi_{s,r}^0(da,db).
\end{align*}
The first integral is bounded by
\[
 C\,|Z_t(s;x)-Z_t(r;x)|\le C_T|s-r|,
\]
using the bound on $D_z^2\phi$ and the depth estimate
\eqref{eq:z-depth-lipschitz} in
Proposition~\ref{prop:continuum-wellposedness}.
For the second integral, the bound on $D_\theta D_z\phi$, together
with \eqref{eq:wp-flow-depth-parameter-lipschitz} in the same
proposition, gives
\begin{align*}
 C\int|\Phi_t(s,a)-\Phi_t(r,b)|\,\pi_{s,r}^0(da,db)
 &\le C_T\left(|s-r|+
 \int|a-b|\,\pi_{s,r}^0(da,db)\right)
 \\
 &\le C_T|s-r|,
\end{align*}
where the last step follows by Cauchy--Schwarz and the coupling
estimate above. Thus
\[
 \sup_{x\in\operatorname{supp}\rho_X}
 \|A_t(s;x)-A_t(r;x)\|_{\mathrm{op}}
 \le C_T|s-r|.
\]
This proves the $A$-part of
\eqref{eq:linear-coefficient-depth-pointwise}, and hence the first
operator bound in \eqref{eq:linear-coefficient-depth-bounds};
transposing proves the second one. Replacing $D_z\phi$ by $D_z^2\phi$ in the same
decomposition and using the bounded third derivatives in
Assumption~\ref{ass:clt} gives
\[
 \sup_{x\in\operatorname{supp}\rho_X}
 \|B_t(s;x)-B_t(r;x)\|_{
 \mathcal L(\mathbb R^{d_z},\mathbb R^{d_z\times d_z})}
 \le C_T|s-r|.
\]
This is the $B$-part of
\eqref{eq:linear-coefficient-depth-pointwise}, and the induced
multiplication operators therefore satisfy the third bound in
\eqref{eq:linear-coefficient-depth-bounds}.
\end{proof}

\subsection{Uniform fourth-moment bounds for the finite fluctuations}
\label{app:proof-finite-fluctuation-fourth-moment}

\begin{lemma}[Uniform fourth-moment bounds for the finite fluctuations]
\label{lem:finite-fluctuation-fourth-moment}

Under Assumptions~\ref{ass:trained-lln-independent-init} and~\ref{ass:clt}, there exists $C_T<\infty$,
independent of $L$, such that
\begin{align}
\sup_{L\geq 1}
\E\Bigg[
\sup_{t\in[0,T]}
\Bigg(
\max_{0\leq k\leq L}
\|G_L(t,s_k)\|_{L^4(\rho_X)}^4 +
\max_{0\leq k\leq L}
\|H_L(t,s_k)\|_{L^4(\rho)}^4 +
\max_{0\leq \ell\leq L-1}
|Q_{\ell,L}(t)|^4
\Bigg)
\Bigg]
\leq C_T.
\label{eq:finite-fluctuation-fourth-moment}
\end{align}
Here the expectation is with respect to the initialization randomness.
\end{lemma}

\begin{proof}
We first establish a fourth-moment bound for the sampling field.
By Assumption~\ref{ass:trained-lln-independent-init} and Lemma~\ref{lem:sampling-profile-properties}(ii), for each fixed $t$ and each fixed data point, the partial sums in
\eqref{eq:sampling-field-grid} consist of independent centered
random variables, which, by
Lemma~\ref{lem:sampling-profile-properties}(i), are uniformly bounded
over depth, initial labels, and the corresponding data supports.
Rosenthal's inequality and Doob's maximal inequality therefore give,
for every fixed $p\geq 4$,
\begin{equation}
\E
\max_{0\leq k\leq L}
|W_L^Z(t,s_k;x)|^p
+
\E
\max_{0\leq k\leq L}
|W_L^P(t,s_k;x,y)|^p
\leq C_{T,p},
\label{eq:sampling-field-fixed-time-moment}
\end{equation}
uniformly in $L$ and in the data variables.
Moreover, by Lemma~\ref{lem:sampling-profile-properties}(ii), (iii),
the increments $\Psi_t-\Psi_{t'}$ are also centered and uniformly
bounded pointwise by $C_T|t-t'|$.
Applying the same inequalities to these increments yields
\[
\begin{aligned}
\E
\max_{0\leq k\leq L}
|W_L^Z(t,s_k;x)-W_L^Z(t',s_k;x)|^p
&\leq C_{T,p}|t-t'|^p,\\
\E
\max_{0\leq k\leq L}
|W_L^P(t,s_k;x,y)-W_L^P(t',s_k;x,y)|^p
&\leq C_{T,p}|t-t'|^p,
\end{aligned}
\]
uniformly in $L$, $x\in\operatorname{supp}\rho_X$, and
$(x,y)\in\operatorname{supp}\rho$, respectively.
For each fixed data point, we regard the sampling field on the depth grid as a process indexed by $t\in[0,T]$ with values in $(\mathbb{R}^{d_z})^{L+1}$, equipped with the maximum norm. Taking $p=8$, the preceding increment estimate and the quantitative
Kolmogorov continuity theorem \cite[Theorem~1.1, Eq.~(4)]{kraetschmer2023kolmogorov}, together with continuity in $t$, imply that, for any
$\gamma\in(0,7/8)$,
\[
\E\left[
\sup_{t\neq t'}
\frac{
\max_{0\leq k\leq L}
|W_L^Z(t,s_k;x)-W_L^Z(t',s_k;x)|^8
}{
|t-t'|^{8\gamma}
}
\right]
\leq C_{T,\gamma},
\]
uniformly in $L$ and $x$. 

The same estimate holds for $W_L^P$, uniformly in $(x,y)$. Together with the fixed-time eighth-moment bound \eqref{eq:sampling-field-fixed-time-moment} with $p=8$, this gives
\[
\E\left[
\sup_{t\in[0,T]}
\max_{0\leq k\leq L}
|W_L^Z(t,s_k;x)|^8
\right]
+
\E\left[
\sup_{t\in[0,T]}
\max_{0\leq k\leq L}
|W_L^P(t,s_k;x,y)|^8
\right]
\leq C_T.
\]
Consequently, by Cauchy--Schwarz,
\[
\E\left[
\sup_{t\in[0,T]}
\max_{0\leq k\leq L}
|W_L^Z(t,s_k;x)|^4
\right]
+
\E\left[
\sup_{t\in[0,T]}
\max_{0\leq k\leq L}
|W_L^P(t,s_k;x,y)|^4
\right]
\leq C_T.
\]
Finally, integrating with respect to the data variables and using
Fubini's theorem yields
\begin{equation}
\sup_{L\geq1}
\E\left[
\sup_{t\in[0,T]}
\max_{0\leq k\leq L}
\left(
\|W_L^Z(t,s_k)\|_{L^4(\rho_X)}^4
+
\|W_L^P(t,s_k)\|_{L^4(\rho)}^4
\right)
\right]
\leq C_T.
\label{eq:sampling-field-fourth-moment}
\end{equation}

We next derive a deterministic stability estimate for the finite
fluctuation system. For fixed $t$, set
\[
g_L(t)
:=
\max_{0\leq k\leq L}
\|G_L(t,s_k)\|_{L^4(\rho_X)},
\]
\[
h_L(t)
:=
\max_{0\leq k\leq L}
\|H_L(t,s_k)\|_{L^4(\rho)},
\qquad
q_L(t)
:=
\max_{0\leq\ell\leq L-1}
|Q_{\ell,L}(t)|,
\]
and
\[
\mathcal W_L(t)
:=
\max_{0\leq k\leq L}
\left(
\|W_L^Z(t,s_k)\|_{L^4(\rho_X)}
+
\|W_L^P(t,s_k)\|_{L^4(\rho)}
\right).
\]

We begin with the forward fluctuation equation
\eqref{eq:finite-fluctuation-forward}. Adding and subtracting
$\phi(Z_{\ell,L},\widebar\theta_{\ell,L})$ and
$\bar\phi_t(s_\ell)$, and summing from $0$ to $k-1$, gives
\begin{equation}
G_{k,L}
=
W_L^Z(t,s_k)
+
\frac1{\sqrt L}
\sum_{\ell<k}
\left[
\phi\left(
Z_{\ell,L}+\frac{G_{\ell,L}}{\sqrt L},
\widebar\theta_{\ell,L}+\frac{Q_{\ell,L}}{\sqrt L}
\right)
-
\phi(Z_{\ell,L},\widebar\theta_{\ell,L})
\right]
+
D_{k,L}^G,
\label{eq:fourth-moment-G-decomposition}
\end{equation}
where
\[
D_{k,L}^G(t;x)
:=
\sqrt{L}\sum_{\ell=0}^{k-1}
\int_{s_\ell}^{s_{\ell+1}}
\bigl(\bar\phi_t(s_\ell;x)-\bar\phi_t(r;x)\bigr)\,dr.
\]
Here we used $G_{0,L}=0$ from
\eqref{eq:finite-fluctuation-boundary}, together with the
sampling-profile and sampling-field definitions
\eqref{eq:Psi-Z} and \eqref{eq:sampling-field-grid}.
By \eqref{eq:derived-phi-depth-regularity} in
Lemma~\ref{lem:depth-regularity}, the state bounds
\eqref{eq:wp-forward-bound}, \eqref{eq:z-depth-lipschitz} in
Proposition~\ref{prop:continuum-wellposedness}, and
Assumption~\ref{ass:trained-lln}~(ii),
the averaged field $\bar\phi_t$ is uniformly Lipschitz
in depth:
\[
\sup_{t\in[0,T]}\sup_{x\in\operatorname{supp}\rho_X}
|\bar\phi_t(s;x)-\bar\phi_t(r;x)|
\le C_T|s-r|.
\]
Consequently, using $s_{\ell+1}-s_\ell=1/L$,
\[
\begin{aligned}
\max_{k\le L}\|D_{k,L}^G\|_{L^4(\rho_X)} \le C_T\sqrt{L}
\sum_{\ell=0}^{L-1}
\int_{s_\ell}^{s_{\ell+1}}(r-s_\ell)\,dr \le \frac{C_T}{\sqrt{L}}.
\end{aligned}
\]
Since $D_z\phi$ and $D_\theta\phi$ are uniformly bounded by
Assumption~\ref{ass:trained-lln}~(ii), the mean value theorem gives
\[
\left|
\phi\left(
Z_{\ell,L}+\frac{G_{\ell,L}}{\sqrt L},
\widebar\theta_{\ell,L}+\frac{Q_{\ell,L}}{\sqrt L}
\right)
-
\phi(Z_{\ell,L},\widebar\theta_{\ell,L})
\right|
\leq
\frac{C}{\sqrt L}
\bigl(|G_{\ell,L}|+|Q_{\ell,L}|\bigr).
\]
Hence, taking $L^4(\rho_X)$ norms in
\eqref{eq:fourth-moment-G-decomposition} and using the definitions
of $\mathcal W_L(t)$ and $q_L(t)$, we obtain
\[
\|G_{k,L}\|_{L^4(\rho_X)}
\leq
\mathcal W_L(t)
+
\frac{C}{L}\sum_{\ell<k}
\|G_{\ell,L}\|_{L^4(\rho_X)}
+
Cq_L(t)
+
\frac{C_T}{\sqrt L}.
\]
Discrete Gronwall therefore gives
\begin{equation}
g_L(t)
\leq
C_T\left(
\mathcal W_L(t)+q_L(t)+L^{-1/2}
\right).
\label{eq:fourth-moment-G-stability}
\end{equation}

We next consider the adjoint fluctuation equation. Set
\[
\widetilde J_{\ell,L}
:=
D_z\phi\left(
Z_{\ell,L}+\frac{G_{\ell,L}}{\sqrt L},
\widebar\theta_{\ell,L}+\frac{Q_{\ell,L}}{\sqrt L}
\right).
\]
Adding and subtracting
$J_{\ell,L}^\top P_{\ell,L}$ and
$A_t(s_\ell)^\top P_{\ell,L}$ in
\eqref{eq:finite-fluctuation-adjoint}, and summing over
$\ell=k,\ldots,L-1$, gives
\begin{equation}
\begin{aligned}
H_{k,L}
={}&
G_{L,L}+W_L^P(t,1)-W_L^P(t,s_k)\\
&+\frac1{\sqrt L}
\sum_{\ell=k}^{L-1}
\left[
\widetilde J_{\ell,L}^\top
\left(P_{\ell+1,L}+\frac{H_{\ell+1,L}}{\sqrt L}\right)
-J_{\ell,L}^\top P_{\ell,L}
\right]
+D_{k,L}^H,
\end{aligned}
\label{eq:fourth-moment-H-decomposition}
\end{equation}
where
\[
D_{k,L}^H(t;x,y)
:=
\sqrt L\sum_{\ell=k}^{L-1}
\int_{s_\ell}^{s_{\ell+1}}
\left(
A_t(s_\ell;x)^\top P_{\ell,L}(x,y)
-
A_t(r;x)^\top P_t(r;x,y)
\right)\,dr.
\]
Here we used $H_{L,L}=G_{L,L}$ from
\eqref{eq:finite-fluctuation-boundary} and the sampling-field
definition \eqref{eq:sampling-field-grid}.
Proposition~\ref{prop:continuum-wellposedness}, specifically
\eqref{eq:p-depth-lipschitz}, and
\eqref{eq:linear-coefficient-depth-pointwise} in
Lemma~\ref{lem:linear-coefficient-depth} give uniform depth Lipschitz
bounds for $P_t$ and $A_t$, respectively, pointwise in the data
variables.
Combining these estimates with the uniform adjoint bound
\eqref{eq:wp-adjoint-bound} and the bound on $A_t$ following from
\eqref{eq:clt-A} and Assumption~\ref{ass:trained-lln}~(ii),
we conclude that the field $A_t(s)^\top P_t(s)$ is uniformly
Lipschitz in depth:
\[
\sup_{t\in[0,T]}\sup_{(x,y)\in\operatorname{supp}\rho}
\left|
A_t(s;x)^\top P_t(s;x,y)
-A_t(r;x)^\top P_t(r;x,y)
\right|
\le C_T|s-r|.
\]
Consequently,
\[
\max_{k\le L}\|D_{k,L}^H\|_{L^4(\rho)}
\le C_T\sqrt L\sum_{\ell=0}^{L-1}
\int_{s_\ell}^{s_{\ell+1}}(r-s_\ell)\,dr
\le \frac{C_T}{\sqrt L}.
\]
Since $D_z\phi$, $D_z^2\phi$, and $D_\theta D_z\phi$ are uniformly
bounded by Assumption~\ref{ass:trained-lln}~(ii), the adjoint bound
\eqref{eq:wp-adjoint-bound} gives
\[
\begin{aligned}
&\left|
\widetilde J_{\ell,L}^\top
\left(P_{\ell+1,L}+\frac{H_{\ell+1,L}}{\sqrt L}\right)
-J_{\ell,L}^\top P_{\ell,L}
\right|\\
&\quad=
\left|
\frac1{\sqrt L}\widetilde J_{\ell,L}^\top H_{\ell+1,L}
+(\widetilde J_{\ell,L}-J_{\ell,L})^\top P_{\ell+1,L}
+J_{\ell,L}^\top(P_{\ell+1,L}-P_{\ell,L})
\right|\\
&\quad\le
\frac{C_T}{\sqrt L}
\left(
|H_{\ell+1,L}|+|G_{\ell,L}|+|Q_{\ell,L}|
\right)
+\frac{C_T}{L},
\end{aligned}
\]
where we also used $|P_{\ell+1,L}-P_{\ell,L}|\le C_T/L$, which follows
from the adjoint depth estimate \eqref{eq:p-depth-lipschitz} in
Proposition~\ref{prop:continuum-wellposedness} and
$s_{\ell+1}-s_\ell=1/L$.
Hence, taking $L^4(\rho)$ norms in
\eqref{eq:fourth-moment-H-decomposition}, we obtain
\[
\|H_{k,L}\|_{L^4(\rho)}
\le
2\mathcal W_L(t)
+\frac{C_T}{L}\sum_{\ell=k}^{L-1}
\|H_{\ell+1,L}\|_{L^4(\rho)}
+C_T\bigl(g_L(t)+q_L(t)\bigr)
+\frac{C_T}{\sqrt L}.
\]
Backward discrete Gronwall therefore gives
\begin{equation}
h_L(t)
\le
C_T\left(
\mathcal W_L(t)
+g_L(t)
+q_L(t)
+L^{-1/2}
\right).
\label{eq:fourth-moment-H-stability}
\end{equation}

Combining
\eqref{eq:fourth-moment-G-stability} and
\eqref{eq:fourth-moment-H-stability}, we obtain
\begin{equation}
g_L(t)+h_L(t)
\leq
C_T\left(
\mathcal W_L(t)+q_L(t)+L^{-1/2}
\right).
\label{eq:fourth-moment-GH-stability}
\end{equation}

Finally, consider the parameter fluctuation equation
\eqref{eq:finite-fluctuation-parameter}. Write
\[
\widetilde K_{\ell,L}
:=
D_\theta\phi\left(
Z_{\ell,L}+\frac{G_{\ell,L}}{\sqrt L},
\widebar\theta_{\ell,L}+\frac{Q_{\ell,L}}{\sqrt L}
\right).
\]
Recalling $K_{\ell,L}=D_\theta\phi(Z_{\ell,L},\widebar\theta_{\ell,L})$,
the exact equation gives
\[
\begin{aligned}
\partial_t Q_{\ell,L}
=-\sqrt L\,\E_\rho\big[ (\widetilde K_{\ell,L}-K_{\ell,L})^\top p_{\ell+1,L} +K_{\ell,L}^\top(p_{\ell+1,L}-P_{\ell,L})
\big].
\end{aligned}
\]
By the uniform bounds on $D_zD_\theta\phi$ and
$D_\theta^2\phi$,
\[
\sqrt L\,\|\widetilde K_{\ell,L}-K_{\ell,L}\|_{\mathrm{op}}
\le C(|G_{\ell,L}|+|Q_{\ell,L}|).
\]
Moreover,
\[
p_{\ell+1,L}-P_{\ell,L}
=
\frac{H_{\ell+1,L}}{\sqrt L}
+(P_{\ell+1,L}-P_{\ell,L}),
\qquad
|P_{\ell+1,L}-P_{\ell,L}|\le \frac{C_T}{L}.
\]
We also use the uniform finite-adjoint bound
\eqref{eq:finite-adjoint-uniform-bound} in
Lemma~\ref{lem:discrete-forward-adjoint-stability}.
Consequently,
\[
|\partial_t Q_{\ell,L}(t)|
\le C_T\left(
|Q_{\ell,L}(t)|
+\|G_L(t,s_\ell)\|_{L^4(\rho_X)}
+\|H_L(t,s_{\ell+1})\|_{L^4(\rho)}
+L^{-1/2}
\right).
\]

Since $Q_{\ell,L}(0)=0$, integrating in training
time and taking the maximum over $\ell$ yields
\[
q_L(t)
\le C_T\int_0^t
\left(
q_L(r)+g_L(r)+h_L(r)+L^{-1/2}
\right)\,dr.
\]
Using the combined forward--adjoint stability estimate
\eqref{eq:fourth-moment-GH-stability},
we obtain
\[
q_L(t)
\le C_T\int_0^t
\left(
q_L(r)+\mathcal W_L(r)+L^{-1/2}
\right)\,dr.
\]
Gronwall's inequality therefore gives
\[
\sup_{t\in[0,T]}q_L(t)
\le C_T\left(
\sup_{t\in[0,T]}\mathcal W_L(t)+L^{-1/2}
\right)
\le C_T\left(
1+\sup_{t\in[0,T]}\mathcal W_L(t)
\right).
\]
Substituting this into the forward--adjoint stability
estimate \eqref{eq:fourth-moment-GH-stability} yields
\[
\sup_{t\in[0,T]}
\bigl(g_L(t)+h_L(t)+q_L(t)\bigr)
\le C_T\left(
1+\sup_{t\in[0,T]}\mathcal W_L(t)
\right).
\]
Finally, taking fourth powers and expectations, and using the
sampling-field fourth-moment bound
\eqref{eq:sampling-field-fourth-moment}, proves
\eqref{eq:finite-fluctuation-fourth-moment}.
\end{proof}

\subsection{Weighted sampling errors}
\label{app:proof-weighted-sampling}

For the linear comparison introduced in
Section~\ref{subsec:trained-functional-clt}, fix a training time
$t\in[0,T]$ and write
\[
    \widehat G_{\ell,L}:=\widehat G_L(t,s_\ell) \in \mathcal{H}_{Z},
    \qquad
    \widehat H_{\ell,L}:=\widehat H_L(t,s_\ell) \in \mathcal{H}_{P},
    \qquad
    \widehat q_{\ell,L}:=\widehat q_L(t,s_\ell,a_{\ell,L}) \in \mathbb{R}^{d_{\theta}}.
\]
Here $\widehat G_{\ell,L},\widehat H_{\ell,L}$ are defined for $0\le\ell\le L$,
and $\widehat q_{\ell,L}$ for $0\le\ell<L$.
The training-time dependence is suppressed in these grid values.

To linearize the adjoint equation, we also introduce the sampled
second-derivative coefficients $\mathsf B_{\ell,L}$ and $\mathsf D_{\ell,L}$,
which correspond to the averaged operators $B_t(s_\ell)$ and
$D_t(s_\ell)$. For $0\le\ell<L$, $g\in\mathcal H_Z$, and
$q\in\mathbb R^{d_\theta}$, set
\[
    (\mathsf B_{\ell,L}[g])(x) := D_z^2\phi(Z_{\ell,L}(x),\widebar\theta_{\ell,L})[g(x)],
    \qquad
    (\mathsf D_{\ell,L}[q])(x) := D_\theta D_z\phi(Z_{\ell,L}(x),\widebar\theta_{\ell,L})[q].
\]

The weighted sampling errors compare the sampled coefficients with their
continuum averages, using the linear comparison fields as weights. For $0\le k\le L$, define
\begin{equation}
\label{eq:weighted-sampling-errors}
\begin{aligned}
    \mathcal V_{k,L}^{G,A}(t) & := \frac{1}{L} \sum_{\ell=0}^{k-1} (J_{\ell,L} - A_t(s_{\ell})) \widehat{G}_{\ell,L}, \\
    \mathcal V_{k,L}^{G,C}(t)
    &:= \frac1L\sum_{\ell=0}^{k-1}\big( K_{\ell,L}\widehat q_{\ell,L} - C_t(s_\ell)[\widehat q_L(t)]\big), \\
    \mathcal V_{k,L}^{H,A}(t)
    &:= \frac1L\sum_{\ell=k}^{L-1} (J_{\ell,L}-A_t(s_{\ell}))^\top\widehat H_{\ell+1,L},\\
    \mathcal V_{k,L}^{H,B}(t)
    &:= \frac1L\sum_{\ell=k}^{L-1} \left( \mathsf B_{\ell,L}[\widehat G_{\ell,L}] - B_t(s_\ell)[\widehat G_{\ell,L}]\right)^\top P_{\ell,L},\\
    \mathcal V_{k,L}^{H,D}(t)
    &:= \frac1L\sum_{\ell=k}^{L-1} \left( \mathsf D_{\ell,L}[\widehat q_{\ell,L}] - D_t(s_\ell)[\widehat q_L(t)]\right)^\top P_{\ell,L}.
\end{aligned}
\end{equation}
The superscripts identify the equation ($G$ for forward, $H$ for
adjoint) and its continuum coefficient: $(G,A)$ and $(G,C)$ are the two
forward contributions, while $(H,A)$, $(H,B)$, and $(H,D)$ are the three
adjoint contributions. The first two errors take values in
$\mathcal H_Z$, and the last three in $\mathcal H_P$.

\begin{lemma}[Uniform vanishing of the weighted sampling errors]
\label{lem:weighted-sampling}
Suppose that Assumptions~\ref{ass:trained-lln-independent-init} and~\ref{ass:clt} hold. Let
\[
\mathfrak A:=\{(G,A),(G,C),(H,A),(H,B),(H,D)\}, \qquad
\mathcal H_\alpha:=
\begin{cases}
\mathcal H_Z,&\alpha=(G,A),(G,C),\\
\mathcal H_P,&\alpha=(H,A),(H,B),(H,D).
\end{cases}
\]
For each $\alpha\in\mathfrak A$, let $\mathcal V_{k,L}^\alpha(t)$ be the corresponding weighted sampling error defined in \eqref{eq:weighted-sampling-errors}.

Then there is a constant $C_T$, independent of $L$, such that
\begin{equation}
\sup_{t\in[0,T]}\max_{0\le k\le L}
\E\bigl\|\mathcal V_{k,L}^\alpha(t)\bigr\|_{\mathcal H_\alpha}^4
\le \frac{C_T}{L^2},
\qquad \alpha\in\mathfrak A.
\label{eq:weighted-sampling-fourth}
\end{equation}
Moreover, for each $\alpha\in\mathfrak A$,
\begin{equation}
\sup_{t\in[0,T]}\max_{0\le k\le L}
\bigl\|\mathcal V_{k,L}^\alpha(t)\bigr\|_{\mathcal H_\alpha}
\xrightarrow{\mathbb P}0.
\label{eq:weighted-sampling-uniform}
\end{equation}
\end{lemma}

\begin{proof}
All expectations below are with respect to the independent initial
labels $a_{0,L},\ldots,a_{L-1,L}$. We use $C_T$ for constants
independent of $L$, of layer indices, and of the initial labels.

\medskip
\noindent
\textbf{Step 1: A common centered-kernel representation.}

For a deterministic solution triple $\Gamma=(g,h,q)$ of \eqref{eq:linear-fluctuation-system}, with $q$ taken as its canonical representative, define the following linear (in $\Gamma$) evaluation maps
(suppressing $x,y$ where unambiguous):
\begin{align*}
\mathfrak T_{\ell,L}^{G,A}(t,a;\Gamma)
&:=D_z\phi\bigl(Z_t(s_\ell),\Phi_t(s_\ell,a)\bigr)g(t, s_\ell),\\
\mathfrak T_{\ell,L}^{G,C}(t,a;\Gamma)
&:=D_\theta\phi\bigl(Z_t(s_\ell),\Phi_t(s_\ell,a)\bigr)q(t,s_\ell,a),\\
\mathfrak T_{\ell,L}^{H,A}(t,a;\Gamma)
&:=D_z\phi\bigl(Z_t(s_\ell),\Phi_t(s_\ell,a)\bigr)^\top h(t,s_{\ell+1}),\\
\mathfrak T_{\ell,L}^{H,B}(t,a;\Gamma)
&:=D_z^2\phi\bigl(Z_t(s_\ell),\Phi_t(s_\ell,a)\bigr)[g(t,s_\ell)]^\top P_t(s_\ell),\\
\mathfrak T_{\ell,L}^{H,D}(t,a;\Gamma)
&:=D_\theta D_z\phi\bigl(Z_t(s_\ell),\Phi_t(s_\ell,a)\bigr)[q(t,s_\ell,a)]^\top P_t(s_\ell).
\end{align*}
Let 
\[
I_{k,L}^\alpha:=
\begin{cases}
\{0,\ldots,k-1\},&\alpha=(G,A),(G,C),\\
\{k,\ldots,L-1\},&\alpha=(H,A),(H,B),(H,D).
\end{cases}
\]
The definitions of the five errors give the single identity
\begin{equation}
\begin{aligned}
\mathcal V_{k,L}^\alpha(t)
=\frac1L\sum_{\ell\in I_{k,L}^\alpha}
\Bigg[\mathfrak T_{\ell,L}^\alpha(t,a_{\ell,L};\widehat\Gamma_L) -\int\mathfrak T_{\ell,L}^\alpha(t,a;\widehat\Gamma_L)\,\mu_{s_\ell}^0(da)\Bigg],
\end{aligned}
\qquad \widehat\Gamma_L:=(\widehat G_L,\widehat H_L,\widehat q_L).
\label{eq:weighted-sampling-common}
\end{equation}

For $0\le j<L$, let $\chi_{j,L}$ be the deterministic piecewise
affine interpolation weight defined in
\eqref{eq:sampling-interpolation-weights}, and for each deterministic
label $b\in\R^{d_\theta}$ set
\[
w_L^{j,b}(t,s):=\chi_{j,L}(s)\Psi_t(s_j,b), \qquad \Gamma_L^{j,b}:=(G_L^{j,b},H_L^{j,b},q_L^{j,b}),
\]
where $G_L^{j,b},H_L^{j,b}$ are the first two components of
$\mathcal S(w_L^{j,b})$, and $q_L^{j,b}$ is the canonical representative
of its parameter component.

The interpolation defining $W_L$, followed by linearity of
$\mathcal S$ and its canonical representative, implies
\begin{equation}
\widehat\Gamma_L
=\frac1{\sqrt L}\sum_{j=0}^{L-1}
\Gamma_L^{j,a_{j,L}}.
\label{eq:weighted-sampling-response-expansion}
\end{equation}

For $\alpha\in\mathfrak A$, introduce the deterministic
$\mathcal H_\alpha$-valued kernel
\begin{equation}
\begin{aligned}
\mathfrak h_{\ell j,L}^\alpha(t,a,b)
:={}&\mathfrak T_{\ell,L}^\alpha(t,a;\Gamma_L^{j,b})-\int\mathfrak T_{\ell,L}^\alpha(t,a';\Gamma_L^{j,b})
\,\mu_{s_\ell}^0(da').
\end{aligned}
\label{eq:weighted-sampling-kernel}
\end{equation}
Substituting \eqref{eq:weighted-sampling-response-expansion} into
\eqref{eq:weighted-sampling-common} gives
\begin{equation}
\mathcal V_{k,L}^\alpha(t)
=\frac1{L^{3/2}}
\sum_{\ell\in I_{k,L}^\alpha}\sum_{j=0}^{L-1}
\mathfrak h_{\ell j,L}^\alpha(t,a_{\ell,L},a_{j,L}).
\label{eq:weighted-sampling-double-sum}
\end{equation}

For fixed $t,\ell,j,b$, the kernel is centered in its first
label by definition:
\begin{equation}
\int \mathfrak h_{\ell j,L}^\alpha(t,a,b)\,\mu_{s_\ell}^0(da)=0.
\label{eq:weighted-sampling-centering-a}
\end{equation}

We next verify centering in the second label. By Lemma~\ref{lem:sampling-profile-properties}(ii),
\[
\int\Psi_t(s_j,b)\,\mu_{s_j}^0(db)=0,
\]
and hence
\[
\int w_L^{j,b}\,\mu_{s_j}^0(db)=0.
\]
By Lemma~\ref{lem:sampling-profile-properties}(i),(iii),
the map $b\mapsto w_L^{j,b}$ is bounded and continuous.
Together with the bounded linearity of the solution map
(Proposition~\ref{prop:linear-fluctuation-system}) and
the pointwise representation \eqref{eq:linear-fluctuation-representative},
this justifies passing the integral through the solution
and evaluation maps. All the resulting integrands are
bounded and measurable, so Fubini's theorem applies.

Consequently,
\[
\int\Gamma_L^{j,b}\,\mu_{s_j}^0(db)=0,
\]
and, by the definition of $\mathfrak h_{\ell j,L}^\alpha$,
\begin{equation}
\int \mathfrak h_{\ell j,L}^\alpha(t,a,b)\,\mu_{s_j}^0(db)=0.
\label{eq:weighted-sampling-centering-b}
\end{equation}

\medskip
\noindent
\textbf{Step 2: Uniform bounds and the fourth moment.}

By Lemma~\ref{lem:sampling-profile-properties}(i) and
$0\le\chi_{j,L}\le1$,
\begin{equation}
\sup_{j,L,b}\|w_L^{j,b}\|_{C([0,T]\times[0,1];\mathcal E)}
\le C_T.
\label{eq:weighted-sampling-forcing-bound}
\end{equation}
Proposition~\ref{prop:linear-fluctuation-system} then gives
\begin{equation}
\begin{aligned}
\sup_{j,L,b}\Bigg\{
&\sup_{t,s}\bigl(
\|G_L^{j,b}(t,s)\|_{\mathcal H_Z}
+\|H_L^{j,b}(t,s)\|_{\mathcal H_P}
\bigr) +\sup_{t,s,a}|q_L^{j,b}(t,s,a)|
\Bigg\}
\le C_T.
\end{aligned}
\label{eq:weighted-sampling-response-bound}
\end{equation}
All derivatives of $\phi$ appearing in the five maps
$\mathfrak T_{\ell,L}^\alpha$ are uniformly bounded, as is $P_t$.
Consequently,
\begin{equation}
\sup_{\alpha,t,L,\ell,j,a,b}
\|\mathfrak h_{\ell j,L}^\alpha(t,a,b)\|_{\mathcal H_\alpha}
\le C_T.
\label{eq:weighted-sampling-kernel-bound}
\end{equation}

Fix $\alpha,t,k$, and abbreviate
\[
\xi_{\ell j,L}:=\mathfrak h_{\ell j,L}^\alpha
(t,a_{\ell,L},a_{j,L}),
\qquad \ell\in I_{k,L}^\alpha.
\]
Expanding the fourth power of the norm in the real Hilbert space
$\mathcal H_\alpha$ gives
\begin{align*}
&\E\left\|\sum_{\ell\in I_{k,L}^\alpha}\sum_{j=0}^{L-1}\xi_{\ell j,L}\right\|_{\mathcal{H}_{\alpha}}^4 =\sum_{(\ell_m,j_m),\,1\le m\le4}
\E\bigl[
\langle \xi_{\ell_1j_1,L},\xi_{\ell_2j_2,L}\rangle_{\mathcal{H}_{\alpha}}
\langle \xi_{\ell_3j_3,L},\xi_{\ell_4j_4,L}\rangle_{\mathcal{H}_{\alpha}}
\bigr],
\end{align*}
where each $\ell_m\in I_{k,L}^\alpha$ and $0\le j_m<L$.

If an index occurs exactly once among the eight slots $\ell_1,j_1,\ldots,\ell_4,j_4$, the corresponding expectation vanishes: condition on all other independent labels and apply \eqref{eq:weighted-sampling-centering-a} or \eqref{eq:weighted-sampling-centering-b} to the unique occurrence.

Therefore any potentially nonzero summand involves at most four distinct indices. There are at most $CL^4$ ordered quadruples of pairs with this property, since there are only finitely many partitions of eight slots into at most four classes.

By \eqref{eq:weighted-sampling-kernel-bound}, every summand is bounded in absolute value by $C_T$. It follows from \eqref{eq:weighted-sampling-double-sum} that 
\[
\E\|\mathcal V_{k,L}^\alpha(t)\|_{\mathcal H_\alpha}^4
\le \frac{C_T L^4}{L^6}=\frac{C_T}{L^2},
\]
uniformly in $t,k,\alpha$. This proves \eqref{eq:weighted-sampling-fourth}.

\medskip
\noindent
\textbf{Step 3: A deterministic training-time-Lipschitz estimate.}

We first prove that for every fixed $j,L,b$,
\begin{equation}
\begin{aligned}
&\sup_s\|G_L^{j,b}(t,s)-G_L^{j,b}(t',s)\|_{\mathcal H_Z} +\sup_s\|H_L^{j,b}(t,s)-H_L^{j,b}(t',s)\|_{\mathcal H_P}\\
&\qquad +\sup_{s,a}|q_L^{j,b}(t,s,a)-q_L^{j,b}(t',s,a)| \le C_T|t-t'|,
\qquad t,t'\in[0,T],
\end{aligned}
\label{eq:weighted-sampling-response-time-lipschitz}
\end{equation}
with $C_T$ independent of $j,L,b$.

By Lemma~\ref{lem:sampling-profile-properties}(iii),
\[
\sup_{s,a}\|\Psi_t(s,a)-\Psi_{t'}(s,a)\|_{\mathcal E}
\le C_T|t-t'|.
\]
Since $0\le\chi_{j,L}\le1$ and $\chi_{j,L}$ is independent of
$t$,
\begin{equation}
\sup_s\|w_L^{j,b}(t,s)-w_L^{j,b}(t',s)\|_{\mathcal E}
\le C_T|t-t'|.
\label{eq:weighted-sampling-forcing-time-lipschitz}
\end{equation}

The pointwise parameter equation in Proposition~\ref{prop:linear-fluctuation-system}, Lemma~\ref{lem:linear-parameter-bounds} and \eqref{eq:weighted-sampling-response-bound} imply
\[
|\partial_t q_L^{j,b}(t,s,a)| \le C_T\bigl(|q_{L}^{j,b}(t,s,a)|+\|G_{L}^{j,b}(t,s)\|_{\mathcal H_Z} +\|H_{L}^{j,b}(t,s)\|_{\mathcal H_P} \bigr)\le C_T.
\]
Integration over $t$ yields
\begin{equation}
\sup_{s,a}|q_{L}^{j,b}(t,s,a)-q_{L}^{j,b}(t',s,a)|\le C_T|t-t'|.
\label{eq:weighted-sampling-q-time-lipschitz}
\end{equation}

Next subtract \eqref{eq:linear-fluctuation-forward} at $t,t'$.
Using Lemmas~\ref{lem:linear-state-bounds} and~\ref{lem:linear-coefficient-time}, \eqref{eq:weighted-sampling-response-bound}, \eqref{eq:weighted-sampling-forcing-time-lipschitz}--\eqref{eq:weighted-sampling-q-time-lipschitz},  we get
\[
\begin{aligned}
\|G_{L}^{j,b}(t,s)-G_{L}^{j,b}(t',s)\|_{\mathcal H_Z} \le C_T|t-t'| +C_T\int_0^s \|G_{L}^{j,b}(t,r)-G_{L}^{j,b}(t',r)\|_{\mathcal H_Z}\,dr.
\end{aligned}
\]
Forward Gronwall gives
\begin{equation}
\sup_s\|G_{L}^{j,b}(t,s)-G_{L}^{j,b}(t',s)\|_{\mathcal H_Z}
\le C_T|t-t'|.
\label{eq:weighted-sampling-G-time-lipschitz}
\end{equation}

Finally, subtract \eqref{eq:linear-fluctuation-adjoint} at $t,t'$. Using  Lemmas~\ref{lem:linear-state-bounds} and~\ref{lem:linear-coefficient-time}, \eqref{eq:weighted-sampling-response-bound}, and \eqref{eq:weighted-sampling-forcing-time-lipschitz}--\eqref{eq:weighted-sampling-G-time-lipschitz},
\[
\begin{aligned}
\|H_{L}^{j,b}(t,s)-H_{L}^{j,b}(t',s)\|_{\mathcal H_P} \le C_T|t-t'| +C_T\int_s^1 \|H_{L}^{j,b}(t,r)-H_{L}^{j,b}(t',r)\|_{\mathcal H_P}\,dr.
\end{aligned}
\]
Backward Gronwall proves the remaining bound in \eqref{eq:weighted-sampling-response-time-lipschitz}.

Assumption~\ref{ass:clt} and Proposition~\ref{prop:continuum-wellposedness},
together with \eqref{eq:weighted-sampling-response-bound} and
\eqref{eq:weighted-sampling-response-time-lipschitz}, yield
\begin{equation}
\sup_{\alpha,\ell,j,a,b}
\|\mathfrak h_{\ell j,L}^\alpha(t,a,b)-\mathfrak h_{\ell j,L}^\alpha(t',a,b)\|_{\mathcal H_\alpha}
\le C_T|t-t'|.
\label{eq:weighted-sampling-kernel-time-lipschitz}
\end{equation}
Taking the difference in \eqref{eq:weighted-sampling-double-sum}
and bounding its at most $L^2$ terms gives the deterministic bound
\begin{equation}
\max_{0\le k\le L}
\|\mathcal V_{k,L}^\alpha(t)-\mathcal V_{k,L}^\alpha(t')\|_{\mathcal H_\alpha}
\le C_T\sqrt L\,|t-t'|.
\label{eq:weighted-sampling-error-time-lipschitz}
\end{equation}

\medskip
\noindent
\textbf{Step 4: Uniformity in training time.}

Choose a grid $0=t_0<t_1<\cdots<t_{N_L}=T$ with mesh size
at most $\delta_L:=L^{-3/4}$ and $N_L\le C_TL^{3/4}$.

By \eqref{eq:weighted-sampling-error-time-lipschitz}, for every
$t\in[0,T]$ there is a grid point $t_m$ with
\[
\begin{aligned}
\max_k\|\mathcal V_{k,L}^\alpha(t)\|_{\mathcal H_\alpha}
&\le
\max_k\|\mathcal V_{k,L}^\alpha(t_m)\|_{\mathcal H_\alpha}
+C_T\sqrt L\,\delta_L\\
&\le
\max_k\|\mathcal V_{k,L}^\alpha(t_m)\|_{\mathcal H_\alpha}
+C_T L^{-1/4}.
\end{aligned}
\]
Taking the supremum over $t \in [0,T]$ gives
\begin{equation}
    \max_{t \in [0,T]}\max_{0 \leq k \leq L}\|\mathcal V_{k,L}^\alpha(t)\|_{\mathcal H_\alpha} \le \max_{0 \leq m \leq N_L}\max_{0 \leq k \leq L}\|\mathcal V_{k,L}^\alpha(t_m)\|_{\mathcal H_\alpha}
+C_T L^{-1/4}. \label{eq:weighted-sampling-uniform-control}
\end{equation}

For every fixed $\varepsilon>0$, the union bound, Markov's inequality,
and \eqref{eq:weighted-sampling-fourth} imply
\begin{align*}
&\mathbb P\left(
\max_{0\le m\le N_L}\max_{0\le k\le L}
\|\mathcal V_{k,L}^\alpha(t_m)\|_{\mathcal H_\alpha}
>\varepsilon\right)\\
&\quad\le \frac1{\varepsilon^4}
\sum_{m=0}^{N_L}\sum_{k=0}^L
\E\|\mathcal V_{k,L}^\alpha(t_m)\|_{\mathcal H_\alpha}^4 \le C_{T,\varepsilon}\frac{L^{3/4}L}{L^2} \le C_{T,\varepsilon}L^{-1/4}
\longrightarrow0.
\end{align*}
Together with \eqref{eq:weighted-sampling-uniform-control}, this proves
\eqref{eq:weighted-sampling-uniform} for every $\alpha\in\mathfrak A$,
completing the proof.
\end{proof}

\subsection{Riemann errors and depth moduli}
\label{app:proof-riemann-errors}

The corresponding Riemann errors measure discrepancies between
discrete depth sums of the averaged coefficients and their continuum
integrals:
\begin{equation}
    \label{eq:riemann-errors}
    \begin{aligned}
        \mathcal R_{k,L}^{G,A}(t)
        &:=
        \frac1L\sum_{\ell=0}^{k-1} A_t(s_{\ell}) \widehat G_{\ell,L} - \int_0^{s_k} A_t(r)\widehat G_L(t,r)\,dr, \\
        \mathcal R_{k,L}^{G,C}(t)
        &:= \frac1L\sum_{\ell=0}^{k-1} C_t(s_\ell)[\widehat q_L(t)] - \int_0^{s_k} C_t(r)[\widehat q_L(t)]\,dr, \\
        \mathcal R_{k,L}^{H,A}(t)
        &:=
        \frac1L\sum_{\ell=k}^{L-1} A_t(s_{\ell})^\top\widehat H_{\ell+1,L} - \int_{s_k}^1
        A_t(r)^\top\widehat H_L(t,r)\,dr, \\
        \mathcal R_{k,L}^{H,B}(t)
        &:=
        \frac1L\sum_{\ell=k}^{L-1}
        \bigl(B_t(s_\ell)[\widehat G_{\ell,L}]\bigr)^\top P_{\ell,L}
        -
        \int_{s_k}^1
        \bigl(B_t(r)[\widehat G_L(t,r)]\bigr)^\top P_t(r)\,dr, \\
        \mathcal R_{k,L}^{H,D}(t)
        &:=
        \frac1L\sum_{\ell=k}^{L-1}
        \bigl(D_t(s_\ell)[\widehat q_L(t)]\bigr)^\top P_{\ell,L}
        -
        \int_{s_k}^1
        \bigl(D_t(r)[\widehat q_L(t)]\bigr)^\top P_t(r)\,dr.
    \end{aligned}
\end{equation}

To pass from grid estimates to continuous depth, we also use the depth
moduli of continuity of the comparison fields, for $\delta\ge0$:
\begin{equation}
    \label{eq:depth-moduli}
    \begin{aligned}
       \omega_{\widehat G_L}(t,\delta) & :=
\sup_{\substack{s,r\in[0,1]\\|s-r|\le\delta}}
\|\widehat G_L(t,s)-\widehat G_L(t,r)\|_{\mathcal H_Z}, \\
\omega_{\widehat H_L}(t,\delta) & :=
\sup_{\substack{s,r\in[0,1]\\|s-r|\le\delta}}
\|\widehat H_L(t,s)-\widehat H_L(t,r)\|_{\mathcal H_P}.
    \end{aligned}
\end{equation}

\begin{lemma}[Uniform bounds for the Riemann errors]
    \label{lem:riemann-errors}
    Let Assumption~\ref{ass:clt} hold. For each $\alpha \in \mathfrak{A}$, let $\mathcal{R}_{k,L}^{\alpha}(t)$ be the corresponding Riemann error defined in \eqref{eq:riemann-errors}, where $\mathfrak{A}$ is the index set in Lemma~\ref{lem:weighted-sampling}.

    Then there exists a constant $C_T$, independent of $L$, such that 
    \begin{equation}
        \sum_{\alpha\in\mathfrak A}
        \sup_{t\in[0,T]}\max_{0\le k\le L}
        \|\mathcal R_{k,L}^\alpha(t)\|_{\mathcal H_\alpha}
        \le\frac{C_T}{\sqrt L}.
        \label{eq:riemann-errors-uniform}
    \end{equation}
    Moreover, for the depth moduli of continuity defined in \eqref{eq:depth-moduli},
    \begin{equation}
        \sup_{t \in [0,T]} \left\{ \omega_{\widehat{G}_L}(t, L^{-1})+ \omega_{\widehat{H}_L}(t, L^{-1}) \right\} \leq \frac{C_T }{\sqrt{L}}.
        \label{eq:riemann-comparison-depth-moduli}
    \end{equation}
\end{lemma}

\begin{proof}
For an arbitrary deterministic forcing $w$ satisfying
\eqref{eq:linear-fluctuation-forcing}, in particular $w(t,0)=0$, write
\[
    (G^w,H^w,Q^w):=\mathcal S(w),
\]
and let $q_t^w(s,a)$ be the canonical representative of $Q_t^w$ given
by \eqref{eq:linear-fluctuation-representative}. We will take $w=W_L$
after establishing estimates for this deterministic forcing. Set
\begin{equation}
\begin{aligned}
    N_w&:=\|w\|_{C([0,T]\times[0,1];\mathcal E)},
    \\
    \omega_w(\delta)&:=
    \sup_{\substack{t\in[0,T],\ s,r\in[0,1]\\|s-r|\le\delta}}
    \|w_t(s)-w_t(r)\|_{\mathcal E},
    \qquad
    \Omega_w(\delta):=\omega_w(\delta)+\delta N_w.
\end{aligned}
\label{eq:riemann-forcing-controls}
\end{equation}
Proposition~\ref{prop:linear-fluctuation-system} gives
\begin{equation}
    \sup_{t,s}\bigl(
    \|G_t^w(s)\|_{\mathcal H_Z}+\|H_t^w(s)\|_{\mathcal H_P}\bigr)
    +\sup_{t,s,a}|q_t^w(s,a)|\le C_TN_w.
\label{eq:riemann-linear-response-bound}
\end{equation}

\medskip
\noindent
\textbf{Step 1: Depth increments of the forward and adjoint responses.}
By \eqref{eq:linear-fluctuation-forward},
\[
    G_t^w(s)=w_t^Z(s)+\int_0^s
    \bigl(A_t(u)G_t^w(u)+C_t(u)[q_t^w]\bigr)\,du.
\]
Thus, for $r\le s$,
\[
    G_t^w(s)-G_t^w(r)
    =w_t^Z(s)-w_t^Z(r)+\int_r^s
    \bigl(A_t(u)G_t^w(u)+C_t(u)[q_t^w]\bigr)\,du.
\]
By \eqref{eq:riemann-linear-response-bound} and
Lemma~\ref{lem:linear-state-bounds},
uniformly in $(t,u)$,
\[
    \|A_t(u)G_t^w(u)\|_{\mathcal H_Z}\le C_TN_w,
    \qquad
    \|C_t(u)[q_t^w]\|_{\mathcal H_Z}\le C_TN_w.
\]
Consequently, for all $t\in[0,T]$ and $s,r\in[0,1]$,
\begin{equation}
    \|G_t^w(s)-G_t^w(r)\|_{\mathcal H_Z}
    \le\omega_w(|s-r|)+C_TN_w|s-r|
    \le C_T\Omega_w(|s-r|).
\label{eq:riemann-G-depth-increment}
\end{equation}
Similarly, \eqref{eq:linear-fluctuation-adjoint} reads
\[
\begin{aligned}
    H_t^w(s)={}&G_t^w(1)+w_t^P(1)-w_t^P(s)
    +\int_s^1 A_t(u)^\top H_t^w(u)\,du
    \\
    &+\int_s^1\bigl(B_t(u)[G_t^w(u)]\bigr)^\top P_t(u)\,du
    +\int_s^1\bigl(D_t(u)[q_t^w]\bigr)^\top P_t(u)\,du.
\end{aligned}
\]
For $s\le r$, subtracting at depths $s,r$ gives
\[
\begin{aligned}
    H_t^w(s)-H_t^w(r)
    ={}&w_t^P(r)-w_t^P(s)
    +\int_s^r A_t(u)^\top H_t^w(u)\,du
    \\
    &+\int_s^r\bigl(B_t(u)[G_t^w(u)]\bigr)^\top P_t(u)\,du
    +\int_s^r\bigl(D_t(u)[q_t^w]\bigr)^\top P_t(u)\,du.
\end{aligned}
\]
By \eqref{eq:riemann-linear-response-bound} and
Lemma~\ref{lem:linear-state-bounds},
\[
\begin{gathered}
    \|A_t(u)^\top H_t^w(u)\|_{\mathcal H_P}\le C_TN_w,
    \qquad
    \|\bigl(B_t(u)[G_t^w(u)]\bigr)^\top P_t(u)\|_{\mathcal H_P}
    \le C_TN_w,
    \\
    \|\bigl(D_t(u)[q_t^w]\bigr)^\top P_t(u)\|_{\mathcal H_P}
    \le C_TN_w.
\end{gathered}
\]
It follows, for every $t,s,r$, that
\begin{equation}
    \|H_t^w(s)-H_t^w(r)\|_{\mathcal H_P}
    \le\omega_w(|s-r|)+C_TN_w|s-r|
    \le C_T\Omega_w(|s-r|).
\label{eq:riemann-H-depth-increment}
\end{equation}

\medskip
\noindent
\textbf{Step 2: Joint depth and label regularity of the parameter response.}
We claim that, for every $s,r\in[0,1]$ and $a,b\in\mathbb R^{d_\theta}$,
\begin{equation}
    \sup_{t\in[0,T]}|q_t^w(s,a)-q_t^w(r,b)|
    \le C_T\bigl(\Omega_w(|s-r|)+N_w|a-b|\bigr).
\label{eq:riemann-q-depth-label}
\end{equation}

First, the parameter coefficients satisfy
\begin{equation}
    \|M_t(s,a)-M_t(r,b)\|_{\mathrm{op}}
    \le C_T\bigl(|s-r|+|a-b|\bigr)
\label{eq:riemann-M-depth-label}
\end{equation}
and
\begin{equation}
\begin{aligned}
    &|F_t(s,a;g,h)-F_t(r,b;g',h')| \le C_T\bigl(
    \|g-g'\|_{\mathcal H_Z}+\|h-h'\|_{\mathcal H_P}\bigr)
    \\
    &\qquad+C_T\bigl(|s-r|+|a-b|\bigr)
    \bigl(\|g'\|_{\mathcal H_Z}+\|h'\|_{\mathcal H_P}\bigr).
\end{aligned}
\label{eq:riemann-F-depth-label}
\end{equation}
These Lipschitz estimates are derived directly from the definitions
\eqref{eq:linear-fluctuation-M} and \eqref{eq:linear-fluctuation-F},
using the bounded second and third derivatives in
Assumption~\ref{ass:clt}, the state, adjoint, and characteristic depth
estimates \eqref{eq:z-depth-lipschitz}, \eqref{eq:p-depth-lipschitz},
and \eqref{eq:wp-flow-depth-parameter-lipschitz} in
Proposition~\ref{prop:continuum-wellposedness}, and, for the term with
$(g-g',h-h')$, the uniform bounds of
Lemma~\ref{lem:linear-parameter-bounds}.

The canonical representative satisfies the pointwise equation in
Proposition~\ref{prop:linear-fluctuation-system}:
\[
\begin{aligned}
    \partial_tq_t^w(s,a)
    &=M_t(s,a)q_t^w(s,a)
    +F_t\bigl(s,a;G_t^w(s),H_t^w(s)\bigr),
    \\
    q_0^w(s,a)&=0.
\end{aligned}
\]
Therefore,
\[
\begin{aligned}
    q_t^w(s,a)-q_t^w(r,b)
    ={}&\int_0^t\bigl(
    M_v(s,a)q_v^w(s,a)-M_v(r,b)q_v^w(r,b)\bigr)\,dv
    \\
    &+\int_0^t\Bigl[
    F_v\bigl(s,a;G_v^w(s),H_v^w(s)\bigr) 
    -F_v\bigl(r,b;G_v^w(r),H_v^w(r)\bigr)\Bigr]\,dv.
\end{aligned}
\]
For the first integrand, \eqref{eq:riemann-M-depth-label},
Lemma~\ref{lem:linear-parameter-bounds}, and
\eqref{eq:riemann-linear-response-bound} give
\[
\begin{aligned}
    &|M_v(s,a)q_v^w(s,a)-M_v(r,b)q_v^w(r,b)|
    \\
    &\quad\le C_T|q_v^w(s,a)-q_v^w(r,b)|
    +C_TN_w\bigl(|s-r|+|a-b|\bigr).
\end{aligned}
\]
For the second integrand, \eqref{eq:riemann-F-depth-label},
\eqref{eq:riemann-linear-response-bound}, and
\eqref{eq:riemann-G-depth-increment}--\eqref{eq:riemann-H-depth-increment}
yield
\[
\begin{aligned}
    &\left|F_v\bigl(s,a;G_v^w(s),H_v^w(s)\bigr)
    -F_v\bigl(r,b;G_v^w(r),H_v^w(r)\bigr)\right|
    \\
    &\quad\le C_T\bigl(
    \|G_v^w(s)-G_v^w(r)\|_{\mathcal H_Z}
    +\|H_v^w(s)-H_v^w(r)\|_{\mathcal H_P}\bigr)
    \\
    &\qquad+C_T\bigl(|s-r|+|a-b|\bigr)
    \bigl(\|G_v^w(r)\|_{\mathcal H_Z}+\|H_v^w(r)\|_{\mathcal H_P}\bigr)
    \\
    &\quad\le C_T\bigl(\Omega_w(|s-r|)+N_w|a-b|\bigr).
\end{aligned}
\]
Combining the two estimates gives
\[
\begin{aligned}
    |q_t^w(s,a)-q_t^w(r,b)|
    \le C_T\int_0^t|q_v^w(s,a)-q_v^w(r,b)|\,dv +C_T\bigl(\Omega_w(|s-r|)+N_w|a-b|\bigr).
\end{aligned}
\]
Gronwall's inequality proves \eqref{eq:riemann-q-depth-label}.

\medskip
\noindent
\textbf{Step 3: Depth increments of the averaged parameter terms.}
We next show that
\begin{equation}
    \|C_t(s)[q_t^w]-C_t(r)[q_t^w]\|_{\mathcal H_Z}
    \le C_T\Omega_w(|s-r|)
\label{eq:riemann-C-depth-increment}
\end{equation}
and
\begin{equation}
    \|D_t(s)[q_t^w]-D_t(r)[q_t^w]\|_{L^2(\rho_X;\mathbb R^{d_z\times d_z})}
    \le C_T\Omega_w(|s-r|).
\label{eq:riemann-D-depth-increment}
\end{equation}
Recall that $\mu_s^0=(e_s)_\#\mu^0$, where
$\mu^0\in\mathcal P(\mathcal X)$ and
$\mathcal X=C([0,1];\mathbb R^{d_\theta})$.
For $\gamma\in\mathcal X$, recall that $\gamma_s=e_s(\gamma)$ and
$\gamma_r=e_r(\gamma)$. The definition
\eqref{eq:linear-fluctuation-CD} gives
\[
\begin{aligned}
    (C_t(s)[q_t^w])(x)
    &=\int_{\mathcal X}
    D_\theta\phi\bigl(Z_t(s;x),\Phi_t(s,\gamma_s)\bigr)
    [q_t^w(s,\gamma_s)]\,\mu^0(d\gamma),
    \\
    (C_t(r)[q_t^w])(x)
    &=\int_{\mathcal X}
    D_\theta\phi\bigl(Z_t(r;x),\Phi_t(r,\gamma_r)\bigr)
    [q_t^w(r,\gamma_r)]\,\mu^0(d\gamma).
\end{aligned}
\]
Subtracting and splitting the integrand into two terms, we obtain
\begin{equation}
\begin{aligned}
    &\bigl(C_t(s)[q_t^w]-C_t(r)[q_t^w]\bigr)(x)
    \\
    &\quad=\int_{\mathcal X}
    D_\theta\phi\bigl(Z_t(s;x),\Phi_t(s,\gamma_s)\bigr)
    [q_t^w(s,\gamma_s)-q_t^w(r,\gamma_r)]\,\mu^0(d\gamma)
    \\
    &\qquad+\int_{\mathcal X}\Bigl[
    D_\theta\phi\bigl(Z_t(s;x),\Phi_t(s,\gamma_s)\bigr) 
    -D_\theta\phi\bigl(Z_t(r;x),\Phi_t(r,\gamma_r)\bigr)\Bigr]
    [q_t^w(r,\gamma_r)]\,\mu^0(d\gamma).
\end{aligned}
\label{eq:riemann-C-integrand-split}
\end{equation}
By the bound on $D_\theta\phi$ and \eqref{eq:riemann-q-depth-label},
the first integrand is bounded in norm by
\[
    C_T\bigl(\Omega_w(|s-r|)+N_w|\gamma_s-\gamma_r|\bigr).
\]
The second integrand is bounded in norm by
\[
    C_TN_w\bigl(|s-r|+|\gamma_s-\gamma_r|\bigr),
\]
using the bounded second derivatives, the state and characteristic
depth estimates \eqref{eq:z-depth-lipschitz} and
\eqref{eq:wp-flow-depth-parameter-lipschitz} in
Proposition~\ref{prop:continuum-wellposedness}, and
\eqref{eq:riemann-linear-response-bound}.
By Assumption~\ref{ass:trained-lln}~(iii), specifically
\eqref{eq:initial-depth-L2-regularity},
\[
    \int_{\mathcal X}|\gamma_s-\gamma_r|\,\mu^0(d\gamma)
    \le\left(\int_{\mathcal X}|\gamma_s-\gamma_r|^2\,\mu^0(d\gamma)\right)^{1/2}
    \le C_0^{1/2}|s-r|.
\]
Integrating the two bounds against $\mu^0$ in
\eqref{eq:riemann-C-integrand-split} proves
\eqref{eq:riemann-C-depth-increment}.
Replacing $D_\theta\phi$ by $D_\theta D_z\phi$ in the same argument,
and using the bounded third derivatives in Assumption~\ref{ass:clt},
proves \eqref{eq:riemann-D-depth-increment}.

\medskip
\noindent
\textbf{Step 4: Depth increments of the integrands and Riemann-error bounds.}
For $|s-r|\le L^{-1}$, the preceding estimates imply
\begin{subequations}\label{eq:riemann-integrand-increments}
\begin{gather}
 \|A_t(s)G_t^w(s)-A_t(r)G_t^w(r)\|_{\mathcal H_Z}
 \le C_T\Omega_w(L^{-1}),
 \label{eq:riemann-integrand-GA}\\
 \|C_t(s)[q_t^w]-C_t(r)[q_t^w]\|_{\mathcal H_Z}
 \le C_T\Omega_w(L^{-1}),
 \label{eq:riemann-integrand-GC}\\
 \|A_t(s)^\top H_t^w(s)-A_t(r)^\top H_t^w(r)\|_{\mathcal H_P}
 \le C_T\Omega_w(L^{-1}),
 \label{eq:riemann-integrand-HA}\\
 \|\bigl(B_t(s)[G_t^w(s)]\bigr)^\top P_t(s)
 -\bigl(B_t(r)[G_t^w(r)]\bigr)^\top P_t(r)\|_{\mathcal H_P}
 \le C_T\Omega_w(L^{-1}),
 \label{eq:riemann-integrand-HB}\\
 \|\bigl(D_t(s)[q_t^w]\bigr)^\top P_t(s)
 -\bigl(D_t(r)[q_t^w]\bigr)^\top P_t(r)\|_{\mathcal H_P}
 \le C_T\Omega_w(L^{-1}).
 \label{eq:riemann-integrand-HD}
\end{gather}
\end{subequations}
Indeed, the bounds \eqref{eq:riemann-integrand-GA} and
\eqref{eq:riemann-integrand-HA} follow from
Lemmas~\ref{lem:linear-coefficient-depth} and~\ref{lem:linear-state-bounds},
together with \eqref{eq:riemann-linear-response-bound},
\eqref{eq:riemann-G-depth-increment}, and
\eqref{eq:riemann-H-depth-increment}.
For \eqref{eq:riemann-integrand-HB}, use also the uniform bound
\eqref{eq:wp-adjoint-bound} on $P_t$ and its depth regularity
\eqref{eq:p-depth-lipschitz} in
Proposition~\ref{prop:continuum-wellposedness}.
The estimates \eqref{eq:riemann-integrand-GC} and
\eqref{eq:riemann-integrand-HD} follow from
\eqref{eq:riemann-C-depth-increment} and
\eqref{eq:riemann-D-depth-increment}, respectively, using the same
uniform and depth-regularity bounds on $P_t$ for the latter.

Now take $w=W_L$, so that
$G_t^{W_L}(s)=\widehat G_L(t,s)$,
$H_t^{W_L}(s)=\widehat H_L(t,s)$, and
$q_t^{W_L}(s,a)=\widehat q_L(t,s,a)$.
By the definition \eqref{eq:riemann-errors},
\[
 \mathcal R_{k,L}^{G,A}(t)
 =\sum_{\ell=0}^{k-1}\int_{s_\ell}^{s_{\ell+1}}
 \bigl(A_t(s_\ell)\widehat G_L(t,s_\ell)
 -A_t(u)\widehat G_L(t,u)\bigr)\,du.
\]
For $u\in[s_\ell,s_{\ell+1}]$, we have $|u-s_\ell|\le L^{-1}$.
Thus \eqref{eq:riemann-integrand-GA} gives
\begin{align*}
 \|\mathcal R_{k,L}^{G,A}(t)\|_{\mathcal H_Z}
\le\sum_{\ell=0}^{k-1}\int_{s_\ell}^{s_{\ell+1}}
 C_T\Omega_{W_L}(L^{-1})\,du =C_Ts_k\Omega_{W_L}(L^{-1})
 \le C_T\Omega_{W_L}(L^{-1}).
\end{align*}
The same argument, using
\eqref{eq:riemann-integrand-GC},
\eqref{eq:riemann-integrand-HB}, and
\eqref{eq:riemann-integrand-HD}, yields
\[
 \|\mathcal R_{k,L}^\alpha(t)\|_{\mathcal H_\alpha}
 \le C_T\Omega_{W_L}(L^{-1}),
 \qquad
 \alpha=(G,C),(H,B),(H,D).
\]
For $(H,A)$, the use of the right endpoint for the adjoint requires
the following decomposition:
\begin{align*}
 \mathcal R_{k,L}^{H,A}(t)
 ={}&\sum_{\ell=k}^{L-1}\int_{s_\ell}^{s_{\ell+1}}
 \bigl(A_t(s_\ell)^\top\widehat H_L(t,s_{\ell+1})
 -A_t(u)^\top\widehat H_L(t,u)\bigr)\,du\\
 ={}&\sum_{\ell=k}^{L-1}\int_{s_\ell}^{s_{\ell+1}}
 A_t(s_\ell)^\top
 \bigl(\widehat H_L(t,s_{\ell+1})-\widehat H_L(t,s_\ell)\bigr)\,du\\
 &+\sum_{\ell=k}^{L-1}\int_{s_\ell}^{s_{\ell+1}}
 \bigl(A_t(s_\ell)^\top\widehat H_L(t,s_\ell)
 -A_t(u)^\top\widehat H_L(t,u)\bigr)\,du.
\end{align*}
The first integrand is bounded in $\mathcal H_P$ by
$C_T\Omega_{W_L}(L^{-1})$, by
Lemma~\ref{lem:linear-state-bounds} and
\eqref{eq:riemann-H-depth-increment}.
The second is bounded by the same quantity by
\eqref{eq:riemann-integrand-HA}.
Hence
\[
 \|\mathcal R_{k,L}^{H,A}(t)\|_{\mathcal H_P}
 \le C_T\Omega_{W_L}(L^{-1}).
\]
Combining these five estimates, we obtain
\begin{equation}\label{eq:riemann-errors-modulus-bound}
 \sum_{\alpha\in\mathfrak A}
 \sup_{t\in[0,T]}\max_{0\le k\le L}
 \|\mathcal R_{k,L}^\alpha(t)\|_{\mathcal H_\alpha}
 \le C_T\Omega_{W_L}(L^{-1}).
\end{equation}

\medskip
\noindent
\textbf{Step 5: Sampling-field bounds and the rate $L^{-1/2}$.}
By \eqref{eq:sampling-field-grid},
\[
 W_L(t,s_{\ell+1})-W_L(t,s_\ell)
 =\frac1{\sqrt L}\Psi_t(s_\ell,a_{\ell,L}).
\]
Since $W_L(t,0)=0$, Lemma~\ref{lem:sampling-profile-properties}(i)
and telescoping give
\[
 \|W_L(t,s_k)\|_{\mathcal E}
 \le\sum_{\ell=0}^{k-1}
 \|W_L(t,s_{\ell+1})-W_L(t,s_\ell)\|_{\mathcal E}
 \le\frac{C_Tk}{\sqrt L}\le C_T\sqrt L.
\]
Because $W_L(t,\cdot)$ is affine on every grid interval,
\[
 N_{W_L}
 =\|W_L\|_{C([0,T]\times[0,1];\mathcal E)}
 \le C_T\sqrt L.
\]
Moreover, the norm of its slope on each such interval is at most
\[
 \frac{C_T/\sqrt L}{1/L}=C_T\sqrt L.
\]
Consequently, $W_L(t,\cdot)$ is $C_T\sqrt L$-Lipschitz on $[0,1]$,
uniformly in $t$, and hence
\[
 \omega_{W_L}(\delta)\le C_T\sqrt L\,\delta.
\]
Together with the bound on $N_{W_L}$, this yields
\begin{equation}\label{eq:riemann-sampling-forcing-modulus}
 \Omega_{W_L}(L^{-1})
 =\omega_{W_L}(L^{-1})+\frac{N_{W_L}}L
 \le\frac{C_T\sqrt L}{L}+\frac{C_T\sqrt L}{L}
 \le\frac{C_T}{\sqrt L}.
\end{equation}
Substituting \eqref{eq:riemann-sampling-forcing-modulus} into
\eqref{eq:riemann-errors-modulus-bound} proves
\eqref{eq:riemann-errors-uniform}.
Finally, \eqref{eq:riemann-H-depth-increment} and
\eqref{eq:depth-moduli} give
\[
 \sup_{t\in[0,T]}\omega_{\widehat H_L}(t,L^{-1})
 \le C_T\Omega_{W_L}(L^{-1})\le\frac{C_T}{\sqrt L}.
\]
Similarly, \eqref{eq:riemann-G-depth-increment} gives
\[
 \sup_{t\in[0,T]}\omega_{\widehat G_L}(t,L^{-1})
 \le C_T\Omega_{W_L}(L^{-1})\le\frac{C_T}{\sqrt L}.
\]
This proves the modulus-of-continuity estimate and completes the proof.
\end{proof}

\subsection{Proof of Lemma~\ref{lem:trained-linearization}}
\label{app:proof-trained-linearization}

\begin{proof}
    For $t\in[0,T]$, define the errors by
    \begin{equation}
    \begin{aligned}
        e_{\ell,L}^G(t)&:=G_{\ell,L}(t)-\widehat G_{\ell,L}(t),\qquad
        e_{\ell,L}^H(t):=H_{\ell,L}(t)-\widehat H_{\ell,L}(t),
        \\
        e_{\ell,L}^Q(t)&:=Q_{\ell,L}(t)-\widehat q_{\ell,L}(t).
    \end{aligned}
        \label{eq:linearization-errors}
    \end{equation}
    In Steps~1--2, we fix $t\in[0,T]$ and suppress it in all
    time-dependent quantities, including time subscripts; for example,
    $A(r)=A_t(r)$ and $\widehat G_L(s)=\widehat G_L(t,s)$.
    All integrals in these two steps are over depth, and all estimates
    are uniform in $t$. From Step~3 onward, we display the training time
    throughout each step, using $(t)$, or $(r)$ under training-time
    integrals, for the finite-layer quantities and retaining the
    time subscripts on continuum coefficients such as $M_t$ and $F_t$.

    \medskip
    \noindent
    \textbf{Step 1: The forward fluctuation.}
    By the exact finite forward fluctuation equation,
    \begin{align}
        G_{\ell+1,L}-G_{\ell,L}
        &=
        \frac1{\sqrt L}
        \Psi^Z(s_\ell,a_{\ell,L}) 
        +\frac1{\sqrt L}
        \left[
        \phi\left(
        Z_{\ell,L}+\frac{G_{\ell,L}}{\sqrt L},
        \widebar\theta_{\ell,L}+\frac{Q_{\ell,L}}{\sqrt L}
        \right)
        -\phi(Z_{\ell,L},\widebar\theta_{\ell,L})
        \right]
        +d_{\ell,L}^G,
        \label{eq:linearization-G-start}
    \end{align}
    where
    \[
        d_{\ell,L}^G
        :=
        \sqrt L
        \int_{s_\ell}^{s_{\ell+1}}
        \bigl(
        \bar\phi(s_\ell)-\bar\phi(r)
        \bigr)\,dr.
    \]
    A first-order Taylor expansion gives
    \[
        \phi\left(
        Z_{\ell,L}+\frac{G_{\ell,L}}{\sqrt L},
        \widebar\theta_{\ell,L}+\frac{Q_{\ell,L}}{\sqrt L}
        \right)
        -
        \phi(Z_{\ell,L},\widebar\theta_{\ell,L})
        =
        \frac1{\sqrt L}J_{\ell,L} G_{\ell,L}
        +
        \frac1{\sqrt L}K_{\ell,L} Q_{\ell,L}
        +
        \widetilde R_{\ell,L}^G.
    \]
    Hence
    \begin{equation}
        G_{\ell+1,L}-G_{\ell,L}
        =
        \frac1{\sqrt L}\Psi^Z(s_\ell,a_{\ell,L})
        +
        \frac1L J_{\ell,L} G_{\ell,L}
        +
        \frac1L K_{\ell,L} Q_{\ell,L}
        +
        r_{\ell,L}^{G}
        +
        d_{\ell,L}^G,
        \label{eq:linearization-G-increment}
    \end{equation}
    where
    \[
        r_{\ell,L}^{G}:=\frac1{\sqrt L}\widetilde R_{\ell,L}^G.
    \]
    Assumption~\ref{ass:clt} bounds the Taylor remainder, and the
    depth-Lipschitz bound on $\bar\phi_t$ obtained in the proof of
    Lemma~\ref{lem:finite-fluctuation-fourth-moment} (from
    \eqref{eq:derived-phi-depth-regularity} and
    \eqref{eq:z-depth-lipschitz}) bounds $d_{\ell,L}^G$:
    \begin{equation}
        |r_{\ell,L}^{G}|
        \leq
        \frac{C}{L^{3/2}}
        \bigl(
        |G_{\ell,L}|^2+|Q_{\ell,L}|^2
        \bigr),
        \qquad
        \|d_{\ell,L}^G\|_{\mathcal H_Z}
        \leq
        \frac{C_T}{L^{3/2}}.
        \label{eq:linearization-G-remainder}
    \end{equation}

    Since $G_{0,L}=0$, summing
    \eqref{eq:linearization-G-increment} from $\ell=0$ to $k-1$ gives
    \begin{equation}
        G_{k,L}
        =
        W_L^Z(s_k)
        +
        \frac1L\sum_{\ell<k}J_{\ell,L} G_{\ell,L}
        +
        \frac1L\sum_{\ell<k}K_{\ell,L} Q_{\ell,L}
        +
        R_{k,L}^{G}
        +
        D_{k,L}^{G},
        \label{eq:linearization-G-summed}
    \end{equation}
    where
    \[
        R_{k,L}^{G} := \sum_{\ell=0}^{k-1}r_{\ell,L}^{G}, \qquad D_{k,L}^{G} := \sum_{\ell=0}^{k-1} d_{\ell,L}^G.
    \]
    The sum $D_{k,L}^G$ is the discretization term in
    \eqref{eq:fourth-moment-G-decomposition}.

    On the other hand,
    \[
        \widehat G_L(s_k)
        =
        W_L^Z(s_k)
        +
        \int_0^{s_k}A(r)\widehat G_L(r)\,dr
        +
        \int_0^{s_k}C(r)[\widehat q_L(t)]\,dr.
    \]
    For the first drift term, write
    \begin{align}
        \frac1L\sum_{\ell<k}J_{\ell,L} G_{\ell,L}
        -
        \int_0^{s_k}A(r)\widehat G_L(r)\,dr
        &=
        \frac1L\sum_{\ell<k}J_{\ell,L} e_{\ell,L}^G +
        \mathcal V_{k,L}^{G,A} + \mathcal R_{k,L}^{G,A},
        \label{eq:linearization-G-A}
    \end{align}
    where $\mathcal V_{k,L}^{G,A}$ is defined in \eqref{eq:weighted-sampling-errors}, and $\mathcal{R}_{k,L}^{G,A}$ is defined in \eqref{eq:riemann-errors}.

    Similarly,
    \begin{align}
        \frac1L\sum_{\ell<k}K_{\ell,L} Q_{\ell,L}
        -
        \int_0^{s_k}C(r)[\widehat q_L(t)]\,dr
        &=
        \frac1L\sum_{\ell=0}^{k-1} K_{\ell,L} e_{\ell,L}^Q+ \mathcal V_{k,L}^{G,C} + \mathcal R_{k,L}^{G,C},
        \label{eq:linearization-G-C}
    \end{align}
    where $\mathcal V_{k,L}^{G,C}$ is defined in \eqref{eq:weighted-sampling-errors}, and $\mathcal{R}_{k,L}^{G,C}$ is defined in \eqref{eq:riemann-errors}.

    Subtracting the equations for $G_{k,L}$ and $\widehat G_{k,L}$ and using the
    uniform bounds on $D_z\phi$ and $D_\theta\phi$, we obtain
    \begin{equation}
        \begin{aligned}
        \|e_{k,L}^G\|_{\mathcal H_Z}
        \leq{}&
        \frac{C}{L}\sum_{\ell<k}
        \|e_{\ell,L}^G\|_{\mathcal H_Z}
        +
        C\left(
        \frac1L\sum_{\ell<k}|e_{\ell,L}^Q|^2
        \right)^{1/2}
        \\
        &+
        \|\mathcal V_{k,L}^{G,A}\|_{\mathcal H_Z}
        +
        \|\mathcal V_{k,L}^{G,C}\|_{\mathcal H_Z}
        +
        \|\mathcal R_{k,L}^{G,A}\|_{\mathcal H_Z}
        +
        \|\mathcal R_{k,L}^{G,C}\|_{\mathcal H_Z}
        \\
        &+
        \|R_{k,L}^{G}\|_{\mathcal H_Z}
        +
        \|D_{k,L}^{G}\|_{\mathcal H_Z}.
        \end{aligned}
    \label{eq:linearization-G-error-inequality}
    \end{equation}

    \medskip
    \noindent
    \textbf{Step 2: The adjoint fluctuation.}
    By Taylor expansion of $D_z\phi$,
    \[
        D_z\phi\left(
        Z_{\ell,L}+\frac{G_{\ell,L}}{\sqrt L},
        \widebar\theta_{\ell,L}+\frac{Q_{\ell,L}}{\sqrt L}
        \right)
        =
        J_{\ell,L}
        +
        \frac1{\sqrt L}\mathsf B_{\ell,L}[G_{\ell,L}]
        +
        \frac1{\sqrt L}\mathsf D_{\ell,L}[Q_{\ell,L}]
        +
        \widetilde R_{\ell,L}^H.
    \]
    Substituting this expansion into the exact finite adjoint fluctuation
    equation \eqref{eq:finite-fluctuation-adjoint} and collecting into
    $r_{\ell,L}^{H}$ the second-order Taylor term
    $L^{-1/2}(\widetilde R_{\ell,L}^H)^\top P_{\ell+1,L}$, the cross terms
    $L^{-3/2}\bigl(\mathsf B_{\ell,L}[G_{\ell,L}]
    +\mathsf D_{\ell,L}[Q_{\ell,L}]\bigr)^\top H_{\ell+1,L}$ and
    $L^{-1}(\widetilde R_{\ell,L}^H)^\top H_{\ell+1,L}$, and the
    $P_{\ell+1,L}-P_{\ell,L}$ index-shift terms, we obtain
    \begin{align}
        H_{\ell,L}-H_{\ell+1,L}
        ={}&
        \frac1{\sqrt L}\Psi^P(s_\ell,a_{\ell,L})
        +
        \frac1L J_{\ell,L}^\top H_{\ell+1,L}
        \nonumber\\
        &+
        \frac1L
        \mathsf B_{\ell,L}[G_{\ell,L}]^\top P_{\ell,L}
        +
        \frac1L
        \mathsf D_{\ell,L}[Q_{\ell,L}]^\top P_{\ell,L}
        +
        r_{\ell,L}^{H}
        +
        d_{\ell,L}^H,
        \label{eq:linearization-H-increment}
    \end{align}
    where
    \[
        d_{\ell,L}^H
        :=
        \sqrt L
        \int_{s_\ell}^{s_{\ell+1}}
        \left[
        A(s_\ell)^\top P_{\ell,L}
        -
        A(r)^\top P(r)
        \right]\,dr.
    \]
    The bound on $d_{\ell,L}^H$ follows from the uniform depth Lipschitz
    bound on $A_t(s)^\top P_t(s)$ obtained in the proof of
    Lemma~\ref{lem:finite-fluctuation-fourth-moment} (from
    \eqref{eq:p-depth-lipschitz} and
    \eqref{eq:linear-coefficient-depth-pointwise}). For $r_{\ell,L}^{H}$,
    the second-order Taylor term is controlled by Assumption~\ref{ass:clt},
    which gives
    $|\widetilde R_{\ell,L}^H|\le CL^{-1}(|G_{\ell,L}|^2+|Q_{\ell,L}|^2)$,
    together with the bound on $P$. For the two cross terms, we use
    instead the first-order bound
    $|\widetilde R_{\ell,L}^H|\le CL^{-1/2}(|G_{\ell,L}|+|Q_{\ell,L}|)$,
    which follows from the bounds on $D_z^2\phi$ and $D_\theta D_z\phi$;
    with the bounds on $\mathsf B_{\ell,L}$ and $\mathsf D_{\ell,L}$,
    H\"older's inequality in $L^2(\rho)$ and Young's inequality bound both
    cross terms by
    $CL^{-3/2}\bigl(\|G_{\ell,L}\|_{L^4(\rho_X)}^2+|Q_{\ell,L}|^2
    +\|H_{\ell+1,L}\|_{L^4(\rho)}^2\bigr)$. (The second-order bound on
    $\widetilde R_{\ell,L}^H$ is not used here, since it would require
    sixth moments.) Altogether,
    \begin{equation}
        \|d_{\ell,L}^H\|_{\mathcal H_P}
        \leq
        \frac{C_T}{L^{3/2}},
        \qquad
        \|r_{\ell,L}^{H}\|_{\mathcal H_P}
        \leq
        \frac{C}{L^{3/2}}
        \left(
        1+
        \|G_{\ell,L}\|_{L^4(\rho_X)}^2
        +
        |Q_{\ell,L}|^2
        +
        \|H_{\ell+1,L}\|_{L^4(\rho)}^2
        \right).
        \label{eq:linearization-H-remainder}
    \end{equation}

    Since $H_{L,L}=G_{L,L}$, summing
    \eqref{eq:linearization-H-increment} backward from $\ell=k$ to $L-1$
    gives
    \begin{align}
        H_{k,L}
        ={}&
        G_{L,L} + W_L^P(1)-W_L^P(s_k)
        + \frac1L\sum_{\ell=k}^{L-1}
        J_{\ell,L}^\top H_{\ell+1,L}
        \nonumber\\
        & + \frac1L\sum_{\ell=k}^{L-1}
        \mathsf B_{\ell,L}[G_{\ell,L}]^\top P_{\ell,L} +
        \frac1L\sum_{\ell=k}^{L-1}
        \mathsf D_{\ell,L}[Q_{\ell,L}]^\top P_{\ell,L}
        +
        R_{k,L}^{H}
        +
        D_{k,L}^{H},
        \label{eq:linearization-H-summed}
    \end{align}
    where
    \[
        R_{k,L}^{H}
        :=
        \sum_{\ell=k}^{L-1}r_{\ell,L}^{H},
        \qquad
        D_{k,L}^{H}
        :=
        \sum_{\ell=k}^{L-1}d_{\ell,L}^H,
    \]
    and $D_{k,L}^H$ is the discretization term in
    \eqref{eq:fourth-moment-H-decomposition}.

    The comparison process satisfies
    \begin{align*}
        \widehat H_L(s_k)
        = {} & \widehat G_L(1) + W_L^P(1)-W_L^P(s_k) +
        \int_{s_k}^1
        A(r)^\top\widehat H_L(r)\,dr \\
        & \qquad + \int_{s_k}^1
        B(r)[\widehat G_L(r)]^\top P(r)\,dr +
        \int_{s_k}^1
        D(r)[\widehat q_L(t)]^\top P(r)\,dr.
    \end{align*}

    We decompose the three drift differences as follows:
    \begin{align}
        &\frac1L\sum_{\ell=k}^{L-1}
        J_{\ell,L}^\top H_{\ell+1,L}
        -
        \int_{s_k}^1
        A(r)^\top\widehat H_L(r)\,dr =
        \frac1L\sum_{\ell=k}^{L-1}
        J_{\ell,L}^\top e_{\ell+1,L}^H + \mathcal V_{k,L}^{H,A} + \mathcal R_{k,L}^{H,A},
        \label{eq:linearization-H-A}
    \end{align}
    where $\mathcal V_{k,L}^{H,A}$ is defined in \eqref{eq:weighted-sampling-errors}, and $\mathcal{R}_{k,L}^{H,A}$ is defined in \eqref{eq:riemann-errors}.

    Similarly, 
    \begin{align}
        &\frac1L\sum_{\ell=k}^{L-1}
        \mathsf B_{\ell,L}[G_{\ell,L}]^\top P_{\ell,L}
        -
        \int_{s_k}^1
        B(r)[\widehat G_L(r)]^\top P(r)\,dr =
        \frac1L\sum_{\ell=k}^{L-1} \mathsf B_{\ell,L}[e_{\ell,L}^G]^\top P_{\ell,L}+ \mathcal V_{k,L}^{H,B} + \mathcal R_{k,L}^{H,B},
        \label{eq:linearization-H-B}
    \end{align}
    where $\mathcal V_{k,L}^{H,B}$ is defined in \eqref{eq:weighted-sampling-errors}, and $\mathcal{R}_{k,L}^{H,B}$ is defined in \eqref{eq:riemann-errors}.

    Finally,
    \begin{align}
        &\frac1L\sum_{\ell=k}^{L-1} \mathsf D_{\ell,L}[Q_{\ell,L}]^\top P_{\ell,L} -\int_{s_k}^1 D(r)[\widehat q_L(t)]^\top P(r)\,dr =\frac1L\sum_{\ell=k}^{L-1}\mathsf D_{\ell,L}[e_{\ell,L}^Q]^\top P_{\ell,L}+ \mathcal V_{k,L}^{H,D} + \mathcal R_{k,L}^{H,D},
        \label{eq:linearization-H-D}
    \end{align}
    where $\mathcal V_{k,L}^{H,D}$ is defined in \eqref{eq:weighted-sampling-errors}, and $\mathcal{R}_{k,L}^{H,D}$ is defined in \eqref{eq:riemann-errors}.

    Therefore, using the uniform bounds on the coefficients and $P$,
    \begin{equation}
        \begin{aligned}
        \|e_{k,L}^H\|_{\mathcal H_P}
        \leq{}&
        \|e_{L,L}^G\|_{\mathcal H_Z}
        +
        \frac{C}{L}
        \sum_{\ell=k}^{L-1}
        \|e_{\ell+1,L}^H\|_{\mathcal H_P}
        +
        \frac{C}{L}
        \sum_{\ell=k}^{L-1}
        \|e_{\ell,L}^G\|_{\mathcal H_Z} +
        C\left(
        \frac1L
        \sum_{\ell=k}^{L-1}|e_{\ell,L}^Q|^2
        \right)^{1/2}
        \\
        &+
        \|\mathcal V_{k,L}^{H,A}\|_{\mathcal H_P}
        +
        \|\mathcal V_{k,L}^{H,B}\|_{\mathcal H_P}
        +
        \|\mathcal V_{k,L}^{H,D}\|_{\mathcal H_P}
        \\
        &+
        \|\mathcal R_{k,L}^{H,A}\|_{\mathcal H_P}
        +
        \|\mathcal R_{k,L}^{H,B}\|_{\mathcal H_P}
        +
        \|\mathcal R_{k,L}^{H,D}\|_{\mathcal H_P}
        \\
        &+
        \|R_{k,L}^{H}\|_{\mathcal H_P}
        +
        \|D_{k,L}^{H}\|_{\mathcal H_P}.
        \end{aligned}
    \label{eq:linearization-H-error-inequality}
    \end{equation}

    \medskip
    \noindent
    \textbf{Step 3: The parameter fluctuation.}
    We now use the explicit training-time notation described above. For each
    $\ell=0,\ldots,L-1$, suppressing $x$, set
    \[
        \widetilde K_{\ell,L}(t) :=
        D_\theta\phi\left(
        Z_{\ell,L}(t)+\frac{G_{\ell,L}(t)}{\sqrt L},
        \widebar\theta_{\ell,L}(t)+\frac{Q_{\ell,L}(t)}{\sqrt L}
        \right).
    \]
    Then the exact finite parameter fluctuation equation
    \eqref{eq:finite-fluctuation-parameter} reads
    \[
        \partial_t Q_{\ell,L}(t)
        =-\sqrt L\,\E_\rho\left[
        \widetilde K_{\ell,L}(t)^\top
        \left(P_{\ell+1,L}(t)+\frac{H_{\ell+1,L}(t)}{\sqrt L}\right)
        -K_{\ell,L}(t)^\top P_{\ell,L}(t)
        \right].
    \]
    Taylor expansion of $D_\theta\phi$ gives
    \begin{align}
        \widetilde K_{\ell,L}(t)
        ={}&
        K_{\ell,L}(t)
        +
        \frac1{\sqrt L}
        D_zD_\theta\phi(Z_{\ell,L}(t),\widebar\theta_{\ell,L}(t))[G_{\ell,L}(t)]
        \nonumber\\
        &+
        \frac1{\sqrt L}
        D_\theta^2\phi(Z_{\ell,L}(t),\widebar\theta_{\ell,L}(t))[Q_{\ell,L}(t)]
        +
        \widetilde R_{\ell,L}^Q(t),
        \label{eq:linearization-Q-Taylor}
    \end{align}
    where, by the boundedness of the third derivatives in
    Assumption~\ref{ass:clt},
    \[
    \|\widetilde R_{\ell,L}^Q(t)\|_{\mathrm{op}} \leq \frac{C}{L} \left( |G_{\ell,L}(t)|^2 + |Q_{\ell,L}(t)|^2 \right), \qquad \text{ for each }x.
    \]
    Substituting \eqref{eq:linearization-Q-Taylor} gives
    \begin{align*}
        \partial_t Q_{\ell,L}(t)
        ={}&-\E_\rho\left[K_{\ell,L}(t)^\top H_{\ell+1,L}(t)\right] -\E_\rho\left[
        \bigl(D_zD_\theta\phi(Z_{\ell,L}(t),\widebar\theta_{\ell,L}(t))
        [G_{\ell,L}(t)]\bigr)^\top P_{\ell,L}(t)
        \right]
        \\
        &-\E_\rho\left[
        \bigl(D_\theta^2\phi(Z_{\ell,L}(t),\widebar\theta_{\ell,L}(t))
        [Q_{\ell,L}(t)]\bigr)^\top P_{\ell,L}(t)
        \right]
        +r_{\ell,L}^{Q}(t).
    \end{align*}
    By the definitions \eqref{eq:linear-fluctuation-M} and
    \eqref{eq:linear-fluctuation-F}, this is
    \begin{equation}
        \partial_t Q_{\ell,L}(t)
        =
        M_t(s_\ell,a_{\ell,L})Q_{\ell,L}(t)
        +
        F_t(
        s_\ell,a_{\ell,L};
        G_{\ell,L}(t),H_{\ell+1,L}(t)
        )
        +
        r_{\ell,L}^{Q}(t),
        \label{eq:linearization-Q-equation}
    \end{equation}
    where
    \begin{align*}
        r_{\ell,L}^{Q}(t)
        ={}&-\sqrt L\,\E_\rho\left[
        K_{\ell,L}(t)^\top(P_{\ell+1,L}(t)-P_{\ell,L}(t))
        \right]
        \\
        &-\E_\rho\left[
        \bigl(D_zD_\theta\phi(Z_{\ell,L}(t),\widebar\theta_{\ell,L}(t))
        [G_{\ell,L}(t)]\bigr)^\top
        (P_{\ell+1,L}(t)-P_{\ell,L}(t))
        \right]
        \\
        &-\E_\rho\left[
        \bigl(D_\theta^2\phi(Z_{\ell,L}(t),\widebar\theta_{\ell,L}(t))
        [Q_{\ell,L}(t)]\bigr)^\top
        (P_{\ell+1,L}(t)-P_{\ell,L}(t))
        \right]
        \\
        &-\frac1{\sqrt L}\,\E_\rho\left[
        \bigl(D_zD_\theta\phi(Z_{\ell,L}(t),\widebar\theta_{\ell,L}(t))
        [G_{\ell,L}(t)]\bigr)^\top H_{\ell+1,L}(t)
        \right]
        \\
        &-\frac1{\sqrt L}\,\E_\rho\left[
        \bigl(D_\theta^2\phi(Z_{\ell,L}(t),\widebar\theta_{\ell,L}(t))
        [Q_{\ell,L}(t)]\bigr)^\top H_{\ell+1,L}(t)
        \right]
        \\
        &-\sqrt L\,\E_\rho\left[
        (\widetilde R_{\ell,L}^Q(t))^\top p_{\ell+1,L}(t)
        \right].
    \end{align*}
    By the finite adjoint bound
    \eqref{eq:finite-adjoint-uniform-bound} in
    Lemma~\ref{lem:discrete-forward-adjoint-stability}, the depth
    regularity \eqref{eq:p-depth-lipschitz} of the continuum adjoint in
    Proposition~\ref{prop:continuum-wellposedness}, and the derivative
    bounds in Assumption~\ref{ass:clt}, Cauchy--Schwarz gives
    \begin{equation}
        |r_{\ell,L}^{Q}(t)|
        \leq
        \frac{C}{\sqrt L}
        \left(
        1+
        \|G_{\ell,L}(t)\|_{\mathcal H_Z}^2
        +
        |Q_{\ell,L}(t)|^2
        +
        \|H_{\ell+1,L}(t)\|_{\mathcal H_P}^2
        \right).
        \label{eq:linearization-Q-remainder}
    \end{equation}

    On the other hand, the canonical representative of
    $\widehat Q_L(t)$ satisfies
    \begin{equation}
        \partial_t\widehat q_{\ell,L}(t)
        =
        M_t(s_\ell,a_{\ell,L})\widehat q_{\ell,L}(t)
        +
        F_t(
        s_\ell,a_{\ell,L};
        \widehat G_{\ell,L}(t),\widehat H_{\ell,L}(t)
        ),
        \qquad
        \widehat q_{\ell,L}(0)=0.
        \label{eq:linearization-Q-comparison-equation}
    \end{equation}
    Since also $Q_{\ell,L}(0)=0$, subtracting
    \eqref{eq:linearization-Q-comparison-equation} from
    \eqref{eq:linearization-Q-equation} and using the linearity of $F_t$ gives
    \begin{align}
        \partial_t e_{\ell,L}^Q(t)
        ={}&
        M_t(s_\ell,a_{\ell,L})e_{\ell,L}^Q(t)
        +
        F_t(
        s_\ell,a_{\ell,L};
        e_{\ell,L}^G(t),e_{\ell+1,L}^H(t)
        )
        \nonumber\\
        &+
        F_t\left(
        s_\ell,a_{\ell,L};
        0, \widehat H_{\ell+1,L}(t) -\widehat H_{\ell,L}(t)
        \right)
        +
        r_{\ell,L}^{Q}(t).
        \label{eq:linearization-Q-error-equation}
    \end{align}

    Define
    \[
        \Delta_G(t)
        :=
        \max_{0\leq k\leq L}
        \|e_{k,L}^G(t)\|_{\mathcal H_Z},
        \qquad
        \Delta_H(t)
        :=
        \max_{0\leq k\leq L}
        \|e_{k,L}^H(t)\|_{\mathcal H_P},
    \]
    and
    \[
        \Delta_Q(t)
        :=
        \left(
        \frac1L
        \sum_{\ell=0}^{L-1}
        |e_{\ell,L}^Q(t)|^2
        \right)^{1/2}, \qquad 
        \mathcal R_{Q,L}(t)
        :=
        \left(
        \frac1L
        \sum_{\ell=0}^{L-1}
        |r_{\ell,L}^{Q}(t)|^2
        \right)^{1/2}.
    \]
    Integrating \eqref{eq:linearization-Q-error-equation} and using
    $e_{\ell,L}^Q(0)=0$, we obtain
    \[
    \begin{aligned}
        e_{\ell,L}^Q(t)
        =\int_0^t\Bigl[&
        M_r(s_\ell,a_{\ell,L})e_{\ell,L}^Q(r)
        +F_r\bigl(s_\ell,a_{\ell,L};
        e_{\ell,L}^G(r),e_{\ell+1,L}^H(r)\bigr)
        \\
        &+F_r\bigl(s_\ell,a_{\ell,L};
        0,\widehat H_{\ell+1,L}(r)-\widehat H_{\ell,L}(r)\bigr)
        +r_{\ell,L}^{Q}(r)\Bigr]\,dr.
    \end{aligned}
    \]
    Denote the integrand by $\Xi_{\ell,L}(r)$ and set
    $\Xi(r):=(\Xi_{\ell,L}(r))_{\ell=0}^{L-1}$. For vectors indexed by the
    layers, write
    \[
        \|(v_\ell)_{\ell=0}^{L-1}\|_{\ell_L^2}
        :=\left(\frac1L\sum_{\ell=0}^{L-1}|v_\ell|^2\right)^{1/2}.
    \]
    Then Minkowski's integral inequality gives
    \begin{equation}
    \begin{aligned}
        \Delta_Q(t)=\left(\frac1L\sum_{\ell=0}^{L-1}
        \left|\int_0^t \Xi_{\ell,L}(r)\,dr\right|^2\right)^{1/2}=\left\|\int_0^t \Xi(r)\,dr\right\|_{\ell_L^2}
        \le\int_0^t\|\Xi(r)\|_{\ell_L^2}\,dr.
    \end{aligned}
    \label{eq:linearization-Q-minkowski}
    \end{equation}
    By Lemma~\ref{lem:linear-parameter-bounds},
    \[
        |M_r(s_\ell,a_{\ell,L})e_{\ell,L}^Q(r)|
        \le C_T|e_{\ell,L}^Q(r)|,
    \]
    so, taking the $\ell_L^2$ norm of the $M_r$ contribution to $\Xi(r)$,
    we obtain
    \[
        \left\|
        \bigl(M_r(s_\ell,a_{\ell,L})e_{\ell,L}^Q(r)\bigr)_{\ell=0}^{L-1}
        \right\|_{\ell_L^2}
        \le C_T\Delta_Q(r).
    \]
    Again by Lemma~\ref{lem:linear-parameter-bounds}, for every
    $\ell=0,\ldots,L-1$,
    \[
    \begin{aligned}
        &\left|F_r\bigl(s_\ell,a_{\ell,L};
        e_{\ell,L}^G(r),e_{\ell+1,L}^H(r)\bigr)\right|
        \\
        &\qquad\le C_T\left(
        \|e_{\ell,L}^G(r)\|_{\mathcal H_Z}
        +\|e_{\ell+1,L}^H(r)\|_{\mathcal H_P}\right)
        \le C_T\bigl(\Delta_G(r)+\Delta_H(r)\bigr).
    \end{aligned}
    \]
    Hence
    \[
    \begin{aligned}
    \left\|\left(
        F_r\bigl(s_\ell,a_{\ell,L};
        e_{\ell,L}^G(r),e_{\ell+1,L}^H(r)\bigr)
        \right)_{\ell=0}^{L-1}\right\|_{\ell_L^2}\le C_T\bigl(\Delta_G(r)+\Delta_H(r)\bigr).
    \end{aligned}
    \]
    Similarly, using the depth modulus in \eqref{eq:depth-moduli},
    \[
    \begin{aligned}
    \left\|\left(
        F_r\bigl(s_\ell,a_{\ell,L};
        0,\widehat H_{\ell+1,L}(r)-\widehat H_{\ell,L}(r)\bigr)
        \right)_{\ell=0}^{L-1}\right\|_{\ell_L^2}\le C_T\omega_{\widehat H_L}(r,L^{-1}).
    \end{aligned}
    \]
    By definition,
    \[
        \left\|\bigl(r_{\ell,L}^{Q}(r)\bigr)_{\ell=0}^{L-1}
        \right\|_{\ell_L^2}
        =\mathcal R_{Q,L}(r).
    \]
    Combining these estimates with
    \eqref{eq:linearization-Q-minkowski} yields
    \begin{equation}
        \Delta_Q(t)
        \leq
        C\int_0^t
        \left[
        \Delta_Q(r)
        +
        \Delta_G(r)
        +
        \Delta_H(r)
        +
        \omega_{\widehat H_L}(r,L^{-1})
        +
        \mathcal R_{Q,L}(r)
        \right]\,dr .
    \label{eq:linearization-Q-error-inequality}
    \end{equation}

    \medskip
    \noindent
    \textbf{Step 4: Vanishing of the accumulated error terms.}
    Recall from \eqref{eq:linearization-G-remainder} and the definition
    following \eqref{eq:linearization-G-summed} that
    \[
        |r_{\ell,L}^{G}(t)|
        \le \frac{C}{L^{3/2}}
        \bigl(|G_{\ell,L}(t)|^2+|Q_{\ell,L}(t)|^2\bigr),
        \qquad
        R_{k,L}^{G}(t)
        =\sum_{\ell=0}^{k-1}r_{\ell,L}^{G}(t).
    \]
    Hence
    \begin{equation}
        \max_{0\le k\le L}
        \|R_{k,L}^{G}(t)\|_{\mathcal H_Z}
        \le \frac{C}{\sqrt L}\left(
        \max_{0\le k\le L}\|G_{k,L}(t)\|_{L^4(\rho_X)}^2
        +\max_{0\le\ell<L}|Q_{\ell,L}(t)|^2\right).
        \label{eq:linearization-G-total-remainder-bound}
    \end{equation}
    Likewise, \eqref{eq:linearization-H-remainder} and the definition
    following \eqref{eq:linearization-H-summed} give
    \[
    \begin{aligned}
        \|r_{\ell,L}^{H}(t)\|_{\mathcal H_P}
        &\le \frac{C}{L^{3/2}}\left(
        1+\|G_{\ell,L}(t)\|_{L^4(\rho_X)}^2
        +|Q_{\ell,L}(t)|^2
        +\|H_{\ell+1,L}(t)\|_{L^4(\rho)}^2\right),
        \\
        R_{k,L}^{H}(t)
        &=\sum_{\ell=k}^{L-1}r_{\ell,L}^{H}(t).
    \end{aligned}
    \]
    Therefore,
    \begin{equation}
    \begin{aligned}
        \max_{0\le k\le L}
        \|R_{k,L}^{H}(t)\|_{\mathcal H_P}
        \le \frac{C}{\sqrt L}\Bigl(&
        1+\max_{0\le k\le L}\|G_{k,L}(t)\|_{L^4(\rho_X)}^2
        +\max_{0\le\ell<L}|Q_{\ell,L}(t)|^2
        \\
        &+\max_{0\le k\le L}\|H_{k,L}(t)\|_{L^4(\rho)}^2\Bigr).
    \end{aligned}
    \label{eq:linearization-H-total-remainder-bound}
    \end{equation}
    By \eqref{eq:linearization-Q-remainder},
    \[
    \begin{aligned}
        \mathcal R_{Q,L}(t)
        &:=\left(\frac1L\sum_{\ell=0}^{L-1}
        |r_{\ell,L}^{Q}(t)|^2\right)^{1/2}
        \le\max_{0\le\ell<L}|r_{\ell,L}^{Q}(t)|
        \\
        &\le\frac{C}{\sqrt L}\Bigl(
        1+\max_{0\le\ell<L}\|G_{\ell,L}(t)\|_{\mathcal H_Z}^2
        +\max_{0\le\ell<L}|Q_{\ell,L}(t)|^2
        +\max_{0\le\ell<L}\|H_{\ell+1,L}(t)\|_{\mathcal H_P}^2
        \Bigr).
    \end{aligned}
    \]
    Since $\rho_X$ and $\rho$ are probability measures,
    \[
        \|G_{\ell,L}(t)\|_{\mathcal H_Z}
        \le\|G_{\ell,L}(t)\|_{L^4(\rho_X)},
        \qquad
        \|H_{\ell+1,L}(t)\|_{\mathcal H_P}
        \le\|H_{\ell+1,L}(t)\|_{L^4(\rho)}.
    \]
    Consequently,
    \begin{equation}
    \begin{aligned}
        \mathcal R_{Q,L}(t)
        \le\frac{C}{\sqrt L}\Bigl(
        1+\max_{0\le k\le L}\|G_{k,L}(t)\|_{L^4(\rho_X)}^2
        +\max_{0\le k\le L}\|H_{k,L}(t)\|_{L^4(\rho)}^2+\max_{0\le\ell<L}|Q_{\ell,L}(t)|^2\Bigr).
    \end{aligned}
    \label{eq:linearization-Q-discrete-remainder-bound}
    \end{equation}
    Define
    \begin{equation}
    \begin{aligned}
        \mathfrak M_L:=\sup_{t\in[0,T]}\Bigl(
        \max_{0\le k\le L}\|G_{k,L}(t)\|_{L^4(\rho_X)}
        +\max_{0\le k\le L}\|H_{k,L}(t)\|_{L^4(\rho)} +\max_{0\le\ell<L}|Q_{\ell,L}(t)|\Bigr).
    \end{aligned}
    \label{eq:linearization-moment-envelope}
    \end{equation}
    Using that $u\mapsto u^4$ is increasing on $[0,\infty)$ and
    $(a+b+c)^4\le27(a^4+b^4+c^4)$ for $a,b,c\ge0$,
    Lemma~\ref{lem:finite-fluctuation-fourth-moment}, specifically
    \eqref{eq:finite-fluctuation-fourth-moment}, yields
    \begin{equation}
        \sup_{L\ge1}\E[\mathfrak M_L^4]\le C_T.
        \label{eq:linearization-moment-control}
    \end{equation}
    Combining \eqref{eq:linearization-G-total-remainder-bound},
    \eqref{eq:linearization-H-total-remainder-bound}, and
    \eqref{eq:linearization-Q-discrete-remainder-bound}, and using
    the definition of $\mathfrak M_L$ in \eqref{eq:linearization-moment-envelope}
    together with $a^2+b^2+c^2\le(a+b+c)^2$ for $a,b,c\ge0$, we obtain,
    for every $t\in[0,T]$,
    \[
    \begin{aligned}
    \max_{0\le k\le L}\Bigl(
        \|R_{k,L}^{G}(t)\|_{\mathcal H_Z}
        +\|R_{k,L}^{H}(t)\|_{\mathcal H_P}\Bigr)
        +\mathcal R_{Q,L}(t) \le\frac{C_T}{\sqrt L}(1+\mathfrak M_L^2).
    \end{aligned}
    \]
    Taking the supremum over $t$ gives
    \begin{equation}
    \begin{aligned}
        &\sup_{t\in[0,T]}\max_{0\le k\le L}\Bigl(
        \|R_{k,L}^{G}(t)\|_{\mathcal H_Z}
        +\|R_{k,L}^{H}(t)\|_{\mathcal H_P}\Bigr)
        +\sup_{t\in[0,T]}\mathcal R_{Q,L}(t)
        \\
        &\qquad\le\frac{C_T}{\sqrt L}(1+\mathfrak M_L^2)
        \xrightarrow{\mathbb P}0,
    \end{aligned}
    \label{eq:linearization-accumulated-remainders}
    \end{equation}
    because, by \eqref{eq:linearization-moment-control},
    \[
        \E\left[\left(\frac{1+\mathfrak M_L^2}{\sqrt L}\right)^2\right]
        \le\frac2L\E[1+\mathfrak M_L^4]
        \le\frac{C_T}{L}\longrightarrow0.
    \]
    Now define
    \begin{equation}
    \begin{aligned}
        \varepsilon_L:={}&
        \sum_{\alpha\in\mathfrak A}
        \sup_{t\in[0,T]}\max_{0\le k\le L}
        \|\mathcal V_{k,L}^\alpha(t)\|_{\mathcal H_\alpha}
        +\sum_{\alpha\in\mathfrak A}
        \sup_{t\in[0,T]}\max_{0\le k\le L}
        \|\mathcal R_{k,L}^\alpha(t)\|_{\mathcal H_\alpha}
        \\
        &+\sup_{t\in[0,T]}\max_{0\le k\le L}\Bigl(
        \|R_{k,L}^{G}(t)\|_{\mathcal H_Z}
        +\|R_{k,L}^{H}(t)\|_{\mathcal H_P}\Bigr)
        \\
        &+\sup_{t\in[0,T]}\max_{0\le k\le L}\Bigl(
        \|D_{k,L}^{G}(t)\|_{\mathcal H_Z}
        +\|D_{k,L}^{H}(t)\|_{\mathcal H_P}\Bigr)
        \\
        &+\sup_{t\in[0,T]}\mathcal R_{Q,L}(t)
        +\sup_{t\in[0,T]}\omega_{\widehat H_L}(t,L^{-1}).
    \end{aligned}
    \label{eq:linearization-total-error-definition}
    \end{equation}
    The accumulated forward discretization error satisfies
    \[
        \sup_{t\in[0,T]}\max_{0\le k\le L}
        \|D_{k,L}^{G}(t)\|_{\mathcal H_Z}
        \le\frac{C_T}{\sqrt L}\xrightarrow{\mathbb P}0,
    \]
    since \eqref{eq:linearization-G-remainder} and the definition following
    \eqref{eq:linearization-G-summed} give
    \[
        \|d_{\ell,L}^G(t)\|_{\mathcal H_Z}
        \le\frac{C_T}{L^{3/2}},
        \qquad
        D_{k,L}^{G}(t)
        =\sum_{\ell=0}^{k-1}d_{\ell,L}^G(t).
    \]
    Similarly, \eqref{eq:linearization-H-remainder} and the definition
    following \eqref{eq:linearization-H-summed} imply
    \[
        \sup_{t\in[0,T]}\max_{0\le k\le L}
        \|D_{k,L}^{H}(t)\|_{\mathcal H_P}
        \le\frac{C_T}{\sqrt L}\xrightarrow{\mathbb P}0.
    \]
    By \eqref{eq:weighted-sampling-uniform} in
    Lemma~\ref{lem:weighted-sampling}, Lemma~\ref{lem:riemann-errors},
    and \eqref{eq:linearization-accumulated-remainders}, we conclude that
    \begin{equation}
        \varepsilon_L\xrightarrow{\mathbb P}0.
        \label{eq:linearization-total-error-vanishes}
    \end{equation}

    \medskip
    \noindent
    \textbf{Step 5: Discrete forward and backward Gronwall estimates.}
    By \eqref{eq:linearization-G-error-inequality} and the definition
    \eqref{eq:linearization-total-error-definition},
    \begin{align*}
        \|e_{k,L}^G(t)\|_{\mathcal H_Z}
        &\le \frac{C}{L}\sum_{\ell=0}^{k-1}
        \|e_{\ell,L}^G(t)\|_{\mathcal H_Z}
        +C\left(\frac1L\sum_{\ell=0}^{k-1}
        |e_{\ell,L}^Q(t)|^2\right)^{1/2}+\varepsilon_L
        \\
        &\le \frac{C}{L}\sum_{\ell=0}^{k-1}
        \|e_{\ell,L}^G(t)\|_{\mathcal H_Z}
        +C\Delta_Q(t)+\varepsilon_L.
    \end{align*}
    Discrete Gronwall therefore yields
    \begin{equation}
        \Delta_G(t)
        \le C_T\bigl(\Delta_Q(t)+\varepsilon_L\bigr).
        \label{eq:linearization-forward-gronwall}
    \end{equation}

    By \eqref{eq:linearization-H-error-inequality},
    \begin{align*}
        \|e_{k,L}^H(t)\|_{\mathcal H_P}
        \le{}&\|e_{L,L}^G(t)\|_{\mathcal H_Z}
        +\frac{C}{L}\sum_{\ell=k}^{L-1}
        \|e_{\ell+1,L}^H(t)\|_{\mathcal H_P}
        \\
        &+\frac{C}{L}\sum_{\ell=k}^{L-1}
        \|e_{\ell,L}^G(t)\|_{\mathcal H_Z}
        +C\left(\frac1L\sum_{\ell=k}^{L-1}
        |e_{\ell,L}^Q(t)|^2\right)^{1/2}+\varepsilon_L
        \\
        \le{}&\frac{C}{L}\sum_{\ell=k}^{L-1}
        \|e_{\ell+1,L}^H(t)\|_{\mathcal H_P}
        +C\bigl(\Delta_G(t)+\Delta_Q(t)+\varepsilon_L\bigr).
    \end{align*}
    Since $e_{L,L}^H(t)=e_{L,L}^G(t)$ by
    \eqref{eq:finite-fluctuation-boundary} and
    \eqref{eq:linear-fluctuation-adjoint}, backward discrete Gronwall gives
    \[
        \Delta_H(t)
        \le C_T\bigl(\Delta_G(t)+\Delta_Q(t)+\varepsilon_L\bigr).
    \]
    Using \eqref{eq:linearization-forward-gronwall}, we obtain
    \begin{equation}
        \Delta_H(t)
        \le C_T\bigl(\Delta_Q(t)+\varepsilon_L\bigr).
        \label{eq:linearization-adjoint-gronwall}
    \end{equation}

    \medskip
    \noindent
    \textbf{Step 6: Closure through the parameter equation.}
    By \eqref{eq:linearization-Q-error-inequality},
    \eqref{eq:linearization-forward-gronwall},
    \eqref{eq:linearization-adjoint-gronwall}, and the definition
    \eqref{eq:linearization-total-error-definition},
    \begin{align*}
        \Delta_Q(t)
        &\le C\int_0^t\Bigl[
        \Delta_Q(r)+\Delta_G(r)+\Delta_H(r)
        +\omega_{\widehat H_L}(r,L^{-1})+\mathcal R_{Q,L}(r)
        \Bigr]\,dr
        \\
        &\le C_T\int_0^t\bigl(\Delta_Q(r)+\varepsilon_L\bigr)\,dr.
    \end{align*}
    Gronwall's inequality and
    \eqref{eq:linearization-total-error-vanishes} imply
    \begin{equation}
        \sup_{t\in[0,T]}\Delta_Q(t)
        \le C_T\varepsilon_L\xrightarrow{\mathbb P}0.
        \label{eq:linearization-parameter-gronwall}
    \end{equation}
    Combining this with \eqref{eq:linearization-forward-gronwall} and
    \eqref{eq:linearization-adjoint-gronwall}, we have
    \begin{equation}
        \sup_{t\in[0,T]}
        \bigl(\Delta_Q(t)+\Delta_G(t)+\Delta_H(t)\bigr)
        \le C_T\varepsilon_L\xrightarrow{\mathbb P}0.
        \label{eq:linearization-grid-convergence}
    \end{equation}

    \medskip
    \noindent
    \textbf{Step 7: Extension from grid points to continuous depth.}
    Estimate \eqref{eq:linearization-grid-convergence} shows that
    \begin{align*}
        \sup_{t\in[0,T]}\max_{0\le k\le L}
        \|G_L(t,s_k)-\widehat G_L(t,s_k)\|_{\mathcal H_Z}
        &\xrightarrow{\mathbb P}0,
        \\
        \sup_{t\in[0,T]}\max_{0\le k\le L}
        \|H_L(t,s_k)-\widehat H_L(t,s_k)\|_{\mathcal H_P}
        &\xrightarrow{\mathbb P}0.
    \end{align*}
    Take $s\in[0,1]$, choose $k\in\{0,\ldots,L-1\}$ such that
    $s\in[s_k,s_{k+1}]$, and set
    \[
        \lambda:=L(s-s_k)\in[0,1].
    \]
    Since $G_L(t,\cdot)$ is defined by affine interpolation,
    \[
        G_L(t,s)
        =(1-\lambda)G_L(t,s_k)+\lambda G_L(t,s_{k+1}).
    \]
    Hence
    \begin{align*}
        G_L(t,s)-\widehat G_L(t,s)
        ={}&(1-\lambda)e_{k,L}^G(t)+\lambda e_{k+1,L}^G(t)
        \\
        &+(1-\lambda)\bigl(\widehat G_L(t,s_k)-\widehat G_L(t,s)\bigr)+\lambda\bigl(\widehat G_L(t,s_{k+1})-\widehat G_L(t,s)\bigr).
    \end{align*}
    Therefore, using the modulus defined in \eqref{eq:depth-moduli},
    \[
        \|G_L(t,s)-\widehat G_L(t,s)\|_{\mathcal H_Z}
        \le \Delta_G(t)+\omega_{\widehat G_L}(t,L^{-1}).
    \]
    By Lemma~\ref{lem:riemann-errors},
    \[
        \sup_{t\in[0,T]}\omega_{\widehat G_L}(t,L^{-1})
        \le \frac{C_T}{\sqrt L}.
    \]
    Thus \eqref{eq:linearization-grid-convergence} gives
    \[
        \sup_{t\in[0,T]}\sup_{s\in[0,1]}
        \|G_L(t,s)-\widehat G_L(t,s)\|_{\mathcal H_Z}
        \le C_T\varepsilon_L+\frac{C_T}{\sqrt L}
        \xrightarrow{\mathbb P}0.
    \]
    Similarly, by \eqref{eq:linearization-grid-convergence} and
    Lemma~\ref{lem:riemann-errors},
    \[
        \sup_{t\in[0,T]}\sup_{s\in[0,1]}
        \|H_L(t,s)-\widehat H_L(t,s)\|_{\mathcal H_P}
        \le C_T\varepsilon_L+\frac{C_T}{\sqrt L}
        \xrightarrow{\mathbb P}0.
    \]
    The parameter-fluctuation conclusion follows directly from
    \eqref{eq:linearization-grid-convergence}.
    \end{proof}
\bibliographystyle{plainurl}
\bibliography{references}

\begin{thebibliography}{10}

\bibitem{agazzi2025quantitative}
Andrea Agazzi, Eloy {Mosig Garc{\'i}a}, and Dario Trevisan.
\newblock Quantitative convergence of trained neural networks to {Gaussian}
  processes.
\newblock In {\em Advances in Neural Information Processing Systems},
  volume~38. Curran Associates, Inc., 2025.
\newblock \href {https://doi.org/10.52202/085713-5492}
  {\path{doi:10.52202/085713-5492}}.

\bibitem{barboni2026transformers}
Rapha{\"e}l Barboni, Maarten~V. de~Hoop, Takashi Furuya, and Gabriel Peyr{\'e}.
\newblock Training infinitely deep and wide transformers, 2026.
\newblock \href {https://arxiv.org/abs/2605.17660} {\path{arXiv:2605.17660}}.

\bibitem{barboni2025conditional}
Rapha{\"e}l Barboni, Gabriel Peyr{\'e}, and Fran{\c c}ois-Xavier Vialard.
\newblock Understanding the training of infinitely deep and wide {ResNets} with
  conditional optimal transport.
\newblock {\em Communications on Pure and Applied Mathematics},
  78(11):2149--2205, 2025.
\newblock \href {https://doi.org/10.1002/cpa.70004}
  {\path{doi:10.1002/cpa.70004}}.

\bibitem{bhojanapalli2021reproducibility}
Srinadh Bhojanapalli, Kimberly Wilber, Andreas Veit, Ankit~Singh Rawat,
  Seungyeon Kim, Aditya Menon, and Sanjiv Kumar.
\newblock On the reproducibility of neural network predictions, 2021.
\newblock \href {https://arxiv.org/abs/2102.03349} {\path{arXiv:2102.03349}}.

\bibitem{bordelon2024infinite}
Blake Bordelon, Hamza Chaudhry, and Cengiz Pehlevan.
\newblock Infinite limits of multi-head transformer dynamics.
\newblock In {\em Advances in Neural Information Processing Systems},
  volume~37, pages 35824--35878. Curran Associates, Inc., 2024.
\newblock \href {https://doi.org/10.52202/079017-1130}
  {\path{doi:10.52202/079017-1130}}.

\bibitem{bordelon2024depthwise}
Blake Bordelon, Lorenzo Noci, Mufan Li, Boris Hanin, and Cengiz Pehlevan.
\newblock Depthwise hyperparameter transfer in residual networks: Dynamics and
  scaling limit.
\newblock In {\em The Twelfth International Conference on Learning
  Representations}, 2024.
\newblock URL:
  \url{https://proceedings.iclr.cc/paper_files/paper/2024/hash/5f5f7b6080dcadced61cf5d96f7c6dde-Abstract-Conference.html}.

\bibitem{chaintron2026resnets}
Louis-Pierre Chaintron, L{\'e}na{\"i}c Chizat, and Javier Maass.
\newblock {ResNets} of all shapes and sizes: Convergence of training dynamics
  in the large-scale limit, 2026.
\newblock \href {https://arxiv.org/abs/2603.18168v1}
  {\path{arXiv:2603.18168v1}}.

\bibitem{chen2018neural}
Ricky T.~Q. Chen, Yulia Rubanova, Jesse Bettencourt, and David~K. Duvenaud.
\newblock Neural ordinary differential equations.
\newblock In {\em Advances in Neural Information Processing Systems},
  volume~31, pages 6571--6583. Curran Associates, Inc., 2018.
\newblock URL:
  \url{https://proceedings.neurips.cc/paper_files/paper/2018/hash/69386f6bb1dfed68692a24c8686939b9-Abstract.html}.

\bibitem{chen2020dynamical}
Zhengdao Chen, Grant~M. Rotskoff, Joan Bruna, and Eric Vanden-Eijnden.
\newblock A dynamical central limit theorem for shallow neural networks.
\newblock In {\em Advances in Neural Information Processing Systems},
  volume~33, pages 22217--22230. Curran Associates, Inc., 2020.
\newblock URL:
  \url{https://proceedings.neurips.cc/paper/2020/hash/fc5b3186f1cf0daece964f78259b7ba0-Abstract.html}.

\bibitem{chizat2026hiddenwidth}
L{\'e}na{\"i}c Chizat.
\newblock The hidden width of deep {ResNets}: Tight error bounds and phase
  diagram, 2026.
\newblock Version 2, revised March 2, 2026.
\newblock \href {https://arxiv.org/abs/2509.10167v2}
  {\path{arXiv:2509.10167v2}}.

\bibitem{cohen2021scaling}
Alain-Sam Cohen, Rama Cont, Alain Rossier, and Renyuan Xu.
\newblock Scaling properties of deep residual networks.
\newblock In Marina Meila and Tong Zhang, editors, {\em Proceedings of the 38th
  International Conference on Machine Learning}, volume 139 of {\em Proceedings
  of Machine Learning Research}, pages 2039--2048. PMLR, 2021.
\newblock URL: \url{https://proceedings.mlr.press/v139/cohen21b.html}.

\bibitem{dey2025completep}
Nolan Dey, Bin~Claire Zhang, Lorenzo Noci, Mufan Li, Blake Bordelon, Shane
  Bergsma, Cengiz Pehlevan, Boris Hanin, and Joel Hestness.
\newblock Don't be lazy: {CompleteP} enables compute-efficient deep
  transformers.
\newblock In {\em Advances in Neural Information Processing Systems},
  volume~38, pages 152786--152818. Curran Associates, Inc., 2025.
\newblock \href {https://doi.org/10.52202/085713-4597}
  {\path{doi:10.52202/085713-4597}}.

\bibitem{ding2022overparameterization}
Zhiyan Ding, Shi Chen, Qin Li, and Stephen~J. Wright.
\newblock Overparameterization of deep {ResNet}: Zero loss and mean-field
  analysis.
\newblock {\em Journal of Machine Learning Research}, 23(48):1--65, 2022.
\newblock URL: \url{https://www.jmlr.org/papers/v23/21-0669.html}.

\bibitem{e2017}
Weinan E.
\newblock A proposal on machine learning via dynamical systems.
\newblock {\em Communications in Mathematics and Statistics}, 5(1):1--11, 2017.
\newblock \href {https://doi.org/10.1007/s40304-017-0103-z}
  {\path{doi:10.1007/s40304-017-0103-z}}.

\bibitem{gao2024global}
Cheng Gao, Yuan Cao, Zihao Li, Yihan He, Mengdi Wang, Han Liu, Jason~M.
  Klusowski, and Jianqing Fan.
\newblock Global convergence in training large-scale transformers.
\newblock In {\em Advances in Neural Information Processing Systems},
  volume~37, pages 29213--29284. Curran Associates, Inc., 2024.
\newblock \href {https://doi.org/10.52202/079017-0921}
  {\path{doi:10.52202/079017-0921}}.

\bibitem{gibson2026outputs}
William Gibson and Christoph Reisinger.
\newblock Outputs converge faster than hidden states in trained deep {ResNets},
  2026.
\newblock \href {https://arxiv.org/abs/2611.36345v1}
  {\path{arXiv:2611.36345v1}}.

\bibitem{glasgow2026uniform}
Margalit Glasgow and Joan Bruna.
\newblock Uniform-in-time weak propagation of chaos in shallow neural networks.
\newblock In {\em Advances in Neural Information Processing Systems}, 2026.
\newblock URL: \url{https://openreview.net/forum?id=Aupfb8A52K}.

\bibitem{he2016deep}
Kaiming He, Xiangyu Zhang, Shaoqing Ren, and Jian Sun.
\newblock Deep residual learning for image recognition.
\newblock In {\em Proceedings of the IEEE Conference on Computer Vision and
  Pattern Recognition (CVPR)}, pages 770--778. IEEE, 2016.
\newblock \href {https://doi.org/10.1109/CVPR.2016.90}
  {\path{doi:10.1109/CVPR.2016.90}}.

\bibitem{kraetschmer2023kolmogorov}
Volker Kr{\"a}tschmer and Mikhail Urusov.
\newblock A {Kolmogorov--Chentsov} type theorem on general metric spaces with
  applications to limit theorems for {Banach}-valued processes.
\newblock {\em Journal of Theoretical Probability}, 36(3):1454--1486, 2023.
\newblock \href {https://doi.org/10.1007/s10959-022-01207-8}
  {\path{doi:10.1007/s10959-022-01207-8}}.

\bibitem{kraus2019inferential}
David Kraus.
\newblock Inferential procedures for partially observed functional data.
\newblock {\em Journal of Multivariate Analysis}, 173:583--603, 2019.
\newblock \href {https://doi.org/10.1016/j.jmva.2019.05.002}
  {\path{doi:10.1016/j.jmva.2019.05.002}}.

\bibitem{lu2020meanfield}
Yiping Lu, Chao Ma, Yulong Lu, Jianfeng Lu, and Lexing Ying.
\newblock A mean-field analysis of deep {ResNet} and beyond: Towards provable
  optimization via overparameterization from depth.
\newblock In Hal Daum{\'e}, III and Aarti Singh, editors, {\em Proceedings of
  the 37th International Conference on Machine Learning}, volume 119 of {\em
  Proceedings of Machine Learning Research}, pages 6426--6436. PMLR, 2020.
\newblock URL: \url{https://proceedings.mlr.press/v119/lu20b.html}.

\bibitem{marion2025scaling}
Pierre Marion, Adeline Fermanian, G{\'e}rard Biau, and Jean-Philippe Vert.
\newblock Scaling {ResNets} in the large-depth regime.
\newblock {\em Journal of Machine Learning Research}, 26(56):1--48, 2025.
\newblock URL: \url{https://www.jmlr.org/papers/v26/22-0664.html}.

\bibitem{pham2021fluctuation}
Huy~Tuan Pham and Phan-Minh Nguyen.
\newblock Limiting fluctuation and trajectorial stability of multilayer neural
  networks with mean field training.
\newblock In {\em Advances in Neural Information Processing Systems},
  volume~34, pages 4843--4855. Curran Associates, Inc., 2021.
\newblock URL:
  \url{https://proceedings.neurips.cc/paper/2021/hash/2639ba2137371773aa1e64e7735cdb30-Abstract.html}.

\bibitem{pinelis1994optimum}
Iosif Pinelis.
\newblock Optimum bounds for the distributions of martingales in {Banach}
  spaces.
\newblock {\em The Annals of Probability}, 22(4):1679--1706, 1994.
\newblock Locators refer to the author's original draft, arXiv:1208.2200v2
  (2012).
\newblock URL: \url{https://arxiv.org/abs/1208.2200v2}, \href
  {https://doi.org/10.1214/aop/1176988477} {\path{doi:10.1214/aop/1176988477}}.

\bibitem{sirignano2020clt}
Justin Sirignano and Konstantinos Spiliopoulos.
\newblock Mean field analysis of neural networks: A central limit theorem.
\newblock {\em Stochastic Processes and their Applications}, 130(3):1820--1852,
  2020.
\newblock \href {https://doi.org/10.1016/j.spa.2019.06.003}
  {\path{doi:10.1016/j.spa.2019.06.003}}.

\bibitem{teschl2012ordinary}
Gerald Teschl.
\newblock {\em Ordinary Differential Equations and Dynamical Systems}, volume
  140 of {\em Graduate Studies in Mathematics}.
\newblock American Mathematical Society, Providence, RI, 2012.
\newblock Locators refer to the author's preliminary version, April 2012.
\newblock URL: \url{https://www.mat.univie.ac.at/~gerald/ftp/book-ode/ode.pdf}.

\bibitem{vaswani2017attention}
Ashish Vaswani, Noam Shazeer, Niki Parmar, Jakob Uszkoreit, Llion Jones,
  Aidan~N. Gomez, {\L}ukasz Kaiser, and Illia Polosukhin.
\newblock Attention is all you need.
\newblock In {\em Advances in Neural Information Processing Systems},
  volume~30, pages 5998--6008. Curran Associates, Inc., 2017.
\newblock URL:
  \url{https://proceedings.neurips.cc/paper/2017/hash/3f5ee243547dee91fbd053c1c4a845aa-Abstract.html}.

\bibitem{yang2024tensor}
Greg Yang, Dingli Yu, Chen Zhu, and Soufiane Hayou.
\newblock {Tensor Programs VI}: Feature learning in infinite depth neural
  networks.
\newblock In {\em The Twelfth International Conference on Learning
  Representations}, 2024.
\newblock URL:
  \url{https://proceedings.iclr.cc/paper_files/paper/2024/hash/f2ce452a4a7352feb7a9fb885267ff24-Abstract-Conference.html}.

\end{thebibliography}

\end{document}